%% file: main_paper.tex
\documentclass[letterpaper]{article} 
\usepackage{aaai2027}
\usepackage[hyphens]{url}  
\usepackage{graphicx} 
\usepackage{natbib}  
\usepackage{caption} 
\usepackage{algorithm}
\usepackage{algorithmic}

\usepackage{newfloat}
\usepackage{listings}
\DeclareCaptionStyle{ruled}{labelfont=normalfont,labelsep=colon,strut=off} 
\floatstyle{ruled}
\newfloat{listing}{tb}{lst}{}
\floatname{listing}{Listing}

\usepackage{booktabs}
\usepackage{amsmath}
\usepackage{amssymb}
\usepackage{array}
\usepackage{graphicx}
\usepackage{multirow}
\usepackage{makecell}
\usepackage{adjustbox}
\usepackage[table]{xcolor}
\definecolor{lightred}{RGB}{255,220,220}
\definecolor{lightblue}{RGB}{220,235,255}

\title{G2GTS: Role-Aware Multimodal Time-Series Forecasting via Sequential Factual Grounding and Predictive Guidance}
\author{
    Yumi Lee\equalcontrib,
    Seungyeon Rhee\equalcontrib,
    Gyuri Byun,
    Jang-Hwan Choi\corresponding
}
\affiliations{

    Division of Artificial Intelligence and Software, Ewha Womans University, 
    Seoul, Republic of Korea\\
    \{eumi, syeonrhee, byungyuri126, choij\}@ewha.ac.kr
}

\begin{document}

\maketitle

\begin{abstract}
Recent multimodal approaches have incorporated textual information into time-series forecasting. However, most existing methods either use text as prompts or simply fuse it with time-series representations, implicitly assuming that all textual information is equally informative. We hypothesize that the usefulness of textual information depends on its semantic role and that different narratives should therefore be modeled differently during the forecasting process. Text may be redundant when historical observations are already sufficient, while noisy textual information may even degrade forecasting performance. To address this issue, we propose G2GTS (Grounding-to-Guidance Time-Series forecasting). G2GTS separates textual information into factual (grounding) and predictive (guidance) narratives and introduces a two-stage sequential fusion framework with a Dual-Narrative Integration (DNI) loss for role-conditioned alignment and latent decorrelation. Furthermore, a noise-aware gating mechanism adaptively regulates predictive guidance through margin-ranking supervision with perturbed textual representations. Collectively, these components provide a principled framework for addressing \textit{when, what,} and \textit{how} textual information should be incorporated into forecasting. Extensive experiments on the Time-MMD benchmark demonstrate the effectiveness of G2GTS across nine domains and eight forecasting backbones. The code is publicly available at \url{https://github.com/Ewha-AI/G2GTS}.

\end{abstract}


\section{Introduction}
Time-series forecasting infers future values from historical observations and underpins critical decision-making in finance, healthcare, and climate science~\cite{lim2021time,liang2024foundation}. Beyond numerical signals, recent studies have increasingly explored incorporating textual information to further enhance forecasting performance~\cite{jiang2025multi}.

Recent studies such as TimeCMA~\cite{liu2025timecma} and Time-LLM~\cite{jin2023timellm} have demonstrated that leveraging pretrained large language models (LLMs) and injecting window-level narrative descriptions through prompting can significantly improve generalization. Similarly, TEMPO~\cite{cao2023tempo} decomposes time-series into trend, seasonal, and residual components and enhances component-specific signals via soft prompting. In contrast to these prompt-based approaches, other methods such as MM-TSFlib~\cite{liu2024time} and TaTS~\cite{li2025language} directly align textual representations with individual time points and integrate text as an explicit modality alongside numerical signals. 

However, existing methods pay limited attention to \emph{when}, \emph{what}, and \emph{how} textual information should be utilized throughout forecasting. Directly integrating text as an additional modality forces noisy, high-dimensional textual representations into the same latent space as numerical time-series signals, potentially causing modality entanglement and degraded representation learning~\cite{chaudhuri2025closer}. Moreover, textual information is not equally useful across all forecasting scenarios. Even in Time-MMD~\cite{liu2024time}, textual narratives have been reported to be incomplete or noisy~\cite{su2025text,nguyen2026does}, motivating recent efforts to refine or augment textual information~\cite{su2025text}. However, improving textual quality alone does not address how textual information should be utilized during forecasting. More fundamentally, textual information serves distinct semantic roles during forecasting. Factual narratives primarily provide grounding of the current state, whereas predictive narratives provide guidance about future evolution. Given their distinct functional roles, we hypothesize that these narratives benefit from role-specific learning. Their embedding distributions show partial separation across domains (Appendix~H).

Motivated by these observations, we propose G2GTS (Grounding-to-Guidance Time-Series forecasting). The proposed framework explicitly distinguishes between factual narratives for grounding and predictive narratives for guidance. Instead of indiscriminately aligning them within a shared latent space, it preserves each narrative's distinct role throughout representation learning and inference. To realize this role-aware learning framework, G2GTS employs a sequential fusion framework, a Dual-Narrative Integration (DNI) loss that encourages role-specific alignment and decorrelation in the latent space, and a gating mechanism that adaptively regulates predictive guidance through margin-ranking supervision with perturbed textual representations. By introducing only lightweight modules on top of existing time-series forecasting backbones, G2GTS preserves architectural simplicity while incorporating textual information in a role-aware manner. Specifically, the G2GTS framework comprises the following four key components:

\begin{itemize}
    \item \textbf{Role-separated input.} Textual information is explicitly separated into factual and predictive narratives, allowing each narrative to preserve its intended role throughout forecasting.
    \item \textbf{Sequential fusion.} A two-stage sequential fusion strategy first incorporates factual narratives to establish grounding, and subsequently injects predictive narratives to provide guidance, following a \emph{Grounding-to-Guidance} reasoning process.
    \item \textbf{Role-conditioned DNI loss.} The proposed Dual-Narrative Integration (DNI) loss applies role-conditioned alignment and covariance-based decorrelation to reduce latent redundancy.
    \item \textbf{Noise-aware gating.} A gating mechanism regulates predictive guidance through margin-ranking supervision with perturbed textual embeddings, without directly gating factual grounding.
\end{itemize}

Rather than viewing multimodal forecasting as merely combining textual and time-series information, G2GTS reformulates it around three fundamental questions: \emph{when} should textual information be used, \emph{what} textual information should be utilized, and \emph{how} should multimodal representations be learned? This perspective emphasizes that effective forecasting requires preserving the distinct semantic roles of grounding and guidance, rather than treating textual information as a homogeneous modality.

\section{Related Work}
\subsection{Time-Series Forecasting}
Time-series forecasting is challenging due to heterogeneous data distributions and prediction horizons, making it difficult for a single model to perform optimally across all settings. This reflects the strong domain-specific nature of time-series data, where no single inductive bias is universally optimal and the most effective forecasting architectures vary with forecasting horizons and inter-variable dependency structures.

Transformer-based models such as Informer~\cite{zhou2021informer} and Autoformer~\cite{wu2021autoformer} capture long-range dependencies through attention or autocorrelation, but often struggle with non-periodic or highly volatile series. Frequency-domain approaches, including FEDformer~\cite{zhou2022fedformer} and FiLM~\cite{zhou2022film}, instead exploit periodicity-oriented inductive biases and are more robust to temporal noise. Meanwhile, DLinear~\cite{zeng2023transformers} demonstrates that even simple linear models can achieve competitive performance, while inter-variable dependency-aware architectures such as iTransformer~\cite{liu2023itransformer} and Crossformer~\cite{zhang2023crossformer} are particularly effective for multivariate forecasting.

\subsection{Text-Guided Time-Series Forecasting}
Recently, to address the information insufficiency of numerical-only time-series forecasting, a growing body of work has explored incorporating textual information as an additional modality. These approaches broadly fall into two categories. The first enriches input time-series through prompting, leveraging task instructions, domain knowledge, statistical summaries, or narratives generated by LLMs conditioned on the time-series~\cite{liu2025timecma,cao2023tempo,jin2023timellm}. The second directly integrates text as an explicit modality aligned with individual time steps or entire sequences, treating paired text as auxiliary variables and performing explicit text–time-series alignment~\cite{mou2025mm,liu2024time,li2025language}.

Compared to unimodal forecasting based solely on numerical signals, these methods demonstrate the complementary value of textual information. However, prompt-based approaches strongly depend on prompt design and the quality of pretrained LLMs, and remain susceptible to hallucination~\cite{xue2023promptcast,zhou2024can}. In contrast, direct text–time-series integration can suffer from modality entanglement—such as representation interference, shortcut learning, and modality collapse—when naive alignment strategies are used~\cite{liu2025timecma}. Recent studies have further explored hierarchical asynchronous fusion~\cite{zhang2026timesaf} and selective text integration~\cite{huang2025cross}. However, the distinct semantic roles of textual narratives remain largely unexplored, highlighting the need for more structured and role-aware frameworks for aligning textual information with time-series data.

\begin{figure*}[t]
\centering
\includegraphics[width=\textwidth]{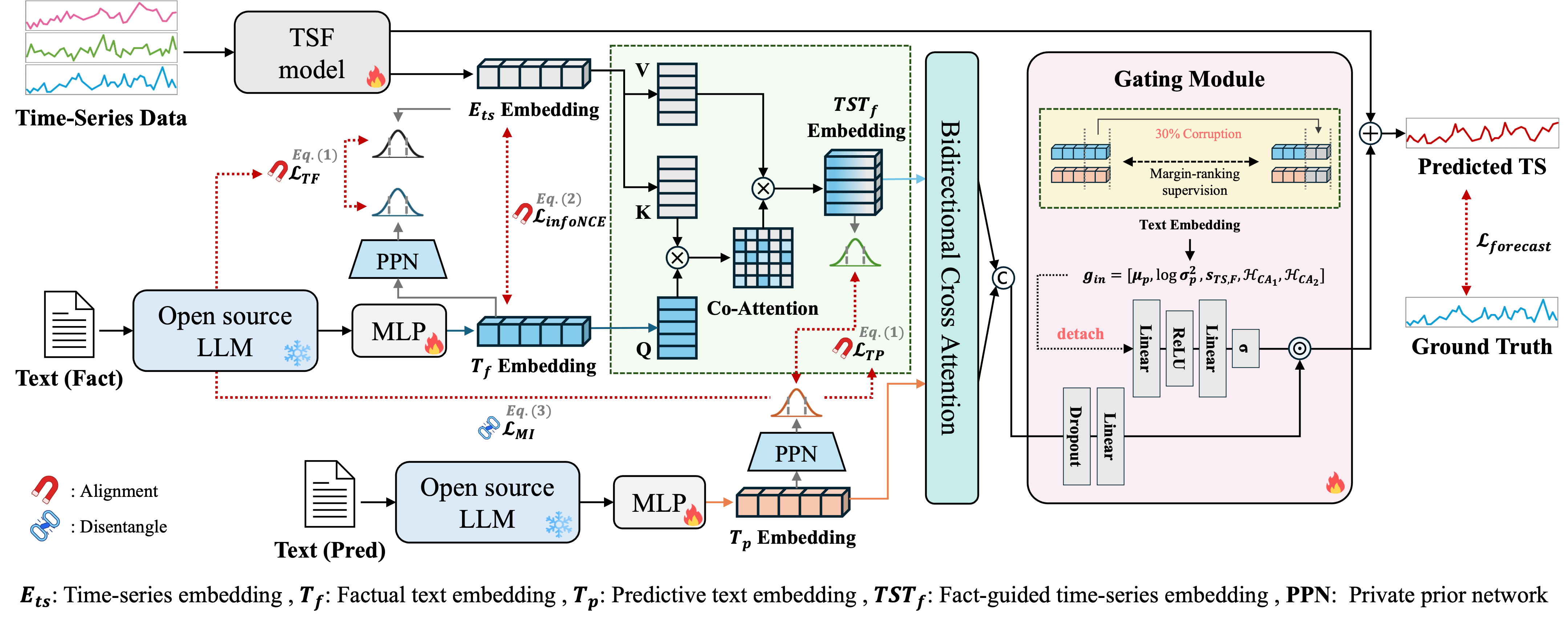}
\caption{Overall Architecture of G2GTS. The factual text embedding $T_f$ and time-series embedding $E_{ts}$ are first integrated via co-attention to establish factual grounding. The predictive text embedding $T_p$ is then integrated with $TST_f$ via bidirectional cross-attention. The resulting representations are fused through adaptive gating and added to the TSF backbone output via a residual connection.}
\label{fig:overall}
\end{figure*}

\subsection{Data Entanglement}
With the growing availability of multimodal data and advances in deep learning, multimodal learning has attracted increasing attention. A central challenge is aligning heterogeneous features from different data streams into a shared representation space, as insufficient separation between modalities with distinct statistical, semantic, or temporal characteristics can lead to data entanglement~\cite{zhang2025beyond,chaudhuri2025closer,chlon2025robust}.

To mitigate this issue, prior work has proposed various disentanglement strategies. A Meta-Adaptive Entropy Gate has been introduced to regulate modality contributions during contrastive fusion, thereby improving robustness to noisy modalities~\cite{chlon2025robust}. Other studies have shown that enforcing strict orthogonality constraints may paradoxically induce entanglement, and instead proposed a KL-divergence–based disentanglement framework with identifiability guarantees~\cite{cai2024orthogonality}. Similarly, InfoNCE-based contrastive learning has been shown to support conditional prediction by encoding high-dimensional observations into compact latent spaces conditioned on shared context~\cite{oord2018representation}.

From an information-theoretic perspective, mutual information (MI) quantifies shared information between representations, and its minimization is widely adopted as a principled criterion for enforcing disentanglement~\cite{sanchez2020learning}.

However, existing methods primarily focus on learning generic multimodal representations, leaving the distinct semantic roles of factual and predictive narratives in time-series forecasting largely unaddressed.

\section{Method}

In our formulation, textual information serves two complementary semantic roles: factual (historical) narratives provide \textit{grounding} about the current state, while predictive narratives provide \textit{guidance} about future direction. Jointly embedding both narratives in a single latent space can lead to representation entanglement and representation interference.
 
G2GTS operationalizes this role-aware learning principle through three complementary designs. A sequential fusion strategy first establishes factual grounding before incorporating predictive guidance. A DNI objective preserves role-specific representations through cross-modal alignment and decorrelation. Finally, a noise-aware gating mechanism adaptively regulates predictive guidance during representation learning. Each component is formulated to jointly model interactions between time-series and textual representations, enabling principled modeling of the heterogeneous and noisy characteristics of both modalities. The overall architecture is summarized in Fig.~\ref{fig:overall}.

\subsection{Two-Stage Sequential Grounding--Guidance Fusion}

As shown in Fig.~\ref{fig:overall}, the factual text embedding $T_f \in \mathbb{R}^{B \times L_q \times d}$ and the time-series encoder embedding $E_{\mathrm{ts}} \in \mathbb{R}^{B \times L_k \times d}$ are first integrated via bidirectional co-attention~\cite{xiong2016dynamic}, producing a grounded representation $TST_f$. We employ bidirectional co-attention because grounding requires mutual interaction between factual narratives and time-series observations, allowing both modalities to refine one another while constructing a shared representation of the current state.

The predictive text embedding $T_p$ is then integrated through bidirectional cross-attention conditioned on $TST_f$ rather than the raw time-series representation. Unlike factual narratives, predictive narratives are intended to guide future forecasting based on an already established context instead of redefining the current state. Conditioning predictive guidance on $TST_f$ introduces an asymmetric inductive bias that incorporates guidance after factual grounding.
 
While this sequential structure preserves the order of grounding and guidance, it integrates both narratives through deterministic attention alone. Consequently, it cannot explicitly learn role-aware alignment in a probabilistic latent space or suppress unstable predictive guidance.

\subsection{Dual-Narrative Integration (DNI) Loss}
 
Existing alignment objectives independently optimize representation similarity or disentanglement, but do not explicitly preserve the distinct semantic roles of factual grounding and predictive guidance. We therefore redesign these objectives under a unified DNI framework, where alignment targets, conditioning variables, and optimization schedules are jointly structured around the grounding-guidance hierarchy.
 
\subsubsection{Role-conditioned Hierarchical KL Alignment}
 
Sequential fusion establishes the order of grounding and guidance,
but deterministic attention alone does not constrain how their latent
distributions should relate.

\begin{figure}[t]
\centering
\includegraphics[width=0.35\textwidth]{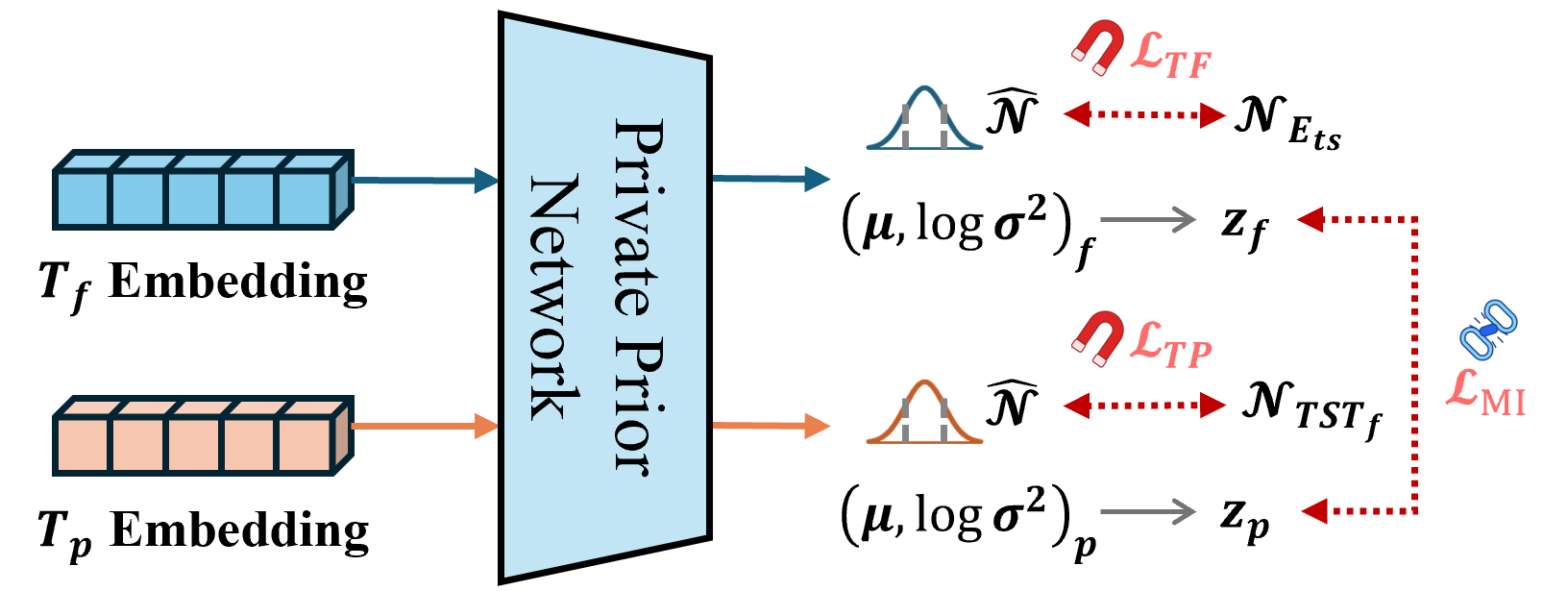}
\caption{Overall Architecture of the private prior network (PPN). A two-layer feed-forward network maps a \(d\)-dimensional embedding to \(\mu\) and \(\log\sigma^2\), then draws \(z\) via the \(\epsilon\)-driven reparameterization trick.
}
\label{fig:KL}
\end{figure}

Since the time-series encoder provides the reference representation for forecasting, only the textual embeddings are transformed into Gaussian latent posteriors via a Private Prior Network (PPN), enabling distribution-level alignment rather than deterministic feature matching. The time-series representations serve as conditioning priors for the textual latent distributions. Based on these role-specific priors, G2GTS applies two KL objectives to different alignment pairs, as illustrated in Fig.~\ref{fig:KL}.
 
\begin{equation}
\begin{aligned}
\mathcal{L}_{TF} &= D_{KL}\big(q(z_f \mid T_f) \,\|\, p(z_f \mid E_{ts})\big), \\
\mathcal{L}_{TP} &= D_{KL}\big(q(z_p \mid T_p) \,\|\, p(z_p \mid TST_f)\big).
\end{aligned}
\label{eq:kl}
\end{equation}
 
$\mathcal{L}_{TF}$ aligns the factual latent to a prior conditioned on the raw time-series embedding $E_{ts}$, whereas $\mathcal{L}_{TP}$ aligns the predictive latent to a prior conditioned on the grounded representation $TST_f$. This asymmetric design conditions predictive guidance on factual grounding by conditioning the two PPN branches on different representations.

\subsubsection{Shared-space Contrastive Alignment}

Distribution-level alignment provided by KL does not guarantee that corresponding time-series and factual narratives remain aligned at the instance level.

Therefore, instance-level alignment between the time series and factual text is enforced with a bidirectional InfoNCE objective~\cite{oord2018representation}:
 
\begin{equation}
\mathcal{L}_{\text{InfoNCE}} = \frac{1}{2}\left(\mathcal{L}_{ts \to txt} + \mathcal{L}_{txt \to ts}\right).
\end{equation}
 
The time-series latent $z_{ts}$ is not obtained from a separate projection, but reuses the key projection from the co-attention, so the contrastive objective and the fusion representation share parameters.
 
\subsubsection{Role-aware Latent Decorrelation}

Alignment alone risks collapsing toward similar representations. To mitigate this, we adopt a covariance-based regularization approach inspired by~\cite{sanchez2020learning} to reduce linear redundancy between latent representations. Specifically, we employ two complementary objectives: within-narrative decorrelation and cross-narrative disentanglement.

\begin{equation}
\begin{aligned}
\mathcal{L}_{MI}
&=
\left\|
\mathrm{Cov}(z_f)-\mathrm{diag}(\mathrm{Cov}(z_f))
\right\|_F^2 \\
&\quad+
\left\|
\mathrm{Cov}(z_p)-\mathrm{diag}(\mathrm{Cov}(z_p))
\right\|_F^2, \\
\mathcal{L}_{MI_{\text{cross}}}
&=
\left\|
\mathrm{Cov}(z_f,z_p)
\right\|_F^2.
\end{aligned}
\end{equation}

The first objective reduces correlations among latent dimensions within each narrative. The second penalizes cross-covariance between factual and predictive latent spaces, reducing linear redundancy without enforcing statistical independence.

\subsubsection{Staged Optimization Schedule}
The optimization objectives are introduced progressively during training rather than being applied with equal strength from the beginning. Specifically, the weights of the KL and within-narrative decorrelation objectives are gradually increased throughout training, whereas the cross-narrative covariance penalty is introduced only during the later stage of optimization. The weight of the InfoNCE objective remains fixed. The detailed weighting schedule and loss coefficients are provided in Appendix~B.

The DNI loss is defined as
\begin{align}
\mathcal{L}_{\mathrm{DNI}}
={}&
w_{\mathrm{KL}}
\left(
\mathcal{L}_{TF}
+
\mathcal{L}_{TP}
\right)
\nonumber\\
&+
\lambda_{\mathrm{MI}}
\left[
w_{\mathrm{MI}}\mathcal{L}_{MI}
+
w_{\mathrm{cross}}
\mathcal{L}_{\mathrm{MI}_{\mathrm{cross}}}
\right]
\nonumber\\
&+
\lambda_{\mathrm{NCE}}
\mathcal{L}_{\mathrm{InfoNCE}}.
\label{eq:dni_loss}
\end{align}

\subsection{Noise-Aware Adaptive Gating}

Generated predictive narratives may contain noisy or misleading guidance that degrades forecasting performance if incorporated indiscriminately. A straightforward solution is to derive the gate solely from posterior statistics (e.g., $\mu_p$ and $\log\sigma_p^2$). However, GPT-2 narrative embeddings are often highly similar across samples~\cite{ethayarajh2019contextual}, making the posterior statistics nearly indistinguishable and causing the gate values to collapse. We therefore redesign the gate as a noise-aware guidance modulation framework with complementary gate inputs, symmetric modulation, and corruption-based supervision.

\subsubsection{Gate Input} We apply an affine-free BatchNorm to the mean-pooled narrative embedding to reduce the dominant batch-level component, then augment the posterior statistics with a text--time-series alignment score and the entropy of the cross-attention distributions:

\begin{equation}
\begin{aligned}
g = \text{GatingNetwork}\big(\big[\,&\mu_p,\ \log\sigma_p^2,\ \cos(z_{ts},\,z_{txt}), \\
&H(A_{ca1}),\ H(A_{ca2})\,\big]\big).
\end{aligned}
\end{equation}

$z_{ts}$ is the time-series representation obtained from co-attention key projection, and $z_{txt}$ is the mean-pooled factual narrative embedding; their cosine similarity provides an additional text--time-series consistency cue that is independent of the predictive narrative being gated. $H(A_{ca1}), H(A_{ca2})$ are the entropies of the two cross-attention weight matrices. Together, these complementary statistics provide discriminative cues even when the posterior representation becomes nearly constant.

\input{full_results_table}

\subsubsection{Multiplier} A binary suppression mechanism may unnecessarily discard useful predictive guidance. We therefore convert the gate into a symmetric multiplier centered at the neutral point $g=0.5$, allowing both suppression and amplification:

\begin{equation}
\text{multiplier} = 1 + \alpha\,(2g - 1), \qquad \alpha = 0.8.
\end{equation}

At $g=0.5$ the multiplier is 1; it suppresses as $g\to0$ and amplifies as $g\to1$. The multiplier is applied only to the cross-attention (guidance) output, i.e., the fusion of the two cross-attention outputs ($\text{cat} = [\,ca_1\,;\,ca_2\,]$), and is used identically at both the prediction level and the embedding level.

\subsubsection{Corruption Supervision} To improve the robustness of the gating mechanism, we randomly corrupt the textual narrative embeddings of 30\% of the training samples by injecting Gaussian noise. The gating network is trained with a margin-ranking objective that encourages corrupted samples to receive lower gate values than the average clean samples in the same batch by at least a margin $m$:

\begin{equation}
\mathcal{L}_{\text{gate}} = \frac{1}{|\mathcal{C}|} \sum_{i\in\mathcal{C}}
\big[
g_i-\overline{g}_{\text{clean}}+m
\big]_+,
\end{equation}
where $\mathcal{C}$ denotes the set of corrupted samples in the batch, and $\overline{g}_{\text{clean}}$ is the mean gate value of the clean samples in the same batch. This objective encourages lower gate values for artificially corrupted guidance. Corrupted samples are excluded from the MSE term to prevent noisy guidance from affecting the forecasting-loss gradients.

Combining the forecasting, DNI, and
gating objectives, the overall training objective is defined as:
\begin{equation}
\mathcal{L}_{\mathrm{total}}
=
\mathcal{L}_{\mathrm{MSE}}
+
\mathcal{L}_{\mathrm{DNI}}
+
\lambda_{\mathrm{gate}}\mathcal{L}_{\mathrm{gate}},
\label{eq:total_loss}
\end{equation}
where $\lambda_{\mathrm{gate}}$ controls the contribution of the
corruption-based gate supervision and is set to $0.5$ in all
experiments.


\begin{figure*}[!ht]
\centering
\includegraphics[width=0.95\linewidth]{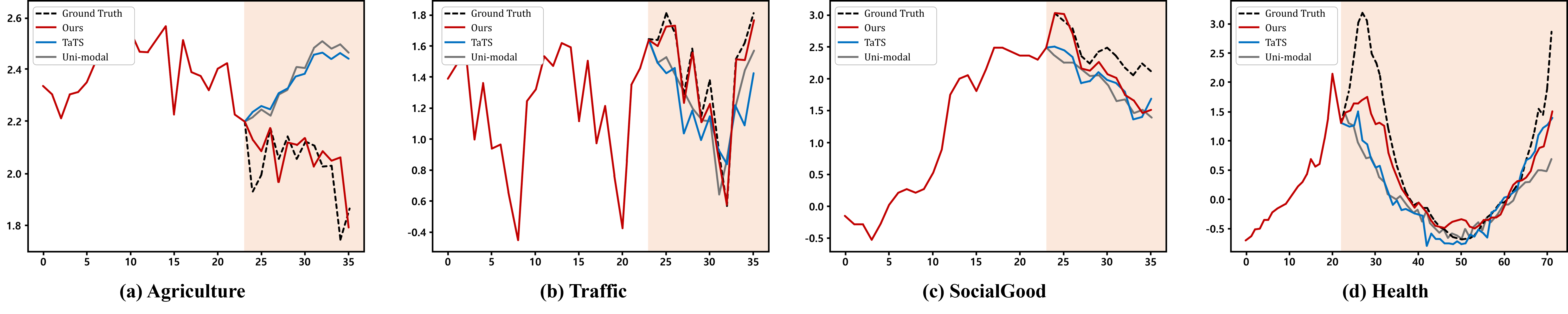}
\caption{Visualization of forecasting results from the Agriculture, Traffic, SocialGood, and Health datasets. The x-axis represents the time index, and the y-axis corresponds to the original values. The orange region indicates the forecasting horizon, with the dotted line representing the ground truth. The red line denotes the prediction from G2GTS (ours), blue line corresponds to TaTS, and gray line corresponds to unimodal model.}
\label{fig:predicted_graph}
\end{figure*}

\begin{table*}[t]
\centering
\small
\setlength{\tabcolsep}{2pt}
\begin{adjustbox}{width=\textwidth}
\renewcommand{\arraystretch}{1.2}
\begin{tabular}{l|
>{\centering\arraybackslash}p{1.2cm}|
>{\centering\arraybackslash}p{1.2cm}|
>{\centering\arraybackslash}p{1.2cm}|
>{\centering\arraybackslash}p{1.2cm}|
>{\centering\arraybackslash}p{1.2cm}|
>{\centering\arraybackslash}p{1.2cm}|
>{\centering\arraybackslash}p{1.2cm}|
>{\centering\arraybackslash}p{1.2cm}|
>{\centering\arraybackslash}p{1.2cm}|
>{\centering\arraybackslash}p{1.2cm}|
>{\centering\arraybackslash}p{1.2cm}|
>{\centering\arraybackslash}p{1.2cm}|
>{\centering\arraybackslash}p{1.2cm}|
>{\centering\arraybackslash}p{1.2cm}|
>{\centering\arraybackslash}p{1.2cm}|
>{\centering\arraybackslash}p{1.2cm}|
>{\centering\arraybackslash}p{1.2cm}|
>{\centering\arraybackslash}p{1.2cm}}
\hline
{\makecell[l]{\textbf{Dataset} \\ Forecast Horizon}}
\rule{0pt}{3.7ex}
& \multicolumn{2}{c|}{\makecell{\textbf{Health} \\ \{12, 24, 36, 48\}}}
& \multicolumn{2}{c|}{\makecell{\textbf{Environment} \\ \{48, 96, 192, 336\}}}
& \multicolumn{2}{c|}{\makecell{\textbf{Traffic} \\ \{6, 8, 10, 12\}}}
& \multicolumn{2}{c|}{\makecell{\textbf{Energy} \\ \{12, 24, 36, 48\}}}
& \multicolumn{2}{c|}{\makecell{\textbf{Climate} \\ \{6, 8, 10, 12\}}}
& \multicolumn{2}{c|}{\makecell{\textbf{Agriculture} \\ \{6, 8, 10, 12\}}}
& \multicolumn{2}{c|}{\makecell{\textbf{SocialGood} \\ \{6, 8, 10, 12\}}}
& \multicolumn{2}{c|}{\makecell{\textbf{Security} \\ \{6, 8, 10, 12\}}}
& \multicolumn{2}{c}{\makecell{\textbf{Economy} \\ \{6, 8, 10, 12\}}} \\
\hline
Metrics
& MSE & MAE
& MSE & MAE
& MSE & MAE
& MSE & MAE
& MSE & MAE
& MSE & MAE
& MSE & MAE
& MSE & MAE
& MSE & MAE \\
\hline

TimeCMA
& 8.258 & 1.417
& \textbf{0.171} & \textbf{0.233}
& 0.272 & 0.390
& 0.344 & 0.447
& \textbf{0.785} & \textbf{0.617}
& 1.004 & 0.722
& 1.415 & 0.817
& 77.334 & 4.234
& 0.225 & 0.356 \\

GPT4MTS
& 17.713 & 2.106
& 0.260 & 0.356
& 0.363 & 0.408
& 0.369 & 0.441
& 1.065 & 0.864
& 2.022 & 1.062
& 2.277 & 0.778
& \textbf{15.716} & \textbf{3.328}
& 0.265 & 0.403 \\

\textbf{G2GTS (Ours)}
& \textbf{1.227} & \textbf{0.741}
& 0.262 & 0.376
& \textbf{0.183} & \textbf{0.208}
& \textbf{0.218} & \textbf{0.340}
& 1.056 & 0.820
& \textbf{0.111} & \textbf{0.238}
& \textbf{1.010} & \textbf{0.449}
& 92.488 & 5.430
& \textbf{0.009} & \textbf{0.080} \\

\hline
\end{tabular}
\end{adjustbox}
\caption{Comparison of forecasting performance between G2GTS (iTransformer backbone) and prompt-based multimodal methods.}
\label{tab:result_prompt}
\end{table*}

\section{Experiments}

\subsubsection{Datasets}
We evaluate G2GTS on a multi-domain, multimodal benchmark for time-series forecasting~\cite{liu2024time}, comprising nine real-world datasets across diverse domains. Time-MMD provides LLM-extracted factual and predictive narratives from reports and web content, serving as grounding and guidance, respectively. Their availability at the forecast origin cannot be fully verified. Each dataset is split in file order into train, validation, and test sets with a 7:1:2 ratio. Dataset details, temporal provenance, and evaluations under temporally sanitized inputs are provided in Appendices~A and~F.

\subsubsection{Time-series Models and Baselines}
We evaluate G2GTS on diverse forecasting backbones, including Transformer-based, linear, and frequency-based models. We compare against three baseline categories: (i) unimodal forecasting using numerical time series only, (ii) direct integration methods with factual narratives (MM-TSFlib~\cite{liu2024time} and TaTS~\cite{li2025language}), and (iii) prompt-based methods (TimeCMA~\cite{liu2025timecma} and GPT4MTS~\cite{jia2024gpt4mts}). All methods use the same look-back window ($T=24$) and GPT-2 text encoder for fair comparison. Additional implementation details are provided in Appendix B.

\subsection{Main Results}
\subsubsection{Time-series Forecasting}
Table~\ref{tab:full_results} reports the forecasting performance. Results are averaged over four prediction lengths, while the complete results for each horizon are provided in Appendix C.

As shown in Table~\ref{tab:full_results}, G2GTS outperforms the unimodal baseline in 134 of 144 comparisons, achieving the best performance in 105 comparisons, including four ties. The largest mean promotions are observed in Economy, Agriculture, and Environment.

On Health, our method reduces the backbone-averaged MSE by 7.96\% and MAE by 2.89\% relative to the strongest multimodal baseline (TaTS). On Agriculture, it increases iTransformer's MSE (0.107 to 0.111) but reduces Crossformer's (0.322 to 0.116), suggesting backbone-dependent benefits. To assess reproducibility, we conducted paired $t$-tests across all nine domains using three random seeds. Our method achieves the lowest mean MSE and MAE in eight domains (Appendix~G).

We also compare our method with prompt-based forecasting methods. As shown in Table~\ref{tab:result_prompt}, G2GTS consistently achieves lower MSE and MAE than prompt-based approaches on most benchmark datasets. Furthermore, we evaluate its computational efficiency against existing multimodal forecasting methods. As summarized in Appendix~I, our method achieves competitive memory and runtime efficiency, with an 8.47\% increase in trainable parameters over the unimodal iTransformer.

Fig.~\ref{fig:predicted_graph} presents qualitative forecasting examples. G2GTS more accurately captures peak timing and magnitude while producing trajectories that better follow the ground-truth trends with fewer noisy fluctuations.

\begin{table}[t]
\centering
\small
\setlength{\tabcolsep}{8pt}
\begin{adjustbox}{width=\linewidth}
\renewcommand{\arraystretch}{1.2}
\begin{tabular}{l|c|c|c|c|c|c}
\hline
{\makecell[l]{\textbf{Dataset} \\ Forecast Horizon}}
\rule{0pt}{3.5ex}
& \multicolumn{2}{c|}{\makecell{\textbf{Agriculture} \\ \{6, 8, 10, 12\}}}
& \multicolumn{2}{c|}{\makecell{\textbf{Climate} \\ \{6, 8, 10, 12\}}}
& \multicolumn{2}{c}{\makecell{\textbf{SocialGood} \\ \{6, 8, 10, 12\}}} \\
\hline
Metrics & MSE & MAE & MSE & MAE & MSE & MAE \\
\hline
\rule{0pt}{1.5ex}CoAtt only (Single-stage) & 0.115 & 0.243 & 1.069 & 0.821 & 1.036 & 0.453 \\
CrossAtt only (Single-stage)            & 0.118 & 0.246 & 1.067 & 0.820 & 1.023 & \textbf{0.447} \\
Fact only (2-stage)        & 0.115 & 0.241 & 1.071 & 0.821 & 1.030 & 0.465 \\
Pred only (2-stage)        & 0.115 & 0.242 & 1.069 & 0.820 & 1.031 & 0.458 \\
\textbf{Fact + Pred (Ours)} & \textbf{0.111} & \textbf{0.238} & \textbf{1.056} & \textbf{0.820} & \textbf{1.010} & 0.449 \\
\hline
\end{tabular}
\end{adjustbox}
\caption{Comparison of different combinations of factual and predictive narratives on the Agriculture, Climate, and SocialGood datasets using the iTransformer model.
}
\label{tab:ablation_text}
\end{table}

\subsection{Ablation Study}
Component ablations use iTransformer, with results averaged over four forecasting horizons. Framework-level generality is evaluated separately across eight backbones. For concise notation in Table~\ref{tab:ablation_loss} and~\ref{tab:ablation_cka}, we define the common
base objective as
$\mathcal{L}_{\mathrm{base}}
=
\mathcal{L}_{\mathrm{MSE}}
+
\lambda_{\mathrm{gate}}\mathcal{L}_{\mathrm{gate}}$.

\begin{table*}[t]
\centering
\small
\setlength{\tabcolsep}{2pt}
\begin{adjustbox}{width=\textwidth}
\renewcommand{\arraystretch}{1.2}
\begin{tabular}{l|
>{\centering\arraybackslash}p{1.2cm}|
>{\centering\arraybackslash}p{1.2cm}|
>{\centering\arraybackslash}p{1.2cm}|
>{\centering\arraybackslash}p{1.2cm}|
>{\centering\arraybackslash}p{1.2cm}|
>{\centering\arraybackslash}p{1.2cm}|
>{\centering\arraybackslash}p{1.2cm}|
>{\centering\arraybackslash}p{1.2cm}|
>{\centering\arraybackslash}p{1.2cm}|
>{\centering\arraybackslash}p{1.2cm}|
>{\centering\arraybackslash}p{1.2cm}|
>{\centering\arraybackslash}p{1.2cm}|
>{\centering\arraybackslash}p{1.2cm}|
>{\centering\arraybackslash}p{1.2cm}|
>{\centering\arraybackslash}p{1.2cm}|
>{\centering\arraybackslash}p{1.2cm}|
>{\centering\arraybackslash}p{1.2cm}|
>{\centering\arraybackslash}p{1.2cm}}
\hline
{\makecell[l]{\textbf{Dataset} \\ Predict Length}}
\rule{0pt}{3.7ex}
& \multicolumn{2}{c|}{\makecell{\textbf{Agriculture} \\ \{6, 8, 10, 12\}}}
& \multicolumn{2}{c|}{\makecell{\textbf{Climate} \\ \{6, 8, 10, 12\}}}
& \multicolumn{2}{c|}{\makecell{\textbf{Economy} \\ \{6, 8, 10, 12\}}}
& \multicolumn{2}{c|}{\makecell{\textbf{Security} \\ \{6, 8, 10, 12\}}}
& \multicolumn{2}{c|}{\makecell{\textbf{SocialGood} \\ \{6, 8, 10, 12\}}}
& \multicolumn{2}{c|}{\makecell{\textbf{Traffic} \\ \{6, 8, 10, 12\}}}
& \multicolumn{2}{c|}{\makecell{\textbf{Energy} \\ \{12, 24, 36, 48\}}}
& \multicolumn{2}{c|}{\makecell{\textbf{Health} \\ \{12, 24, 36, 48\}}}
& \multicolumn{2}{c}{\makecell{\textbf{Environment} \\ \{48, 96, 192, 336\}}} \\
\hline
Metrics
& MSE & MAE
& MSE & MAE
& MSE & MAE
& MSE & MAE
& MSE & MAE
& MSE & MAE
& MSE & MAE
& MSE & MAE
& MSE & MAE \\
\hline
w/o Gate
& 0.118 & 0.246
& 1.068 & 0.820
& 0.009 & 0.080
& 97.698 & 5.707
& 1.035 & 0.452
& 0.202 & 0.227
& 0.293 & 0.413
& \textbf{1.210} & \textbf{0.733}
& 0.262 & 0.377 \\

\textbf{w/ Gate (Ours)}
& \textbf{0.111} & \textbf{0.238}
& \textbf{1.056} &\textbf{0.820}
& \textbf{0.009} & \textbf{0.080}
& \textbf{92.478} & \textbf{5.430}
& \textbf{1.010} & \textbf{0.449}
& \textbf{0.183} & \textbf{0.208}
& \textbf{0.218} & \textbf{0.340}
& 1.227 & 0.741
& \textbf{0.262} & \textbf{0.376} \\
\hline
\end{tabular}
\end{adjustbox}
\caption{Ablation study of the adaptive gating module on all benchmark datasets using iTransformer.}
\label{tab:gate_ablation}
\end{table*}

\begin{table}[t]
\centering
\small
\setlength{\tabcolsep}{8pt}
\begin{adjustbox}{width=\linewidth}
\renewcommand{\arraystretch}{1.2}
\begin{tabular}{l|c|c|c|c|c|c}
\hline
{\makecell[l]{\textbf{Dataset} \\ Predict Length}}
\rule{0pt}{3.5ex}& \multicolumn{2}{c|}{\makecell{\textbf{Agriculture} \\ \{6, 8, 10, 12\}}} 
& \multicolumn{2}{c|}{\makecell{\textbf{Energy} \\ \{12, 24, 36, 48\}}}
& \multicolumn{2}{c}{\makecell{\textbf{Environment} \\ \{48, 96, 192, 336\}}} \\
\hline
Metrics & MSE & MAE & MSE & MAE & MSE & MAE \\
\hline
\rule{0pt}{1.5ex}$\mathcal{L}_{\mathrm{base}}$                    & 0.113 & 0.243 & 0.222 & 0.343 & 0.291 & 0.403 \\
$\mathcal{L}_{\mathrm{base}} +\mathcal{L}_{\mathrm{MI}}$& 0.119 & 0.245 & 0.227 & 0.346 & 0.292 & 0.406 \\
$\mathcal{L}_{\mathrm{base}}+\mathcal{L}_{\mathrm{NCE}}+\mathcal{L}_{\mathrm{KL}}$  & 0.114 & 0.238 & 0.226 & 0.346 & 0.279 & 0.391 \\
\textbf{$\mathcal{L}_{\mathrm{base}}
+\mathcal{L}_{\mathrm{DNI}}$ (Ours)}                & \textbf{0.111} & \textbf{0.238} & \textbf{0.218} & \textbf{0.340} & \textbf{0.262} & \textbf{0.376} \\
\hline
\end{tabular}
\end{adjustbox}
\caption{Ablation study of different loss functions on three datasets using iTransformer.}
\label{tab:ablation_loss}
\end{table}

\begin{table}[t]
\centering
\small
\setlength{\tabcolsep}{8pt}
\begin{adjustbox}{width=\linewidth}
\renewcommand{\arraystretch}{1.2}
\begin{tabular}{l|c|c|c|c|c|c}
\hline
{\makecell[l]{\textbf{Dataset} \\ Predict Length}}
\rule{0pt}{3.5ex}& \multicolumn{2}{c|}{\makecell{\textbf{Agriculture} \\ \{6, 8, 10, 12\}}} 
& \multicolumn{2}{c|}{\makecell{\textbf{Energy} \\ \{12, 24, 36, 48\}}}
& \multicolumn{2}{c}{\makecell{\textbf{Environment} \\ \{48, 96, 192, 336\}}} \\
\hline
Metrics & TS\_F & TST\_P & TS\_F & TST\_P & TS\_F & TST\_P \\
\hline
\rule{0pt}{1.5ex}$\mathcal{L}_{\mathrm{base}}$                   & 0.269 & \textbf{0.251} & 0.243 & 0.225 & 0.190 & 0.093 \\
\textbf{$\mathcal{L}_{\mathrm{base}}
+\mathcal{L}_{\mathrm{DNI}}$ (Ours)}  & \textbf{0.341} & 0.210 & \textbf{0.310} & \textbf{0.289} & \textbf{0.228} & \textbf{0.109} \\
\hline
\end{tabular}
\end{adjustbox}
\caption{Cross-modal CKA scores with and without the auxiliary DNI
objective on three datasets using iTransformer. TS\_F denotes the alignment between $E_{ts}$ and $T_f$,
while TST\_P denotes the alignment between $TST_f$ and $T_p$.}
\label{tab:ablation_cka}
\end{table}

\begin{table}[t]
\centering
\tiny
\renewcommand{\arraystretch}{1.3}
\resizebox{\columnwidth}{!}{%
\begin{tabular}{lcccc}
\hline
\textbf{Dataset} & \textbf{Gate (clean)} & \textbf{Gate (corrupted)} & \textbf{Gap} & \textbf{$p$-value} \\
\hline
Agriculture & 0.565 & 0.412 & \textbf{+0.153} & $<0.001$ \\
Climate     & 0.543 & 0.408 & \textbf{+0.135} & $<0.001$ \\
Economy     & 0.557 & 0.405 & \textbf{+0.152} & $<0.001$ \\
Security    & 0.562 & 0.406 & \textbf{+0.157} & $<0.001$ \\
SocialGood  & 0.558 & 0.418 & \textbf{+0.140} & $<0.001$ \\
Traffic     & 0.575 & 0.401 & \textbf{+0.175} & $<0.001$ \\
Energy      & 0.576 & 0.390 & \textbf{+0.186} & $<0.001$ \\
Health      & 0.615 & 0.434 & \textbf{+0.181} & $<0.001$ \\
Environment & 0.589 & 0.395 & \textbf{+0.194} & $<0.001$ \\
\hline
\textbf{Avg} & \textbf{0.571} & \textbf{0.408} & \textbf{+0.163} & -- \\
\hline
\end{tabular}%
}
\caption{Gate value comparison between clean and corrupted predictive narratives under the corruption stress test. Results are averaged over three backbones and four prediction lengths, with statistically significant differences across all datasets (Welch's $t$-test).}
\label{tab:gate_analysis}
\end{table}


\subsubsection{Fusion Strategy}
Table~\ref{tab:ablation_text} first evaluates the proposed two-stage fusion strategy by comparing it with variants using only Co-Attention or only Cross-Attention. The proposed strategy generally outperforms single-stage variants, supporting sequential grounding-guidance integration.

We further compare different combinations of factual and predictive narratives. Compared with using only factual or predictive narratives, jointly modeling both consistently achieves the best or competitive performance across the Agriculture, Climate, and SocialGood datasets. In particular, Fact + Pred achieves the lowest MSE on all three datasets and the lowest or tied-lowest MAE on two, suggesting complementary roles of factual grounding and predictive guidance. Input-parity comparisons suggest that additional text alone cannot explain the gains, while fusion-order effects vary across domains (Appendix~D).

\subsubsection{Loss Strategy}
Table~\ref{tab:ablation_loss} compares four loss strategies to evaluate the effect of different loss components. The proposed DNI loss combines InfoNCE and KL alignment with covariance-based decorrelation, achieving the lowest or tied-lowest MSE and MAE across Agriculture, Energy, and Environment with iTransformer. These results support jointly optimizing alignment and decorrelation in the evaluated settings. 

To further examine the effect of each loss component on cross-modal alignment, we additionally report centered kernel alignment (CKA) similarity scores in Table~\ref{tab:ablation_cka}. Compared with the base objective, DNI increases TS\_F similarity across all three domains, while TST\_P similarity decreases in Agriculture. CKA measures structural similarity rather than disentanglement, and uniformly higher scores are not required.

\subsubsection{Gate Strategy}
Table~\ref{tab:gate_ablation} presents an ablation study of the proposed gating module. Compared with the variant without adaptive gating, G2GTS achieves lower MSE and MAE across most datasets, suggesting that adaptively regulating the contribution of predictive narratives can enhance forecasting performance.

To further examine the gating mechanism, Table~\ref{tab:gate_analysis} compares gate values for clean and corrupted predictive narratives. Across all datasets, the gate assigns consistently lower values to corrupted narratives, with an average gap of 0.163. Furthermore, these differences are statistically significant across all datasets ($p<0.001$), indicating lower gate values for Gaussian-corrupted representations. Under realistic text corruptions, MSE changes remain small across gating configurations (Appendix~E).

\section{Conclusion}
We presented G2GTS, a multimodal forecasting framework motivated by the observation that textual information serves two distinct semantic roles: factual grounding and predictive guidance. Rather than treating text as a single modality, G2GTS integrates these roles through sequential grounding-guidance fusion, a role-conditioned Dual-Narrative Integration (DNI) framework, and a noise-aware adaptive gating mechanism. Experiments on Time-MMD across diverse forecasting backbones demonstrate the effectiveness of the proposed role-aware framework.

More broadly, our findings suggest that the usefulness of textual information in time-series forecasting depends not only on its availability, but also on how its semantic role is represented. G2GTS assumes role-separated narratives at training and inference, while their temporal provenance and practical availability remain uncertain. Moreover, without capacity-matched controls, the gains cannot be fully attributed to role-aware integration. Future work will explore automatic role extraction and temporally verified narratives across broader benchmarks.


\section*{Acknowledgments}

This work was supported by grants from the National Research Foundation of Korea (NRF) funded by the Korean government (MSIT) (Nos. RS-2025-02215813, RS-2025-00520578, and RS-2025-02634603) and by an NRF grant funded by the Korean government (MSIT and MOE) (No. RS-2025-16063688).



\bibliography{aaai2027}

\clearpage
\appendix
\renewcommand{\thesubsection}{\Alph{section}.\arabic{subsection}}
\onecolumn
\input{appendix}

\end{document}

%% file: full_results_table.tex
\begin{table*}[t]
\centering
\tiny
\setlength{\tabcolsep}{1pt}
\renewcommand{\arraystretch}{1.1}

\resizebox{\textwidth}{!}{%
\begin{tabular}{
>{\centering\arraybackslash}m{1.2cm}
|>{\centering\arraybackslash}m{1.6cm}
|*{7}{>{\centering\arraybackslash}p{0.85cm} >{\centering\arraybackslash}p{0.85cm}|}
>{\centering\arraybackslash}p{0.85cm} >{\centering\arraybackslash}p{0.85cm}
}
\hline
\multirow{2}{*}{\textbf{Domain}} & \textbf{Model}
& \multicolumn{2}{c|}{\textbf{iTransformer}}
& \multicolumn{2}{c|}{\textbf{Crossformer}}
& \multicolumn{2}{c|}{\textbf{DLinear}}
& \multicolumn{2}{c|}{\textbf{FEDformer}}
& \multicolumn{2}{c|}{\textbf{FiLM}}
& \multicolumn{2}{c|}{\textbf{Autoformer}}
& \multicolumn{2}{c|}{\textbf{Informer}}
& \multicolumn{2}{c}{\textbf{Transformer}} \\
\cline{3-18}
& Metrics & MSE & MAE & MSE & MAE & MSE & MAE & MSE & MAE
& MSE & MAE & MSE & MAE & MSE & MAE & MSE & MAE \\
\hline
\multirow{6}{*}{Health}
& Unimodal & 2.707 & 0.914 & 1.465 & 0.817 & \textbf{1.801} & 0.907 & 1.434 & 0.877 & 1.698 & 0.873 & 1.731 & 0.962 & 1.362 & 0.782 & 1.324 & 0.772 \\
& TaTS & \textbf{1.792} & \textbf{0.826} & \textbf{1.282} & \textbf{0.742} & 1.390 & \textbf{0.780} & \textbf{1.253} & \textbf{0.786} & \textbf{1.371} & \textbf{0.802} & \textbf{1.464} & \textbf{0.871} & 1.298 & 0.798 & \textcolor{red}{\textbf{1.198}} & \textcolor{red}{\textbf{0.737}} \\
& MM-TSFlib & 1.923 & 0.854 & 1.489 & 0.810 & 1.675 & 0.876 & 1.406 & 0.879 & 1.656 & 0.877 & 1.703 & 0.951 & \textbf{1.275} & \textbf{0.758} & 1.292 & 0.761 \\
& \textbf{G2GTS (Ours)} & \textcolor{red}{\textbf{1.227}} & \textcolor{red}{\textbf{0.741}} & \textcolor{red}{\textbf{1.261}} & \textcolor{red}{\textbf{0.741}} & \textcolor{red}{\textbf{1.313}} & \textcolor{red}{\textbf{0.773}} & \textcolor{red}{\textbf{1.212}} & \textcolor{red}{\textbf{0.767}} & \textcolor{red}{\textbf{1.275}} & \textcolor{red}{\textbf{0.762}} & \textcolor{red}{\textbf{1.443}} & \textcolor{red}{\textbf{0.867}} & \textcolor{red}{\textbf{1.231}} & \textcolor{red}{\textbf{0.757}} & \textbf{1.207} & \textbf{0.751} \\
& Promotion (\%) & \cellcolor{lightred}{54.660} & \cellcolor{lightred}{18.899} & \cellcolor{lightred}{13.962} & \cellcolor{lightred}{9.225} & \cellcolor{lightred}{27.103} & \cellcolor{lightred}{14.692} & \cellcolor{lightred}{15.486} & \cellcolor{lightred}{12.550} & \cellcolor{lightred}{24.919} & \cellcolor{lightred}{12.740} & \cellcolor{lightred}{16.603} & \cellcolor{lightred}{9.884} & \cellcolor{lightred}{9.555} & \cellcolor{lightred}{3.111} & \cellcolor{lightred}{8.834} & \cellcolor{lightred}{2.680} \\
\hline

\multirow{5}{*}{Environment}
& Unimodal & 0.289 & 0.393 & 0.408 & 0.496 & 0.414 & 0.531 & 0.353 & 0.453 & 0.343 & 0.406 & 0.356 & 0.457 & 0.380 & 0.483 & 0.396 & 0.499 \\
& TaTS & \textbf{0.267} & \textcolor{red}{\textbf{0.369}} & \textbf{0.284} & \textbf{0.402} & \textbf{0.296} & \textbf{0.425} & \textbf{0.280} & \textbf{0.389} & \textbf{0.272} & \textcolor{red}{\textbf{0.371}} & \textbf{0.285} & \textbf{0.391} & \textbf{0.282} & \textbf{0.396} & \textbf{0.292} & \textbf{0.404} \\
& MM-TSFlib & 0.290 & 0.394 & 0.360 & 0.469 & 0.354 & 0.488 & 0.333 & 0.438 & 0.319 & 0.401 & 0.356 & 0.458 & 0.345 & 0.464 & 0.366 & 0.465 \\
& \textbf{G2GTS (Ours)} & \textcolor{red}{\textbf{0.262}} & \textbf{0.376} & \textcolor{red}{\textbf{0.284}} & \textcolor{red}{\textbf{0.399}} & \textcolor{red}{\textbf{0.294}} & \textcolor{red}{\textbf{0.419}} & \textcolor{red}{\textbf{0.273}} & \textcolor{red}{\textbf{0.382}} & \textcolor{red}{\textbf{0.272}} & \textbf{0.380} & \textcolor{red}{\textbf{0.280}} & \textcolor{red}{\textbf{0.392}} & \textcolor{red}{\textbf{0.280}} & \textcolor{red}{\textbf{0.395}} & \textcolor{red}{\textbf{0.275}} & \textcolor{red}{\textbf{0.391}} \\
& Promotion (\%) & \cellcolor{lightred}{9.452} & \cellcolor{lightred}{4.405} & \cellcolor{lightred}{30.370} & \cellcolor{lightred}{19.561} & \cellcolor{lightred}{29.021} & \cellcolor{lightred}{21.076} & \cellcolor{lightred}{22.607} & \cellcolor{lightred}{15.675} & \cellcolor{lightred}{20.749} & \cellcolor{lightred}{6.526} & \cellcolor{lightred}{21.439} & \cellcolor{lightred}{14.081} & \cellcolor{lightred}{26.309} & \cellcolor{lightred}{18.165} & \cellcolor{lightred}{30.620} & \cellcolor{lightred}{21.630} \\
\hline

\multirow{5}{*}{Traffic}
& Unimodal & 0.203 & 0.227 & 0.187 & 0.335 & \textbf{0.192} & \textbf{0.312} & 0.187 & 0.231 & 0.219 & \textbf{0.256} & 0.190 & 0.255 & 0.188 & 0.342 & 0.204 & 0.345 \\
& TaTS & \textbf{0.202} & \textbf{0.224} & \textcolor{red}{\textbf{0.170}} & \textcolor{red}{\textbf{0.294}} & 0.196 & 0.316 & \textbf{0.185} & \textbf{0.225} & \textbf{0.179} & 0.261 & \textbf{0.185} & \textbf{0.235} & \textbf{0.170} & \textbf{0.300} & \textbf{0.174} & \textbf{0.309} \\
& MM-TSFlib & 0.212 & 0.239 & 0.195 & 0.349 & 0.245 & 0.383 & 0.200 & 0.249 & 0.226 & 0.345 & 0.212 & 0.279 & 0.219 & 0.381 & 0.237 & 0.387 \\
& \textbf{G2GTS (Ours)} & \textcolor{red}{\textbf{0.183}} & \textcolor{red}{\textbf{0.208}} & \textbf{0.173} & \textbf{0.297} & \textcolor{red}{\textbf{0.168}} & \textcolor{red}{\textbf{0.254}} & \textcolor{red}{\textbf{0.173}} & \textcolor{red}{\textbf{0.219}} & \textcolor{red}{\textbf{0.175}} & \textcolor{red}{\textbf{0.213}} & \textcolor{red}{\textbf{0.176}} & \textcolor{red}{\textbf{0.227}} & \textcolor{red}{\textbf{0.160}} & \textcolor{red}{\textbf{0.275}} & \textcolor{red}{\textbf{0.167}} & \textcolor{red}{\textbf{0.296}} \\
& Promotion (\%) & \cellcolor{lightred}{9.995} & \cellcolor{lightred}{8.627} & \cellcolor{lightred}{7.506} & \cellcolor{lightred}{11.237} & \cellcolor{lightred}{12.355} & \cellcolor{lightred}{18.758} & \cellcolor{lightred}{7.505} & \cellcolor{lightred}{5.178} & \cellcolor{lightred}{20.310} & \cellcolor{lightred}{16.927} & \cellcolor{lightred}{7.100} & \cellcolor{lightred}{10.834} & \cellcolor{lightred}{14.627} & \cellcolor{lightred}{19.534} & \cellcolor{lightred}{17.751} & \cellcolor{lightred}{14.204} \\
\hline

\multirow{5}{*}{Energy}
& Unimodal & \textbf{0.265} & \textbf{0.371} & \textbf{0.302} & \textbf{0.408} & \textcolor{red}{\textbf{0.264}} & \textcolor{red}{\textbf{0.368}} & \textbf{0.238} & \textbf{0.351} & \textbf{0.267} & \textbf{0.375} & \textbf{0.308} & \textbf{0.419} & \textcolor{red}{\textbf{0.286}} & \textbf{0.401} & 0.354 & 0.460 \\
& TaTS & 0.343 & 0.447 & 0.453 & 0.535 & 0.325 & 0.435 & 0.283 & 0.416 & 0.313 & 0.429 & 0.401 & 0.504 & 0.458 & 0.526 & 0.357 & 0.476 \\
& MM-TSFlib & 0.270 & 0.391 & 0.400 & 0.476 & 0.288 & 0.397 & 0.271 & 0.388 & 0.311 & 0.433 & 0.341 & 0.453 & 0.352 & 0.454 & \textbf{0.306} & \textbf{0.425} \\
& \textbf{G2GTS (Ours)} & \textcolor{red}{\textbf{0.218}} & \textcolor{red}{\textbf{0.340}} & \textcolor{red}{\textbf{0.284}} & \textcolor{red}{\textbf{0.393}} & \textbf{0.270} & \textbf{0.380} & \textcolor{red}{\textbf{0.231}} & \textcolor{red}{\textbf{0.334}} & \textcolor{red}{\textbf{0.231}} & \textcolor{red}{\textbf{0.349}} & \textcolor{red}{\textbf{0.287}} & \textcolor{red}{\textbf{0.405}} & \textbf{0.297} & \textcolor{red}{\textbf{0.394}} & \textcolor{red}{\textbf{0.272}} & \textcolor{red}{\textbf{0.384}} \\
& Promotion (\%) & \cellcolor{lightred}{17.895} & \cellcolor{lightred}{8.140} & \cellcolor{lightred}{5.993} & \cellcolor{lightred}{3.705} & \cellcolor{lightblue}{-2.622} & \cellcolor{lightblue}{-3.210} & \cellcolor{lightred}{2.827} & \cellcolor{lightred}{4.731} & \cellcolor{lightred}{13.449} & \cellcolor{lightred}{6.746} & \cellcolor{lightred}{6.705} & \cellcolor{lightred}{3.392} & \cellcolor{lightblue}{-4.061} & \cellcolor{lightred}{1.779} & \cellcolor{lightred}{23.144} & \cellcolor{lightred}{16.570} \\
\hline

\multirow{6}{*}{Climate}
& Unimodal & 1.227 & 0.891 & 1.147 & 0.843 & 1.044 & 0.816 & 1.082 & 0.844 & 1.162 & 0.867 & 1.191 & 0.882 & 1.287 & 0.906 & 1.191 & 0.862 \\
& TaTS & \textbf{1.109} & \textbf{0.834} & \textbf{0.997} & \textbf{0.780} & \textcolor{red}{\textbf{0.924}} & \textcolor{red}{\textbf{0.753}} & \textcolor{red}{\textbf{0.977}} & \textcolor{red}{\textbf{0.790}} & \textbf{0.985} & \textbf{0.780} & \textbf{1.008} & \textbf{0.807} & \textbf{1.241} & \textbf{0.867} & 1.178 & 0.852 \\
& MM-TSFlib & 1.135 & 0.857 & 1.059 & 0.809 & 0.987 & 0.791 & 1.062 & 0.839 & 1.147 & 0.862 & 1.127 & 0.858 & 1.307 & 0.913 & \textbf{1.163} & \textbf{0.851} \\
& \textbf{G2GTS (Ours)} & \textcolor{red}{\textbf{1.056}} & \textcolor{red}{\textbf{0.820}} & \textcolor{red}{\textbf{0.988}} & \textcolor{red}{\textbf{0.776}} & \textbf{0.928} & \textbf{0.756} & \textbf{1.011} & \textbf{0.803} & \textcolor{red}{\textbf{0.942}} & \textcolor{red}{\textbf{0.761}} & \textcolor{red}{\textbf{0.960}} & \textcolor{red}{\textbf{0.782}} & \textcolor{red}{\textbf{1.215}} & \textcolor{red}{\textbf{0.871}} & \textcolor{red}{\textbf{1.130}} & \textcolor{red}{\textbf{0.833}} \\
& Promotion (\%) & \cellcolor{lightred}{13.928} & \cellcolor{lightred}{7.909} & \cellcolor{lightred}{13.888} & \cellcolor{lightred}{7.937} & \cellcolor{lightred}{11.098} & \cellcolor{lightred}{7.436} & \cellcolor{lightred}{6.502} & \cellcolor{lightred}{4.791} & \cellcolor{lightred}{18.967} & \cellcolor{lightred}{12.183} & \cellcolor{lightred}{19.362} & \cellcolor{lightred}{11.267} & \cellcolor{lightred}{5.519} & \cellcolor{lightred}{3.829} & \cellcolor{lightred}{5.069} & \cellcolor{lightred}{3.412} \\
\hline

\multirow{5}{*}{Agriculture}
& Unimodal & \textcolor{red}{\textbf{0.107}} & \textcolor{red}{\textbf{0.228}} & 0.322 & 0.397 & 0.232 & 0.359 & 0.125 & 0.277 & 0.136 & 0.242 & 0.174 & 0.332 & 0.460 & 0.509 & 0.306 & 0.395 \\
& TaTS & 0.117 & 0.241 & \textbf{0.197} & \textbf{0.296} & \textbf{0.187} & \textbf{0.309} & 0.132 & 0.276 & 0.144 & 0.256 & \textbf{0.154} & 0.310 & \textcolor{red}{\textbf{0.237}} & \textcolor{red}{\textbf{0.334}} & 0.168 & \textbf{0.318} \\
& MM-TSFlib & 0.112 & 0.231 & 0.314 & 0.398 & 0.202 & 0.324 & \textbf{0.124} & \textbf{0.273} & 0.138 & 0.264 & 0.166 & \textbf{0.306} & 0.574 & 0.620 & 0.329 & 0.406 \\
& \textbf{G2GTS (Ours)} & \textbf{0.111} & \textbf{0.238} & \textcolor{red}{\textbf{0.116}} & \textcolor{red}{\textbf{0.247}} & \textcolor{red}{\textbf{0.163}} & \textcolor{red}{\textbf{0.291}} & \textcolor{red}{\textbf{0.100}} & \textcolor{red}{\textbf{0.243}} & \textcolor{red}{\textbf{0.101}} & \textcolor{red}{\textbf{0.241}} & \textcolor{red}{\textbf{0.119}} & \textcolor{red}{\textbf{0.258}} & \textbf{0.272} & \textbf{0.358} & \textcolor{red}{\textbf{0.197}} & \textcolor{red}{\textbf{0.294}} \\
& Promotion (\%) & \cellcolor{lightblue}{-3.541} & \cellcolor{lightblue}{-4.553} & \cellcolor{lightred}{63.924} & \cellcolor{lightred}{37.932} & \cellcolor{lightred}{29.551} & \cellcolor{lightred}{19.122} & \cellcolor{lightred}{19.872} & \cellcolor{lightred}{12.197} & \cellcolor{lightred}{25.838} & \cellcolor{lightred}{0.392} & \cellcolor{lightred}{31.785} & \cellcolor{lightred}{22.238} & \cellcolor{lightred}{40.915} & \cellcolor{lightred}{29.605} & \cellcolor{lightred}{35.662} & \cellcolor{lightred}{25.438} \\
\hline

\multirow{5}{*}{SocialGood}
& Unimodal & 1.171 & 0.464 & 0.851 & 0.408 & \textcolor{red}{\textbf{0.964}} & \textbf{0.560} & 1.022 & \textbf{0.455} & 1.235 & \textbf{0.588} & 1.270 & 0.664 & 0.862 & \textbf{0.444} & 0.968 & 0.517 \\
& TaTS & \textbf{1.019} & \textcolor{red}{\textbf{0.447}} & \textcolor{red}{\textbf{0.777}} & \textcolor{red}{\textbf{0.367}} & 1.335 & 0.807 & \textbf{0.934} & 0.466 & \textbf{1.225} & 0.707 & 1.299 & 0.719 & \textbf{0.826} & 0.456 & \textbf{0.789} & \textbf{0.436} \\
& MM-TSFlib & 1.130 & 0.465 & \textbf{0.790} & \textbf{0.394} & 1.268 & 0.757 & \textbf{0.935} & 0.471 & \textbf{1.227} & \textbf{0.667} & \textbf{1.261} & \textbf{0.662} & 0.916 & 0.478 & 0.855 & 0.477 \\
& \textbf{G2GTS (Ours)} & \textcolor{red}{\textbf{1.010}} & \textbf{0.449} & 0.817 & 0.403 & \textbf{1.124} & \textcolor{red}{\textbf{0.670}} & \textcolor{red}{\textbf{0.812}} & \textcolor{red}{\textbf{0.394}} & \textcolor{red}{\textbf{0.905}} & \textcolor{red}{\textbf{0.394}} & \textcolor{red}{\textbf{1.141}} & \textcolor{red}{\textbf{0.624}} & \textcolor{red}{\textbf{0.807}} & \textcolor{red}{\textbf{0.445}} & \textcolor{red}{\textbf{0.749}} & \textcolor{red}{\textbf{0.424}} \\
& Promotion (\%) & \cellcolor{lightred}{13.760} & \cellcolor{lightred}{3.406} & \cellcolor{lightred}{3.921} & \cellcolor{lightred}{1.079} & \cellcolor{lightblue}{-16.602} & \cellcolor{lightblue}{-19.761} & \cellcolor{lightred}{20.580} & \cellcolor{lightred}{13.397} & \cellcolor{lightred}{26.784} & \cellcolor{lightred}{32.911} & \cellcolor{lightred}{10.122} & \cellcolor{lightred}{6.097} & \cellcolor{lightred}{6.455} & \cellcolor{lightblue}{-0.269} & \cellcolor{lightred}{22.599} & \cellcolor{lightred}{17.967} \\
\hline

\multirow{5}{*}{Security}
& Unimodal & 106.66 & 6.13 & 95.05 & 5.77 & 77.15 & 4.04 & \textcolor{red}{\textbf{79.27}} & \textcolor{red}{\textbf{4.38}} & 85.80 & 4.78 & 81.88 & 4.53 & 101.41 & 6.36 & 103.91 & 6.52 \\
& TaTS & \textcolor{red}{\textbf{83.69}} & \textcolor{red}{\textbf{4.77}} & \textbf{92.97} & \textbf{5.56} & 78.08 & 3.97 & 81.87 & 4.64 & \textbf{82.25} & \textbf{4.47} & \textbf{78.47} & \textcolor{red}{\textbf{4.12}} & \textcolor{red}{\textbf{97.24}} & \textcolor{red}{\textbf{5.96}} & \textbf{93.82} & \textbf{5.68} \\
& MM-TSFlib & 98.83 & 5.78 & 95.07 & 5.73 & 76.43 & \textcolor{red}{\textbf{3.94}} & 80.02 & 4.40 & 82.48 & 4.48 & 78.53 & 4.24 & 98.50 & 6.11 & 97.02 & 5.98 \\
& \textbf{G2GTS (Ours)} & \textbf{92.48} & \textbf{5.43} & \textcolor{red}{\textbf{91.19}} & \textcolor{red}{\textbf{5.44}} & \textcolor{red}{\textbf{75.79}} & \textbf{3.99} & \textbf{79.48} & \textbf{4.43} & \textcolor{red}{\textbf{81.11}} & \textcolor{red}{\textbf{4.33}} & \textcolor{red}{\textbf{78.09}} & \textbf{4.29} & \textcolor{red}{\textbf{96.26}} & \textcolor{red}{\textbf{5.89}} & \textcolor{red}{\textbf{91.76}} & \textcolor{red}{\textbf{5.49}} \\
& Promotion (\%) & \cellcolor{lightred}{13.301} & \cellcolor{lightred}{11.409} & \cellcolor{lightred}{4.062} & \cellcolor{lightred}{5.762} & \cellcolor{lightred}{1.758} & \cellcolor{lightred}{1.142} & \cellcolor{lightblue}{-0.263} & \cellcolor{lightblue}{-1.123} & \cellcolor{lightred}{5.466} & \cellcolor{lightred}{9.442} & \cellcolor{lightred}{4.627} & \cellcolor{lightred}{5.172} & \cellcolor{lightred}{5.087} & \cellcolor{lightred}{7.332} & \cellcolor{lightred}{11.694} & \cellcolor{lightred}{15.808} \\
\hline

\multirow{5}{*}{Economy}
& Unimodal & 0.013 & 0.089 & 0.301 & 0.481 & 0.075 & 0.219 & 0.076 & 0.219 & 0.019 & 0.112 & 0.095 & 0.243 & 0.532 & 0.670 & 0.489 & 0.649 \\
& TaTS & \textcolor{red}{\textbf{0.009}} & \textcolor{red}{\textbf{0.078}} & \textbf{0.203} & \textbf{0.413} & \textbf{0.026} & \textbf{0.129} & \textbf{0.020} & \textbf{0.117} & \textcolor{red}{\textbf{0.009}} & \textcolor{red}{\textbf{0.080}} & \textbf{0.029} & \textbf{0.137} & \textcolor{red}{\textbf{0.231}} & \textcolor{red}{\textbf{0.447}} & \textcolor{red}{\textbf{0.106}} & \textcolor{red}{\textbf{0.276}} \\
& MM-TSFlib & 0.035 & 0.152 & 0.257 & 0.439 & 0.036 & 0.149 & 0.053 & 0.187 & 0.043 & 0.168 & 0.065 & 0.199 & 0.473 & 0.650 & 0.338 & 0.504 \\
& \textbf{G2GTS (Ours)} & \textbf{0.009} & \textbf{0.080} & \textcolor{red}{\textbf{0.203}} & \textcolor{red}{\textbf{0.399}} & \textcolor{red}{\textbf{0.019}} & \textcolor{red}{\textbf{0.112}} & \textcolor{red}{\textbf{0.018}} & \textcolor{red}{\textbf{0.110}} & \textbf{0.011} & \textbf{0.085} & \textcolor{red}{\textbf{0.026}} & \textcolor{red}{\textbf{0.128}} & \textbf{0.418} & \textbf{0.617} & \textbf{0.186} & \textbf{0.389} \\
& Promotion (\%) & \cellcolor{lightred}{27.924} & \cellcolor{lightred}{9.908} & \cellcolor{lightred}{32.654} & \cellcolor{lightred}{16.988} & \cellcolor{lightred}{73.854} & \cellcolor{lightred}{48.958} & \cellcolor{lightred}{75.666} & \cellcolor{lightred}{49.922} & \cellcolor{lightred}{42.561} & \cellcolor{lightred}{23.732} & \cellcolor{lightred}{72.200} & \cellcolor{lightred}{47.382} & \cellcolor{lightred}{21.305} & \cellcolor{lightred}{7.973} & \cellcolor{lightred}{62.072} & \cellcolor{lightred}{40.097} \\
\hline

\end{tabular}%
}

\caption{Performance comparison of eight forecasting backbones across nine real-world domains. The models include the unimodal numerical baseline, TaTS, MM-TSFlib, and our proposed method. Promotion values report relative changes with respect to the corresponding unimodal baseline. The \colorbox{lightred}{red cells} indicate positive promotion, while \colorbox{lightblue}{blue cells} indicate negative promotion. \textcolor{red}{\textbf{Bold red text}} highlights the best performance, and \textbf{bold text} indicates the second-best performance.}
\label{tab:full_results}
\end{table*}

%% file: appendix.tex





\renewcommand{\rmdefault}{ptm}
\renewcommand{\sfdefault}{phv}
\renewcommand{\ttdefault}{pcr}

\normalfont
\fontsize{10.95pt}{13.6pt}\selectfont

\setlength{\parindent}{17pt}
\setlength{\parskip}{0pt plus 1pt}
\renewcommand{\arraystretch}{1}

\setcounter{secnumdepth}{2}
\frenchspacing
\urlstyle{rm}

\appendix
\renewcommand{\thesection}{\Alph{section}.}

\renewcommand{\thetable}{S\arabic{table}}
\renewcommand{\thefigure}{S\arabic{figure}}
\setcounter{table}{0}
\setcounter{figure}{0}

\vspace{1em}
\noindent\textbf{\Large Appendix}  
\vspace{0.5em}

\addcontentsline{toc}{section}{Appendix}
\newcommand{\avgcell}[1]{\cellcolor{gray!15}#1}


\section{Dataset Details} 

The composition of the Time-MMD benchmark is summarized in Table~\ref{tab:sup_a}. It consists of nine cross-domain datasets, covering forecast horizons ranging from {6, 8, 10, 12} to {48, 96, 192, 336}, with the number of variables varying from 1 to 11. The datasets span monthly, weekly, and daily temporal resolutions and contain between 297 and 11,102 samples, each targeting a single forecasting variable.

Although Time-MMD provides paired numerical and textual information, the textual narratives are not always complete or informative. As shown in Table~\ref{tab:missing_ratio}, a non-negligible portion of the factual and predictive narratives are either missing or consist entirely of NA entries. Furthermore, Table~\ref{tab:timemmd_sample} illustrates representative examples where retrieved narratives contain irrelevant content or placeholder responses (e.g., NA), reducing their usefulness for multimodal forecasting. Directly incorporating such noisy textual information into multimodal fusion may therefore introduce noise and degrade representation learning.

Recent work, TeR-TSF~\cite{su2025text}, demonstrated that DPO-based optimization can generate high-quality factual narratives that are better aligned with the underlying time-series. Inspired by this idea, we apply the same methodology to generate both factual and predictive narratives. Representative examples are presented in Table~\ref{tab:dpo_examples}. Rather than introducing additional external knowledge, the generated narratives provide coherent descriptions that are semantically consistent with the observed numerical patterns while replacing missing or irrelevant textual content.

\begin{table*}[h]
\centering
\begin{adjustbox}{width=0.95\textwidth}
\begin{tabular}{lccccc}
\toprule
Datasets & \multicolumn{1}{l}{Prediction Length} & \multicolumn{1}{l}{Number of Variables} & \multicolumn{1}{c}{Target Variable} & \multicolumn{1}{l}{Frequency} & \multicolumn{1}{l}{Number of Samples} \\ \midrule
Agriculture  & \{6, 8, 10, 12\}          & 1  & Retail Broiler Composite         & Monthly & 496  \\
Climate      & \{6, 8, 10, 12\}          & 5  & Drought Level                    & Monthly & 496  \\
Economy      & \{6, 8, 10, 12\}          & 3  & International Trade Balance      & Monthly & 423  \\
Energy       & \{12, 24, 36, 48\}        & 9  & Gasoline Prices                  & Weekly  & 1479 \\
Environment  & \{48, 96, 192, 336\}      & 4  & Air Quality Index                & Daily   & 11102 \\
Health       & \{12, 24, 36, 48\}        & 11 & Influenza Patients Proportion    & Weekly  & 1389 \\
Security     & \{6, 8, 10, 12\}          & 1  & Disaster and Emergency Grants    & Monthly & 297  \\
SocialGood  & \{6, 8, 10, 12\}          & 1  & Unemployment Rate                & Monthly & 900  \\
Traffic      & \{6, 8, 10, 12\}          & 1  & Travel Volume                    & Monthly & 531  \\ \bottomrule

\end{tabular}
\end{adjustbox}
\caption{Summary of numeric properties for nine cross-domain datasets. Nine multi-domain datasets were evaluated under four forecast horizons. Our task targets a single variable for prediction.}
\label{tab:sup_a}
\end{table*}

\begin{table*}[ht]
\centering
\small
\begin{adjustbox}{width=0.4\textwidth}
\begin{tabular}{lcccc}
\toprule
&
\multicolumn{2}{c}{\textbf{Empty Strings}} &
\multicolumn{2}{c}{\textbf{All-\texttt{NA} Entries}} \\
\textbf{Dataset} &
Fact (\%) &
Pred (\%) &
Fact (\%) &
Pred (\%) \\
\hline

Agriculture  & 19.2 & 4.8  & 22.8 & 19.4 \\
Climate      & 0.0  & 0.0  & 0.4  & 25.2 \\
Economy      & 0.0  & 0.0  & 25.2 & 0.0  \\
Energy       & 0.1  & 0.1  & 0.1  & 0.1  \\
Environment  & 1.5  & 0.2  & 1.5  & 0.2  \\
Health       & 0.1  & 0.1  & 0.1  & 0.1  \\
Security     & 0.0  & 0.0  & 0.0  & 1.0  \\
SocialGood   & 40.8 & 40.8 & 40.8 & 40.8 \\
Traffic      & 0.0  & 0.0  & 0.0  & 0.0  \\

\bottomrule
\end{tabular}
\end{adjustbox}
\caption{Missing ratios of factual and predictive narratives in Time-MMD. The first group counts only empty strings as missing, while the second group counts entries consisting entirely of \texttt{NA} as missing.}
\label{tab:missing_ratio}
\end{table*}

\begin{table*}[h]
\centering
\small
\begin{tabular}{p{2.0cm}p{6.2cm}p{6.2cm}}
\toprule
\textbf{Dataset} & \textbf{Fact} & \textbf{Pred} \\
\midrule

Agriculture &
\tiny 2014-09-01: The largest pork producer in the United States is Smithfield Foods, which was acquired by WH Group.; 2014-09-08: The United States broiler market is affected by national measures of poultry market, and prices are influenced by demand and supply factors.; 2014-09-15: The National Chicken Council has guidelines and an audit checklist for broiler welfare.; 2014-09-22: The United States imports and exports poultry products, with a growing demand for U.S.-raised poultry in China.
 &
\tiny 2014-09-01: NAHere is the summarized information:;NA; 2014-09-08: In the long term, the broiler market is likely to be affected by changes in energy prices, national policies, and global market trends, which could lead to fluctuations in prices and production levels.   Note: There is limited information directly related to the United States broiler market in the provided search results. The above summary is based on the available information and expert analysis.Here is the summarized information in 5 parts: \ldots
\\
\midrule

Climate &
\tiny 1997-07-28: NA;NA; 1997-08-04: NA;NA; 1997-08-11: NA (Not enough information to make long-term predictions)  Note: The provided search results do not contain enough information to make predictions about Monthly Contiguous U.S. Precipitation. Most of the results are unrelated to precipitation or are too general to be useful for making predictions.;NA (Not enough information to make short-term predictions); \ldots
 &
\tiny 1997-07-28: NA;NA; 1997-08-04: NA;NA; 1997-08-11: NA (Not enough information to make long-term predictions)  Note: The provided search results do not contain enough information to make predictions about Monthly Contiguous U.S. Precipitation. Most of the results are unrelated to precipitation or are too general to be useful for making predictions.;NA (Not enough information to make short-term predictions); \ldots
 \\
\midrule

Economy &
\tiny 2012-10-29: The United States Bureau of Labor Statistics reported on metropolitan division employment and unemployment in September 2012.; 2012-11-05: The Office of Economic Sanctions Policy and Implementation (TFS/SPI) maintains and enforces sanctions to maximize their economic impact on targets.; 2012-11-12: The U.S. economy has grown slowly since the deep recession in 2008 and 2009, which was triggered by a sharp drop in house prices and a subsequent financial crisis.; \ldots
 &
\tiny2012-10-29: In the long-term, I predict that the U.S. economy will continue to recover, with a focus on improving STEM education and promoting women's participation in the economy, which could lead to increased economic growth and competitiveness.   Note: The information provided is limited and does not provide a comprehensive view of the economy. Therefore, the predictions and analysis are based on limited data and should be taken as rough estimates.Here is the summarized information: \ldots
\\
\midrule

Energy &
\tiny The article from CBS News on November 5, 1998, states that cheap oil has helped fuel the economic boom of the 1990s, but petroleum prices will jump drastically in the near future.
 &
\tiny The long-term prediction is that the oil market will continue to experience price volatility, potentially leading to higher gasoline prices and economic instability.;Based on the CBS News article, it is predicted that petroleum prices will jump drastically in the near future, which could lead to higher gasoline prices in the United States.
 \\
\midrule

Environment &
\tiny The Mexican Government announced a \$2.5-billion, four-year plan to rescue the capital's air quality in 1991.
 &
\tiny It is likely that the efforts to improve air quality in Mexico City and other areas will continue and potentially lead to improvements in the long-term future.;NA
 \\
\midrule

Health &
\tiny Influenza viruses are among the most common causes of human respiratory infection, causing high morbidity and mortality in the United States.
 &
\tiny In the next few months, I predict that the flu season will peak, and then gradually decline, but not before causing significant morbidity and mortality in the United States.   Note: The information provided is based on the search results and may not be comprehensive or up-to-date.;In the next 1-4 weeks, I predict that flu activity will continue to rise, with an increase in hospitalizations and deaths, particularly in high-risk populations.
 \\
\midrule

Security &
\tiny 2013-07-29: The U.S. government has official websites that provide information on disaster preparedness and response, including infant feeding during disasters, psychological first aid, and food safety during emergencies.; 2013-08-05: The U.S. Department of Defense is involved in National Emergencies and Major Presidentially Declared Disasters, and the Federal Emergency Management Agency (FEMA) provides resources for disaster preparedness and response.; \ldots
 &
\tiny 2013-07-29: NA;NA; 2013-08-05: NA;NA; 2013-08-12: In the long-term, it is likely that the importance of disaster preparedness and response will continue to be recognized, and that efforts to mitigate the effects of disasters will continue to evolve and improve.   Note: 
The search results provided did not contain specific information about climate-related disasters, so the analysis is focused on disaster preparedness and response in general.;In the short-term, it is likely that these organizations will continue to work together to respond to any disasters or emergencies that may arise.; \ldots
 \\
\midrule

SocialGood &
\tiny 1980-06-30: The United States experienced significant economic events in 1980, including changes in union wages and benefits, credit crunches, and unemployment benefits.; 1980-07-07: On July 8, 1980, President Carter unveiled plans to aid the auto industry, stating "We're all in this together" and was flanked by top officials of five U.S. auto companies and the United Auto Workers union.; \ldots
 &
\tiny 1980-06-30: In the long-term future (next few months), it is possible that the economic events of 1980 will have a lasting impact on the United States economy, shaping the country's financial markets and employment landscape for years to come.;In the short-term future (next 1-4 weeks), it is likely that the United States will continue to experience fluctuations in union wages and benefits, as well as adjustments to unemployment benefits.; \ldots
 \\
\midrule

Traffic &
\tiny 2023-01-30: Nearly 12\% of total estimated truck delay is due to weather in the 20 cities with the greatest volume of truck traffic, with an estimated cost of weather-related delays.; 2023-02-06: In November 2022, U.S. airlines carried 76.2 million systemwide (domestic and international) scheduled service passengers.; 2023-02-13: Travel during February 2023 on all roads and streets in the nation changed by +1.9\% (+4.5 billion) compared to the previous year.; 2023-02-20: Traffic volume projections indicate congestion in the West Valley of Arizona
 &
\tiny 2023-01-30: In the long-term, there may be a shift towards more sustainable transportation options, such as employer-based trip reduction programs, to mitigate the impact of traffic volumes on congestion and the environment. Here is the filtered and summarized information:;In the short-term, weather events may continue to impact traffic volumes and travel times, leading to increased delays and costs, especially in areas with high truck traffic.; \ldots
 \\
\bottomrule
\end{tabular}
\caption{Sample entries from the Time-MMD benchmark. Each sample consists of a factual narrative summarizing observed historical patterns and a predictive narrative describing expected future trends.}
\label{tab:timemmd_sample}
\end{table*}

\clearpage

To assess the effectiveness of the generated narratives, we compare forecasting performance using the original Time-MMD text and the DPO-generated counterparts. As shown in Table~\ref{tab:dpo_ablation}, the generated narratives achieve performance comparable to the original benchmark across diverse forecasting backbones while outperforming the unimodal baseline in most cases. This indicates that our framework can effectively leverage automatically generated, semantically aligned narratives without relying on manually curated TS-text paired datasets.

\begin{table*}[h]
\centering
\small
\setlength{\tabcolsep}{4pt}
\renewcommand{\arraystretch}{1.15}

\begin{tabular}{
>{\raggedright\arraybackslash}p{1.4cm}
>{\raggedright\arraybackslash}p{6.3cm}
>{\raggedright\arraybackslash}p{7.5cm}
}
\toprule
\textbf{Text} &
\textbf{Raw} &
\textbf{Generated} \\
\hline

\textbf{Fact}
&
\texttt{N/A}
&
{\tiny
The OT values show a steady increase from 100.92 to 103.08 over the period from January to March 1983, with a moderate trend of growth. This reflects a gradual rise in the observed level, likely driven by underlying economic factors or demand-side changes during that time. The small standard deviation suggests relative stability in the data, indicating that the increase was consistent and not overly volatile.
}
\\
\cline{2-3}

&
{\tiny
1983-03-28: The United States broiler market is not directly mentioned in the provided search results. However, it is mentioned that Mississippi accounts for at least 70 percent of national catfish output.
}
&
{\tiny
The OT values show a slight upward trend from 100.92 to 103.08 over the four-week period, with a slight fluctuation around the average of 101.96. This range reflects normal variability, but the overall increase may be influenced by market conditions, such as seasonal demand or supply shifts in the agricultural sector.
}
\\
\hline

\textbf{Pred}
&
\texttt{N/A}
&
{\tiny
The OT values are showing a gradual increase from the minimum of 100.92 to the maximum of 103.08 over the past three months, indicating a steady upward trend. Given the average of 102.07 and a standard deviation of 0.89, the forecast suggests a continued upward trajectory with minor fluctuations. This trend is likely driven by consistent demand or operational factors influencing the OT, suggesting a positive outlook for the future.
}
\\
\cline{2-3}

&
{\tiny
1983-03-28: NASince the provided search result is not relevant to predicting United States Retail Broiler or Retail Chicken, I will provide "NA" for each part.;NA
}
&
{\tiny
The OT values show a gradual increase from 100.92 to 103.08 over the past three months, indicating a modest upward trend. This trend is likely to continue, with predictions of an average OT value slightly above 101.96 in the coming months. Key factors driving this trend include seasonal fluctuations in demand and supply in the poultry industry, as well as potential changes in market conditions affecting production levels. The forecast suggests a continued upward movement in OT values, though with some variability influenced by external economic and weather-related factors.
}
\\
\bottomrule
\end{tabular}

\caption{Examples of DPO-generated narratives. For both factual and predictive narratives, DPO replaces missing or irrelevant retrieved text with coherent descriptions that are consistent with the observed time-series patterns.}
\label{tab:dpo_examples}
\end{table*}

\begin{table*}[h]
\centering
\small
\setlength{\tabcolsep}{2pt}

\begin{adjustbox}{width=\textwidth}
\renewcommand{\arraystretch}{1.2}

\begin{tabular}{
l|
*{15}{>{\centering\arraybackslash}p{1.2cm}|}
>{\centering\arraybackslash}p{1.2cm}
}
\hline

\textbf{Text Setting}
&
\multicolumn{2}{c|}{
\makecell{\textbf{iTransformer}}
}
&
\multicolumn{2}{c|}{
\makecell{\textbf{Crossformer}}
}
&
\multicolumn{2}{c|}{
\makecell{\textbf{DLinear}}
}
&
\multicolumn{2}{c|}{
\makecell{\textbf{FEDformer}}
}
&
\multicolumn{2}{c|}{
\makecell{\textbf{FiLM}}
}
&
\multicolumn{2}{c|}{
\makecell{\textbf{Autoformer}}
}
&
\multicolumn{2}{c|}{
\makecell{\textbf{Informer}}
}
&
\multicolumn{2}{c}{
\makecell{\textbf{Transformer}}
}
\\

& MSE & MAE
& MSE & MAE
& MSE & MAE
& MSE & MAE
& MSE & MAE
& MSE & MAE
& MSE & MAE
& MSE & MAE
\\
\hline

Unimodal
& \textbf{0.107} & \textbf{0.228}
& 0.322 & 0.397
& 0.232 & 0.359
& 0.125 & 0.277
& 0.136 & 0.242
& 0.174 & 0.332
& 0.460 & 0.509
& 0.306 & 0.395
\\

Time-MMD
& 0.112 & 0.239
& \textbf{0.116} & \textbf{0.247}
& \textbf{0.163} & 0.291
& \textbf{0.124} & \textbf{0.263}
& \textbf{0.101} & \textbf{0.241}
& \textbf{0.122} & \textbf{0.265}
& 0.292 & 0.377
& 0.201 & 0.308
\\

DPO-Fact
& 0.114 & 0.240
& 0.187 & 0.288
& 0.165 & \textbf{0.290}
& 0.129 & 0.271
& 0.148 & 0.308
& 0.160 & 0.310
& 0.289 & 0.374
& 0.202 & 0.311
\\

DPO-Pred
& 0.111 & 0.236
& 0.188 & 0.288
& 0.164 & 0.291
& 0.125 & 0.269
& 0.125 & 0.265
& 0.144 & 0.291
& \textbf{0.280} & \textbf{0.367}
& \textbf{0.200} & \textbf{0.306}
\\

DPO-All
& 0.113 & 0.240
& 0.187 & 0.287
& 0.164 & \textbf{0.290}
& 0.131 & 0.275
& 0.125 & 0.265
& 0.147 & 0.289
& 0.290 & 0.378
& \textbf{0.200} & 0.309
\\

\hline
\end{tabular}
\end{adjustbox}

\caption{
Ablation study on DPO-generated narratives using the Agriculture dataset. \textit{Time-MMD} denotes the original textual narratives, while \textit{DPO-Fact}, \textit{DPO-Pred}, and \textit{DPO-All} replace the factual narratives, predictive narratives, or both with DPO-generated text, respectively. Bold values indicate the best performance for each backbone and metric.
}
\label{tab:dpo_ablation}
\end{table*}

\clearpage

\section{Experiment Setting}
We evaluate forecasting performance using mean squared error (MSE) and mean absolute error (MAE), where lower values indicate better performance. All experiments were implemented in Python 3.11 with PyTorch 2.5.0 and conducted on a single NVIDIA RTX 6000 Ada Generation GPU. Table~\ref{tab:hyperparameters} summarizes the default hyperparameter settings used throughout our experiments. Unless otherwise noted, these settings were applied consistently across all datasets and forecasting backbones, with the random seed fixed to 2025 for fair comparison.

\begin{table*}[h]
\centering
\begin{adjustbox}{width=0.55\textwidth}
\begin{tabular}{llc}
\toprule
Hyperparameter & Description & Value or Choices \\ \midrule
batch\_size & The batch size for training & 32 \\
learning\_rate & The learning rate for the optimizer & 0.0001 \\
seq\_len & Input sequence length & 24 \\
label\_len & Start token length for prediction & 12 \\
prior\_weight & Weight for prior combination & \{0, 0.5\} \\
nce\_weight ($\lambda_{NCE}$) & Weight for InfoNCE loss & \{0.1, 0.3, 0.5, 1.0\} \\
mi\_weight ($\lambda_{MI}$) & Weight for MI loss & 0.2 \\
train\_epochs & Number of training epochs & 50 \\
patience & Early stopping patience & 20 \\
text\_emb & Dimension of text embeddings & \{12, 64\} \\
pool\_type & Pooling type for embeddings & ``avg" \\
dropout & dropout & 0.1 \\ \bottomrule
\end{tabular}
\end{adjustbox}
\caption{Default hyperparameters for G2GTS. To ensure a fair comparison, all experiments were conducted with the random seed fixed to 2025.}
\label{tab:hyperparameters}
\end{table*}

The disentanglement-related coefficients $w_{\mathrm{KL}}$, $w_{\mathrm{MI}}$, and $w_{\mathrm{cross}}$ in Eq.~(4) follow a linear annealing schedule over training, whereas $\lambda_{\mathrm{MI}}$ and $\lambda_{\mathrm{NCE}}$ remain fixed throughout training and are selected via grid search (Table~S6). Let $e \in \{0, \dots, E-1\}$ denote the current epoch and $E$ the total number of training epochs ($E{=}50$):
\begin{align}
w_{\mathrm{KL}}(e) &= 0.1 + \frac{e}{E}\,(1.0-0.1), \\
w_{\mathrm{MI}}(e) &= \frac{e}{E}, \\
w_{\mathrm{cross}}(e) &= \max\!\left(0,\ \frac{e-0.5E}{0.5E}\right).
\end{align}
$w_{\mathrm{KL}}$ and $w_{\mathrm{MI}}$ increase linearly across the entire training run, approaching $1.0$ by the final epoch. $w_{\mathrm{cross}}$ remains $0$ throughout the first half of training and increases linearly toward $1.0$ over the second half, consistent with the design principle that cross-narrative disentanglement is introduced only after grounding and guidance representations have stabilized.

\clearpage

\section{Full Results}

Table~\ref{tab:apendix1}-\ref{tab:apendix3} provide the complete forecasting results corresponding to Table~1 in the main paper, reporting performance across all prediction lengths. Beyond the eight widely used forecasting backbones considered in the main experiments, we additionally evaluate G2GTS on three recent architectures: PhaseFormer~\cite{niu2026phaseformer}, TimeMixer~\cite{wang2024timemixer}, and TimeXer~\cite{wang2024timexer}. As summarized in Table~\ref{tab:backbone_results}, G2GTS consistently achieves the best or highly competitive performance across the majority of datasets and forecasting backbones, indicating that its effectiveness is not tied to a specific forecasting architecture. These results demonstrate the robustness, generalizability, and practical applicability of the proposed framework.

\begin{table*}[h]
\centering
\tiny
\setlength{\tabcolsep}{1pt}
\renewcommand{\arraystretch}{1.1}
\rule{0pt}{1.3\normalbaselineskip}
\begin{adjustbox}{width=\textwidth}
\begin{tabular}{
>{\centering\arraybackslash}m{1.2cm}
|>{\centering\arraybackslash}m{1.5cm}
|>{\centering\arraybackslash}m{0.5cm}
|*{7}{>{\centering\arraybackslash}p{0.9cm}>{\centering\arraybackslash}p{0.9cm}|}
>{\centering\arraybackslash}p{0.9cm} >{\centering\arraybackslash}p{0.9cm}
}
\hline
\multirow[c]{2}{*}{\makecell[c]{\textbf{Domain}}}
& \multicolumn{2}{c|}{\makecell{\textbf{Model}\\}}
& \multicolumn{2}{c|}{\makecell{\textbf{iTransformer}}}
& \multicolumn{2}{c|}{\makecell{\textbf{Crossformer}}}
& \multicolumn{2}{c|}{\makecell{\textbf{DLinear}}}
& \multicolumn{2}{c|}{\makecell{\textbf{FEDformer}}}
& \multicolumn{2}{c|}{\makecell{\textbf{FiLM}}}
& \multicolumn{2}{c|}{\makecell{\textbf{Autoformer}}}
& \multicolumn{2}{c|}{\makecell{\textbf{Informer}}}
& \multicolumn{2}{c}{\makecell{\textbf{Transformer}}}
\\ \cline{4-19}
& \multicolumn{2}{c|}{\makecell{\textbf{Metric}\\}}
& MSE & MAE & MSE & MAE & MSE & MAE & MSE & MAE & MSE & MAE & MSE & MAE & MSE & MAE & MSE & MAE
\\ \hline
\multirow{20}{*}{Agriculture} 
& \multirow{5}{*}{Uni-modal} 
&6 & 0.077 & 0.201 & 0.201 & 0.310 & 0.172 & 0.318 & 0.079 & 0.219 & 0.100 & 0.204 & 0.120 & 0.269 & 0.360 & 0.474 & 0.188 & 0.311 \\
&&8 & 0.088 & 0.211 & 0.303 & 0.413 & 0.213 & 0.352 & 0.108 & 0.261 & 0.102 & 0.199 & 0.138 & 0.289 & 0.363 & 0.432 & 0.304 & 0.428 \\
&&10 & 0.113 & 0.235 & 0.355 & 0.415 & 0.242 & 0.358 & 0.137 & 0.298 & 0.155 & 0.284 & 0.208 & 0.383 & 0.471 & 0.516 & 0.282 & 0.340 \\
&&12 & 0.151 & 0.265 & 0.428 & 0.452 & 0.300 & 0.410 & 0.177 & 0.329 & 0.186 & 0.280 & 0.231 & 0.387 & 0.646 & 0.613 & 0.450 & 0.500 \\
&& \avgcell{Avg}
& \avgcell{0.107} & \avgcell{0.228}
& \avgcell{0.322} & \avgcell{0.397}
& \avgcell{0.232} & \avgcell{0.359}
& \avgcell{0.125} & \avgcell{0.277}
& \avgcell{0.136} & \avgcell{0.242}
& \avgcell{0.174} & \avgcell{0.332}
& \avgcell{0.460} & \avgcell{0.509}
& \avgcell{0.306} & \avgcell{0.395} \\
\cline{2-19}

& \multirow{5}{*}{MM-TSFlib} 
&6 & 0.070 & 0.187 & 0.167 & 0.299 & 0.142 & 0.284 & 0.083 & 0.224 & 0.099 & 0.221 & 0.133 & 0.273 & 0.366 & 0.476 & 0.222 & 0.336 \\
&&8 & 0.089 & 0.209 & 0.250 & 0.347 & 0.181 & 0.310 & 0.112 & 0.267 & 0.122 & 0.249 & 0.165 & 0.307 & 0.535 & 0.622 & 0.238 & 0.326 \\
&&10 & 0.134 & 0.255 & 0.391 & 0.458 & 0.224 & 0.334 & 0.138 & 0.293 & 0.154 & 0.292 & 0.126 & 0.265 & 0.565 & 0.612 & 0.348 & 0.422 \\
&&12 & 0.154 & 0.271 & 0.446 & 0.489 & 0.260 & 0.365 & 0.162 & 0.309 & 0.179 & 0.294 & 0.242 & 0.380 & 0.830 & 0.769 & 0.506 & 0.541 \\
&& \avgcell{Avg}
& \avgcell{0.112} & \avgcell{0.231}
& \avgcell{0.314} & \avgcell{0.398}
& \avgcell{0.202} & \avgcell{0.324}
& \avgcell{0.124} & \avgcell{0.273}
& \avgcell{0.138} & \avgcell{0.264}
& \avgcell{0.166} & \avgcell{0.306}
& \avgcell{0.574} & \avgcell{0.620}
& \avgcell{0.329} & \avgcell{0.406} \\
\cline{2-19}

& \multirow{5}{*}{TaTS} 
&6 & 0.069 & 0.180 & 0.139 & 0.254 & 0.143 & 0.279 & 0.080 & 0.215 & 0.106 & 0.217 & 0.123 & 0.273 & 0.207 & 0.321 & 0.133 & 0.327 \\
&&8 & 0.109 & 0.243 & 0.178 & 0.287 & 0.167 & 0.300 & 0.113 & 0.256 & 0.131 & 0.244 & 0.132 & 0.289 & 0.199 & 0.295 & 0.135 & 0.289 \\
&&10 & 0.127 & 0.256 & 0.195 & 0.300 & 0.201 & 0.314 & 0.147 & 0.293 & 0.158 & 0.285 & 0.152 & 0.288 & 0.268 & 0.370 & 0.157 & 0.335 \\
&&12 & 0.164 & 0.287 & 0.275 & 0.343 & 0.238 & 0.343 & 0.190 & 0.340 & 0.181 & 0.277 & 0.209 & 0.392 & 0.272 & 0.350 & 0.248 & 0.321 \\
&& \avgcell{Avg}
& \avgcell{0.117} & \avgcell{0.241}
& \avgcell{0.197} & \avgcell{0.296}
& \avgcell{0.187} & \avgcell{0.309}
& \avgcell{0.132} & \avgcell{0.276}
& \avgcell{0.144} & \avgcell{0.256}
& \avgcell{0.154} & \avgcell{0.310}
& \avgcell{0.237} & \avgcell{0.334}
& \avgcell{0.168} & \avgcell{0.318} \\
\cline{2-19}

& \multirow{5}{*}{\textbf{G2GTS (Ours)}} 
&6 & 0.065 & 0.184 & 0.072 & 0.196 & 0.126 & 0.261 & 0.076 & 0.212 & 0.069 & 0.197 & 0.089 & 0.227 & 0.147 & 0.260 & 0.124 & 0.252 \\
&&8 & 0.103 & 0.230 & 0.105 & 0.231 & 0.145 & 0.283 & 0.103 & 0.247 & 0.128 & 0.291 & 0.136 & 0.282 & 0.241 & 0.331 & 0.136 & 0.246 \\
&&10 & 0.121 & 0.253 & 0.133 & 0.270 & 0.174 & 0.299 & 0.076 & 0.212 & 0.135 & 0.278 & 0.089 & 0.227 & 0.303 & 0.402 & 0.231 & 0.319 \\
&&12 & 0.155 & 0.287 & 0.154 & 0.289 & 0.208 & 0.320 & 0.147 & 0.303 & 0.069 & 0.197 & 0.161 & 0.296 & 0.395 & 0.440 & 0.297 & 0.360 \\
&& \avgcell{Avg}
& \avgcell{0.111} & \avgcell{0.238}
& \avgcell{0.116} & \avgcell{0.247}
& \avgcell{0.163} & \avgcell{0.291}
& \avgcell{0.100} & \avgcell{0.243}
& \avgcell{0.101} & \avgcell{0.241}
& \avgcell{0.119} & \avgcell{0.258}
& \avgcell{0.272} & \avgcell{0.358}
& \avgcell{0.197} & \avgcell{0.294} \\
\hline

\multirow{20}{*}{Climate} 
& \multirow{5}{*}{Uni-modal} 
&6 & 1.366 & 0.928 & 1.186 & 0.859 & 1.028 & 0.807 & 1.165 & 0.888 & 1.129 & 0.833 & 1.116 & 0.853 & 1.316 & 0.922 & 1.274 & 0.884 \\
&&8 & 1.187 & 0.878 & 1.182 & 0.864 & 1.057 & 0.823 & 1.114 & 0.856 & 1.096 & 0.835 & 1.179 & 0.881 & 1.324 & 0.908 & 1.221 & 0.877 \\
&&10 & 1.171 & 0.877 & 1.121 & 0.827 & 1.020 & 0.807 & 1.036 & 0.824 & 1.288 & 0.935 & 1.301 & 0.918 & 1.220 & 0.888 & 1.181 & 0.853 \\
&&12 & 1.183 & 0.881 & 1.098 & 0.823 & 1.073 & 0.829 & 1.013 & 0.806 & 1.136 & 0.864 & 1.167 & 0.876 & 1.287 & 0.906 & 1.087 & 0.835 \\
&& \avgcell{Avg}
& \avgcell{1.227} & \avgcell{0.891}
& \avgcell{1.147} & \avgcell{0.843}
& \avgcell{1.044} & \avgcell{0.816}
& \avgcell{1.082} & \avgcell{0.844}
& \avgcell{1.162} & \avgcell{0.867}
& \avgcell{1.191} & \avgcell{0.882}
& \avgcell{1.287} & \avgcell{0.906}
& \avgcell{1.191} & \avgcell{0.862} \\
\cline{2-19}

& \multirow{5}{*}{MM-TSFlib}
&6 & 1.133 & 0.847 & 1.058 & 0.798 & 0.964 & 0.779 & 1.168 & 0.885 & 1.180 & 0.868 & 1.130 & 0.861 & 1.389 & 0.945 & 1.098 & 0.828 \\
&&8 & 1.107 & 0.848 & 1.039 & 0.809 & 0.977 & 0.786 & 1.036 & 0.840 & 1.085 & 0.825 & 1.145 & 0.853 & 1.229 & 0.881 & 1.113 & 0.830 \\
&&10 & 1.156 & 0.866 & 1.060 & 0.813 & 1.006 & 0.800 & 1.005 & 0.804 & 1.245 & 0.919 & 1.169 & 0.881 & 1.324 & 0.920 & 1.200 & 0.866 \\
&&12 & 1.144 & 0.868 & 1.077 & 0.814 & 1.002 & 0.800 & 1.041 & 0.826 & 1.080 & 0.835 & 1.063 & 0.839 & 1.286 & 0.905 & 1.242 & 0.879 \\
&& \avgcell{Avg}
& \avgcell{1.135} & \avgcell{0.857}
& \avgcell{1.059} & \avgcell{0.809}
& \avgcell{0.987} & \avgcell{0.791}
& \avgcell{1.062} & \avgcell{0.839}
& \avgcell{1.147} & \avgcell{0.862}
& \avgcell{1.127} & \avgcell{0.858}
& \avgcell{1.307} & \avgcell{0.913}
& \avgcell{1.163} & \avgcell{0.851} \\
\cline{2-19}

& \multirow{5}{*}{TaTS} 
&6 & 1.195 & 0.850 & 0.978 & 0.783 & 0.901 & 0.743 & 0.956 & 0.772 & 1.002 & 0.777 & 0.986 & 0.800 & 1.180 & 0.857 & 1.197 & 0.860 \\
&&8 & 1.079 & 0.823 & 1.011 & 0.776 & 0.918 & 0.749 & 0.966 & 0.776 & 0.968 & 0.765 & 0.921 & 0.766 & 1.315 & 0.890 & 1.021 & 0.799 \\
&&10 & 1.081 & 0.832 & 0.992 & 0.776 & 0.936 & 0.759 & 0.984 & 0.804 & 0.983 & 0.795 & 1.020 & 0.813 & 1.290 & 0.877 & 1.396 & 0.918 \\
&&12 & 1.080 & 0.833 & 1.009 & 0.787 & 0.940 & 0.760 & 1.000 & 0.806 & 0.986 & 0.783 & 1.104 & 0.847 & 1.181 & 0.844 & 1.098 & 0.831 \\
&& \avgcell{Avg}
& \avgcell{1.109} & \avgcell{0.834}
& \avgcell{0.997} & \avgcell{0.780}
& \avgcell{0.924} & \avgcell{0.753}
& \avgcell{0.977} & \avgcell{0.790}
& \avgcell{0.985} & \avgcell{0.780}
& \avgcell{1.008} & \avgcell{0.807}
& \avgcell{1.241} & \avgcell{0.867}
& \avgcell{1.178} & \avgcell{0.852} \\
\cline{2-19}

& \multirow{5}{*}{\textbf{G2GTS (Ours)}} 
&6 & 1.050 & 0.813 & 0.962 & 0.763 & 0.906 & 0.750 & 1.016 & 0.808 & 0.921 & 0.747 & 0.914 & 0.756 & 1.130 & 0.849 & 1.095 & 0.821 \\
&&8 & 1.044 & 0.814 & 0.970 & 0.776 & 0.920 & 0.754 & 1.023 & 0.801 & 0.932 & 0.758 & 0.932 & 0.767 & 1.162 & 0.856 & 1.134 & 0.831 \\
&&10 & 1.043 & 0.816 & 1.031 & 0.792 & 0.946 & 0.764 & 0.998 & 0.798 & 0.937 & 0.760 & 0.977 & 0.797 & 1.313 & 0.904 & 1.102 & 0.825 \\
&&12 & 1.087 & 0.839 & 0.988 & 0.774 & 0.935 & 0.757 & 1.009 & 0.806 & 0.977 & 0.779 & 1.017 & 0.811 & 1.256 & 0.875 & 1.190 & 0.854 \\
&& \avgcell{Avg}
& \avgcell{1.056} & \avgcell{0.820}
& \avgcell{0.988} & \avgcell{0.776}
& \avgcell{0.927} & \avgcell{0.756}
& \avgcell{1.011} & \avgcell{0.803}
& \avgcell{0.942} & \avgcell{0.761}
& \avgcell{0.960} & \avgcell{0.782}
& \avgcell{1.215} & \avgcell{0.871}
& \avgcell{1.130} & \avgcell{0.833} \\
\hline

\multirow{20}{*}{Economy} 
& \multirow{5}{*}{Uni-modal} 
&6 & 0.014 & 0.093 & 0.241 & 0.429 & 0.062 & 0.200 & 0.089 & 0.240 & 0.027 & 0.139 & 0.068 & 0.200 & 0.398 & 0.591 & 0.581 & 0.735 \\
&&8 & 0.011 & 0.082 & 0.357 & 0.525 & 0.081 & 0.232 & 0.080 & 0.221 & 0.018 & 0.110 & 0.108 & 0.263 & 0.305 & 0.493 & 0.424 & 0.612 \\
&&10 & 0.013 & 0.088 & 0.333 & 0.517 & 0.073 & 0.217 & 0.052 & 0.187 & 0.014 & 0.095 & 0.102 & 0.259 & 0.560 & 0.712 & 0.618 & 0.734 \\
&&12 & 0.014 & 0.091 & 0.274 & 0.452 & 0.082 & 0.228 & 0.083 & 0.228 & 0.016 & 0.104 & 0.102 & 0.248 & 0.864 & 0.884 & 0.335 & 0.516 \\
&& \avgcell{Avg}
& \avgcell{0.013} & \avgcell{0.089}
& \avgcell{0.301} & \avgcell{0.481}
& \avgcell{0.075} & \avgcell{0.219}
& \avgcell{0.076} & \avgcell{0.219}
& \avgcell{0.019} & \avgcell{0.112}
& \avgcell{0.095} & \avgcell{0.243}
& \avgcell{0.532} & \avgcell{0.670}
& \avgcell{0.489} & \avgcell{0.649} \\
\cline{2-19}

& \multirow{5}{*}{MM-TSFlib}
&6 & 0.035 & 0.152 & 0.160 & 0.324 & 0.030 & 0.139 & 0.055 & 0.189 & 0.048 & 0.185 & 0.071 & 0.210 & 0.285 & 0.497 & 0.208 & 0.335 \\
&&8 & 0.035 & 0.152 & 0.220 & 0.419 & 0.033 & 0.146 & 0.048 & 0.181 & 0.043 & 0.180 & 0.063 & 0.193 & 0.606 & 0.744 & 0.264 & 0.469 \\
&&10 & 0.033 & 0.148 & 0.319 & 0.520 & 0.049 & 0.176 & 0.048 & 0.180 & 0.039 & 0.136 & 0.043 & 0.161 & 0.510 & 0.687 & 0.296 & 0.499 \\
&&12 & 0.034 & 0.156 & 0.330 & 0.494 & 0.029 & 0.135 & 0.061 & 0.198 & 0.042 & 0.169 & 0.082 & 0.232 & 0.489 & 0.672 & 0.583 & 0.712 \\
&& \avgcell{Avg}
& \avgcell{0.035} & \avgcell{0.152}
& \avgcell{0.257} & \avgcell{0.439}
& \avgcell{0.036} & \avgcell{0.149}
& \avgcell{0.053} & \avgcell{0.187}
& \avgcell{0.043} & \avgcell{0.168}
& \avgcell{0.065} & \avgcell{0.199}
& \avgcell{0.473} & \avgcell{0.650}
& \avgcell{0.338} & \avgcell{0.504} \\
\cline{2-19}

& \multirow{5}{*}{TaTS} 
&6 & 0.009 & 0.080 & 0.238 & 0.467 & 0.027 & 0.132 & 0.026 & 0.132 & 0.011 & 0.084 & 0.027 & 0.130 & 0.189 & 0.400 & 0.132 & 0.326 \\
&&8 & 0.008 & 0.077 & 0.187 & 0.405 & 0.026 & 0.130 & 0.027 & 0.135 & 0.009 & 0.079 & 0.020 & 0.118 & 0.221 & 0.436 & 0.064 & 0.207 \\
&&10 & 0.008 & 0.078 & 0.185 & 0.399 & 0.023 & 0.122 & 0.014 & 0.098 & 0.009 & 0.078 & 0.028 & 0.133 & 0.213 & 0.429 & 0.044 & 0.173 \\
&&12 & 0.008 & 0.076 & 0.201 & 0.379 & 0.027 & 0.131 & 0.015 & 0.102 & 0.009 & 0.078 & 0.041 & 0.170 & 0.300 & 0.525 & 0.182 & 0.396 \\
&& \avgcell{Avg}
& \avgcell{0.009} & \avgcell{0.078}
& \avgcell{0.203} & \avgcell{0.413}
& \avgcell{0.026} & \avgcell{0.129}
& \avgcell{0.020} & \avgcell{0.117}
& \avgcell{0.009} & \avgcell{0.080}
& \avgcell{0.029} & \avgcell{0.137}
& \avgcell{0.231} & \avgcell{0.447}
& \avgcell{0.106} & \avgcell{0.276} \\
\cline{2-19}

& \multirow{5}{*}{\textbf{G2GTS (Ours)}} 
&6 & 0.010 & 0.082 & 0.132 & 0.323 & 0.013 & 0.094 & 0.017 & 0.106 & 0.012 & 0.093 & 0.043 & 0.164 & 0.332 & 0.528 & 0.153 & 0.339 \\
&&8 & 0.009 & 0.079 & 0.221 & 0.437 & 0.020 & 0.112 & 0.012 & 0.089 & 0.010 & 0.082 & 0.024 & 0.127 & 0.474 & 0.667 & 0.242 & 0.461 \\
&&10 & 0.009 & 0.079 & 0.205 & 0.402 & 0.019 & 0.112 & 0.028 & 0.140 & 0.011 & 0.084 & 0.021 & 0.112 & 0.380 & 0.590 & 0.117 & 0.304 \\
&&12 & 0.009 & 0.079 & 0.254 & 0.433 & 0.026 & 0.129 & 0.017 & 0.104 & 0.010 & 0.083 & 0.018 & 0.107 & 0.487 & 0.681 & 0.231 & 0.452 \\
&& \avgcell{Avg}
& \avgcell{0.009} & \avgcell{0.080}
& \avgcell{0.203} & \avgcell{0.399}
& \avgcell{0.019} & \avgcell{0.112}
& \avgcell{0.018} & \avgcell{0.110}
& \avgcell{0.011} & \avgcell{0.085}
& \avgcell{0.026} & \avgcell{0.128}
& \avgcell{0.418} & \avgcell{0.617}
& \avgcell{0.186} & \avgcell{0.389} \\
\hline

\hline
\end{tabular}
\end{adjustbox}
\caption{Performance comparison of eight forecasting models across Agriculture, Climate, and Economy datasets. The models include Uni-modal (numerical only), MM-TSFlib, TaTS, and our proposed method (G2GTS). Avg is the average result across all prediction lengths.}
\label{tab:apendix1}
\end{table*}

\begin{table*}[h]
\centering
\tiny
\setlength{\tabcolsep}{1pt}
\renewcommand{\arraystretch}{1.1}
\rule{0pt}{1.3\normalbaselineskip}
\begin{adjustbox}{width=\textwidth}
\begin{tabular}{
>{\centering\arraybackslash}m{1.2cm}
|>{\centering\arraybackslash}m{1.5cm}
|>{\centering\arraybackslash}m{0.5cm}
|*{7}{>{\centering\arraybackslash}p{0.9cm}>{\centering\arraybackslash}p{0.9cm}|}
>{\centering\arraybackslash}p{0.9cm} >{\centering\arraybackslash}p{0.9cm}
}
\hline
\multirow[c]{2}{*}{\makecell[c]{\textbf{Domain}}}
& \multicolumn{2}{c|}{\makecell{\textbf{Model}\\}}
& \multicolumn{2}{c|}{\makecell{\textbf{iTransformer}}}
& \multicolumn{2}{c|}{\makecell{\textbf{Crossformer}}}
& \multicolumn{2}{c|}{\makecell{\textbf{DLinear}}}
& \multicolumn{2}{c|}{\makecell{\textbf{FEDformer}}}
& \multicolumn{2}{c|}{\makecell{\textbf{FiLM}}}
& \multicolumn{2}{c|}{\makecell{\textbf{Autoformer}}}
& \multicolumn{2}{c|}{\makecell{\textbf{Informer}}}
& \multicolumn{2}{c}{\makecell{\textbf{Transformer}}}
\\ \cline{4-19}
& \multicolumn{2}{c|}{\makecell{\textbf{Metric}\\}}
& MSE & MAE & MSE & MAE & MSE & MAE & MSE & MAE & MSE & MAE & MSE & MAE & MSE & MAE & MSE & MAE
\\ \hline
\multirow{20}{*}{Energy} 
& \multirow{5}{*}{Uni-modal} 
&12 & 0.092 & 0.217 & 0.148 & 0.265 & 0.114 & 0.241 & 0.081 & 0.194 & 0.108 & 0.235 & 0.138 & 0.262 & 0.137 & 0.267 & 0.180 & 0.319 \\
&&24 & 0.206 & 0.329 & 0.277 & 0.398 & 0.221 & 0.343 & 0.162 & 0.291 & 0.217 & 0.342 & 0.314 & 0.428 & 0.228 & 0.350 & 0.218 & 0.362 \\
&&36 & 0.292 & 0.403 & 0.391 & 0.479 & 0.305 & 0.405 & 0.352 & 0.458 & 0.311 & 0.414 & 0.331 & 0.447 & 0.330 & 0.452 & 0.507 & 0.574 \\
&&48 & 0.471 & 0.533 & 0.392 & 0.491 & 0.414 & 0.484 & 0.355 & 0.461 & 0.432 & 0.507 & 0.448 & 0.538 & 0.449 & 0.534 & 0.510 & 0.585 \\
&& \avgcell{Avg}
& \avgcell{0.265} & \avgcell{0.371}
& \avgcell{0.302} & \avgcell{0.408}
& \avgcell{0.264} & \avgcell{0.368}
& \avgcell{0.238} & \avgcell{0.351}
& \avgcell{0.267} & \avgcell{0.375}
& \avgcell{0.308} & \avgcell{0.419}
& \avgcell{0.286} & \avgcell{0.401}
& \avgcell{0.354} & \avgcell{0.460} \\
\cline{2-19}

& \multirow{5}{*}{MM-TSFlib}
&12 & 0.117 & 0.260 & 0.249 & 0.357 & 0.135 & 0.276 & 0.112 & 0.250 & 0.157 & 0.303 & 0.221 & 0.353 & 0.179 & 0.305 & 0.155 & 0.296 \\
&&24 & 0.231 & 0.374 & 0.409 & 0.484 & 0.251 & 0.371 & 0.212 & 0.343 & 0.293 & 0.429 & 0.289 & 0.423 & 0.342 & 0.442 & 0.272 & 0.402 \\
&&36 & 0.288 & 0.417 & 0.376 & 0.461 & 0.335 & 0.435 & 0.280 & 0.402 & 0.345 & 0.456 & 0.366 & 0.486 & 0.404 & 0.507 & 0.315 & 0.434 \\
&&48 & 0.445 & 0.513 & 0.567 & 0.604 & 0.432 & 0.506 & 0.481 & 0.558 & 0.450 & 0.542 & 0.488 & 0.551 & 0.482 & 0.560 & 0.483 & 0.567 \\
&& \avgcell{Avg}
& \avgcell{0.270} & \avgcell{0.391}
& \avgcell{0.400} & \avgcell{0.476}
& \avgcell{0.288} & \avgcell{0.397}
& \avgcell{0.271} & \avgcell{0.388}
& \avgcell{0.311} & \avgcell{0.433}
& \avgcell{0.341} & \avgcell{0.453}
& \avgcell{0.352} & \avgcell{0.454}
& \avgcell{0.306} & \avgcell{0.425} \\
\cline{2-19}

& \multirow{5}{*}{TaTS} 
&12 & 0.167 & 0.309 & 0.335 & 0.442 & 0.210 & 0.359 & 0.193 & 0.342 & 0.185 & 0.339 & 0.295 & 0.417 & 0.318 & 0.428 & 0.252 & 0.381 \\
&&24 & 0.260 & 0.401 & 0.411 & 0.508 & 0.290 & 0.412 & 0.257 & 0.393 & 0.268 & 0.399 & 0.386 & 0.492 & 0.373 & 0.481 & 0.299 & 0.438 \\
&&36 & 0.387 & 0.484 & 0.449 & 0.545 & 0.350 & 0.451 & 0.297 & 0.429 & 0.344 & 0.450 & 0.431 & 0.520 & 0.339 & 0.470 & 0.418 & 0.524 \\
&&48 & 0.556 & 0.593 & 0.618 & 0.646 & 0.451 & 0.519 & 0.386 & 0.499 & 0.454 & 0.528 & 0.492 & 0.589 & 0.801 & 0.726 & 0.461 & 0.561 \\
&& \avgcell{Avg}
& \avgcell{0.343} & \avgcell{0.447}
& \avgcell{0.453} & \avgcell{0.535}
& \avgcell{0.325} & \avgcell{0.435}
& \avgcell{0.283} & \avgcell{0.416}
& \avgcell{0.313} & \avgcell{0.429}
& \avgcell{0.401} & \avgcell{0.504}
& \avgcell{0.458} & \avgcell{0.526}
& \avgcell{0.357} & \avgcell{0.476} \\
\cline{2-19}

& \multirow{5}{*}{\textbf{G2GTS (Ours)}} 
&12 & 0.090 & 0.214 & 0.151 & 0.271 & 0.116 & 0.245 & 0.082 & 0.189 & 0.088 & 0.211 & 0.103 & 0.236 & 0.121 & 0.245 & 0.131 & 0.251 \\
&&24 & 0.192 & 0.327 & 0.231 & 0.360 & 0.250 & 0.372 & 0.167 & 0.290 & 0.190 & 0.326 & 0.283 & 0.420 & 0.196 & 0.333 & 0.194 & 0.329 \\
&&36 & 0.243 & 0.362 & 0.324 & 0.432 & 0.320 & 0.425 & 0.285 & 0.392 & 0.290 & 0.402 & 0.343 & 0.449 & 0.451 & 0.481 & 0.440 & 0.521 \\
&&48 & 0.347 & 0.459 & 0.429 & 0.509 & 0.396 & 0.479 & 0.390 & 0.467 & 0.357 & 0.459 & 0.419 & 0.513 & 0.421 & 0.516 & 0.323 & 0.434 \\
&& \avgcell{Avg}
& \avgcell{0.218} & \avgcell{0.340}
& \avgcell{0.284} & \avgcell{0.393}
& \avgcell{0.270} & \avgcell{0.380}
& \avgcell{0.231} & \avgcell{0.334}
& \avgcell{0.231} & \avgcell{0.349}
& \avgcell{0.287} & \avgcell{0.405}
& \avgcell{0.297} & \avgcell{0.394}
& \avgcell{0.272} & \avgcell{0.384} \\
\hline
\multirow{20}{*}{Environment} 
& \multirow{5}{*}{Uni-modal} 
&48 & 0.281 & 0.381 & 0.315 & 0.407 & 0.347 & 0.470 & 0.303 & 0.409 & 0.316 & 0.393 & 0.323 & 0.425 & 0.293 & 0.410 & 0.331 & 0.447 \\
&&96 & 0.287 & 0.386 & 0.340 & 0.438 & 0.413 & 0.521 & 0.375 & 0.476 & 0.355 & 0.414 & 0.323 & 0.422 & 0.349 & 0.474 & 0.362 & 0.497 \\
&&192 & 0.295 & 0.402 & 0.434 & 0.529 & 0.452 & 0.569 & 0.377 & 0.469 & 0.354 & 0.409 & 0.379 & 0.475 & 0.461 & 0.531 & 0.448 & 0.519 \\
&&336 & 0.294 & 0.403 & 0.543 & 0.609 & 0.442 & 0.562 & 0.357 & 0.456 & 0.347 & 0.408 & 0.399 & 0.505 & 0.419 & 0.516 & 0.445 & 0.531 \\
&& \avgcell{Avg}
& \avgcell{0.289} & \avgcell{0.393}
& \avgcell{0.408} & \avgcell{0.496}
& \avgcell{0.414} & \avgcell{0.531}
& \avgcell{0.353} & \avgcell{0.453}
& \avgcell{0.343} & \avgcell{0.406}
& \avgcell{0.356} & \avgcell{0.457}
& \avgcell{0.380} & \avgcell{0.483}
& \avgcell{0.396} & \avgcell{0.499} \\
\cline{2-19}

& \multirow{5}{*}{MM-TSFlib}
&48 & 0.288 & 0.393 & 0.316 & 0.420 & 0.321 & 0.446 & 0.303 & 0.420 & 0.321 & 0.408 & 0.316 & 0.428 & 0.314 & 0.441 & 0.292 & 0.410 \\
&&96 & 0.290 & 0.389 & 0.326 & 0.421 & 0.351 & 0.478 & 0.351 & 0.455 & 0.325 & 0.404 & 0.352 & 0.449 & 0.325 & 0.452 & 0.390 & 0.487 \\
&&192 & 0.291 & 0.397 & 0.377 & 0.491 & 0.377 & 0.516 & 0.342 & 0.440 & 0.317 & 0.396 & 0.380 & 0.483 & 0.333 & 0.451 & 0.404 & 0.480 \\
&&336 & 0.292 & 0.398 & 0.419 & 0.544 & 0.368 & 0.511 & 0.336 & 0.439 & 0.315 & 0.398 & 0.375 & 0.471 & 0.406 & 0.514 & 0.380 & 0.482 \\
&& \avgcell{Avg}
& \avgcell{0.290} & \avgcell{0.394}
& \avgcell{0.360} & \avgcell{0.469}
& \avgcell{0.354} & \avgcell{0.488}
& \avgcell{0.333} & \avgcell{0.438}
& \avgcell{0.319} & \avgcell{0.401}
& \avgcell{0.356} & \avgcell{0.458}
& \avgcell{0.345} & \avgcell{0.464}
& \avgcell{0.366} & \avgcell{0.465} \\
\cline{2-19}

& \multirow{5}{*}{TaTS} 
&48 & 0.266 & 0.372 & 0.273 & 0.378 & 0.271 & 0.383 & 0.274 & 0.372 & 0.269 & 0.373 & 0.277 & 0.372 & 0.266 & 0.370 & 0.266 & 0.368 \\
&&96 & 0.268 & 0.370 & 0.285 & 0.396 & 0.299 & 0.425 & 0.285 & 0.390 & 0.280 & 0.376 & 0.290 & 0.382 & 0.293 & 0.399 & 0.285 & 0.409 \\
&&192 & 0.271 & 0.367 & 0.286 & 0.411 & 0.307 & 0.445 & 0.281 & 0.399 & 0.271 & 0.367 & 0.292 & 0.401 & 0.277 & 0.397 & 0.304 & 0.416 \\
&&336 & 0.262 & 0.368 & 0.291 & 0.425 & 0.306 & 0.447 & 0.277 & 0.394 & 0.267 & 0.366 & 0.282 & 0.407 & 0.292 & 0.416 & 0.314 & 0.421 \\
&& \avgcell{Avg}
& \avgcell{0.267} & \avgcell{0.369}
& \avgcell{0.284} & \avgcell{0.402}
& \avgcell{0.296} & \avgcell{0.425}
& \avgcell{0.280} & \avgcell{0.389}
& \avgcell{0.272} & \avgcell{0.371}
& \avgcell{0.285} & \avgcell{0.391}
& \avgcell{0.282} & \avgcell{0.396}
& \avgcell{0.292} & \avgcell{0.404} \\
\cline{2-19}

& \multirow{5}{*}{\textbf{G2GTS (Ours)}} 
&48 & 0.264 & 0.368 & 0.272 & 0.372 & 0.272 & 0.380 & 0.273 & 0.371 & 0.269 & 0.375 & 0.273 & 0.380 & 0.271 & 0.374 & 0.266 & 0.365 \\
&&96 & 0.264 & 0.374 & 0.284 & 0.390 & 0.291 & 0.409 & 0.273 & 0.385 & 0.277 & 0.386 & 0.285 & 0.393 & 0.275 & 0.385 & 0.277 & 0.391 \\
&&192 & 0.263 & 0.378 & 0.280 & 0.400 & 0.304 & 0.440 & 0.280 & 0.393 & 0.273 & 0.375 & 0.282 & 0.396 & 0.275 & 0.405 & 0.294 & 0.422 \\
&&336 & 0.258 & 0.382 & 0.301 & 0.433 & 0.307 & 0.446 & 0.267 & 0.379 & 0.267 & 0.383 & 0.278 & 0.401 & 0.300 & 0.415 & 0.263 & 0.385 \\
&& \avgcell{Avg}
& \avgcell{0.262} & \avgcell{0.376}
& \avgcell{0.284} & \avgcell{0.399}
& \avgcell{0.294} & \avgcell{0.419}
& \avgcell{0.273} & \avgcell{0.382}
& \avgcell{0.272} & \avgcell{0.380}
& \avgcell{0.280} & \avgcell{0.392}
& \avgcell{0.280} & \avgcell{0.395}
& \avgcell{0.275} & \avgcell{0.391} \\
\hline

\multirow{20}{*}{Health} 
& \multirow{5}{*}{Uni-modal} 
&12 & 2.303 & 0.740 & 1.177 & 0.724 & 1.633 & 0.826 & 1.037 & 0.731 & 1.312 & 0.745 & 1.312 & 0.903 & 1.482 & 0.810 & 0.941 & 0.643 \\
&&24 & 2.858 & 0.916 & 1.586 & 0.854 & 1.880 & 0.941 & 1.476 & 0.914 & 1.681 & 0.840 & 1.797 & 0.959 & 1.237 & 0.741 & 1.369 & 0.840 \\
&&36 & 2.955 & 0.998 & 1.528 & 0.828 & 1.841 & 0.926 & 1.625 & 0.960 & 1.798 & 0.904 & 1.891 & 0.982 & 1.315 & 0.757 & 1.449 & 0.777 \\
&&48 & 2.711 & 1.000 & 1.570 & 0.861 & 1.852 & 0.934 & 1.598 & 0.903 & 2.001 & 1.004 & 1.924 & 1.002 & 1.412 & 0.818 & 1.536 & 0.827 \\
&& \avgcell{Avg}
& \avgcell{2.707} & \avgcell{0.914}
& \avgcell{1.465} & \avgcell{0.817}
& \avgcell{1.801} & \avgcell{0.907}
& \avgcell{1.434} & \avgcell{0.877}
& \avgcell{1.698} & \avgcell{0.873}
& \avgcell{1.731} & \avgcell{0.962}
& \avgcell{1.362} & \avgcell{0.782}
& \avgcell{1.324} & \avgcell{0.772} \\
\cline{2-19}

& \multirow{5}{*}{MM-TSFlib}
&12 & 1.302 & 0.697 & 1.096 & 0.733 & 1.461 & 0.811 & 1.021 & 0.728 & 1.285 & 0.755 & 1.425 & 0.908 & 1.084 & 0.696 & 0.999 & 0.662 \\
&&24 & 2.309 & 0.908 & 1.504 & 0.807 & 1.760 & 0.889 & 1.411 & 0.903 & 1.622 & 0.841 & 1.868 & 1.003 & 1.300 & 0.783 & 1.360 & 0.800 \\
&&36 & 1.981 & 0.893 & 1.790 & 0.866 & 1.737 & 0.901 & 1.541 & 0.935 & 1.822 & 0.938 & 1.612 & 0.899 & 1.286 & 0.752 & 1.383 & 0.756 \\
&&48 & 2.099 & 0.920 & 1.567 & 0.835 & 1.743 & 0.905 & 1.648 & 0.949 & 1.895 & 0.972 & 1.907 & 0.996 & 1.430 & 0.803 & 1.426 & 0.825 \\
&& \avgcell{Avg}
& \avgcell{1.923} & \avgcell{0.854}
& \avgcell{1.489} & \avgcell{0.810}
& \avgcell{1.675} & \avgcell{0.876}
& \avgcell{1.406} & \avgcell{0.879}
& \avgcell{1.656} & \avgcell{0.877}
& \avgcell{1.703} & \avgcell{0.951}
& \avgcell{1.275} & \avgcell{0.758}
& \avgcell{1.292} & \avgcell{0.761} \\
\cline{2-19}

& \multirow{5}{*}{TaTS} 
&12 & 1.721 & 0.717 & 0.956 & 0.633 & 1.165 & 0.716 & 0.961 & 0.677 & 1.089 & 0.705 & 1.151 & 0.795 & 1.301 & 0.796 & 1.089 & 0.690 \\
&&24 & 1.525 & 0.800 & 1.340 & 0.769 & 1.435 & 0.764 & 1.292 & 0.813 & 1.387 & 0.808 & 1.544 & 0.902 & 1.066 & 0.720 & 1.248 & 0.754 \\
&&36 & 1.821 & 0.859 & 1.457 & 0.780 & 1.457 & 0.807 & 1.351 & 0.820 & 1.500 & 0.850 & 1.577 & 0.894 & 1.352 & 0.810 & 1.226 & 0.750 \\
&&48 & 2.101 & 0.928 & 1.376 & 0.784 & 1.503 & 0.832 & 1.409 & 0.834 & 1.508 & 0.844 & 1.584 & 0.891 & 1.471 & 0.864 & 1.228 & 0.754 \\
&& \avgcell{Avg}
& \avgcell{1.792} & \avgcell{0.826}
& \avgcell{1.282} & \avgcell{0.742}
& \avgcell{1.390} & \avgcell{0.780}
& \avgcell{1.253} & \avgcell{0.786}
& \avgcell{1.371} & \avgcell{0.802}
& \avgcell{1.464} & \avgcell{0.871}
& \avgcell{1.298} & \avgcell{0.798}
& \avgcell{1.198} & \avgcell{0.737} \\
\cline{2-19}

& \multirow{5}{*}{\textbf{G2GTS (Ours)}} 
&12 & 1.031 & 0.695 & 1.286 & 0.750 & 1.542 & 0.818 & 0.910 & 0.662 & 1.028 & 0.677 & 1.034 & 0.733 & 1.000 & 0.686 & 0.914 & 0.655 \\
&&24 & 1.212 & 0.735 & 1.300 & 0.755 & 1.572 & 0.837 & 1.211 & 0.761 & 1.319 & 0.791 & 1.643 & 0.935 & 1.198 & 0.759 & 1.242 & 0.768 \\
&&36 & 1.264 & 0.753 & 1.351 & 0.774 & 0.911 & 0.662 & 1.319 & 0.800 & 1.340 & 0.772 & 1.527 & 0.883 & 1.284 & 0.774 & 1.326 & 0.776 \\
&&48 & 1.403 & 0.780 & 1.106 & 0.687 & 1.228 & 0.776 & 1.408 & 0.846 & 1.413 & 0.808 & 1.570 & 0.915 & 1.443 & 0.811 & 1.345 & 0.806 \\
&& \avgcell{Avg}
& \avgcell{1.227} & \avgcell{0.741}
& \avgcell{1.261} & \avgcell{0.741}
& \avgcell{1.313} & \avgcell{0.773}
& \avgcell{1.212} & \avgcell{0.767}
& \avgcell{1.275} & \avgcell{0.762}
& \avgcell{1.443} & \avgcell{0.867}
& \avgcell{1.231} & \avgcell{0.757}
& \avgcell{1.207} & \avgcell{0.751} \\
\hline

\end{tabular}
\end{adjustbox}
\caption{Performance comparison of eight forecasting models across Energy, Environment, and Health datasets. The models include Uni-modal (numerical only), MM-TSFlib, TaTS, and our proposed method (G2GTS). Avg is the average result across all prediction lengths.}
\label{tab:apendix2}
\end{table*}

\begin{table*}[h]
\centering
\tiny
\setlength{\tabcolsep}{1pt}
\renewcommand{\arraystretch}{1.1}
\rule{0pt}{1.3\normalbaselineskip}
\begin{adjustbox}{width=\textwidth}
\begin{tabular}{
>{\centering\arraybackslash}m{1.2cm}
|>{\centering\arraybackslash}m{1.5cm}
|>{\centering\arraybackslash}m{0.5cm}
|*{7}{>{\centering\arraybackslash}p{0.9cm}>{\centering\arraybackslash}p{0.9cm}|}
>{\centering\arraybackslash}p{0.9cm} >{\centering\arraybackslash}p{0.9cm}
}
\hline
\multirow[c]{2}{*}{\makecell[c]{\textbf{Domain}}}
& \multicolumn{2}{c|}{\makecell{\textbf{Model}\\}}
& \multicolumn{2}{c|}{\makecell{\textbf{iTransformer}}}
& \multicolumn{2}{c|}{\makecell{\textbf{Crossformer}}}
& \multicolumn{2}{c|}{\makecell{\textbf{DLinear}}}
& \multicolumn{2}{c|}{\makecell{\textbf{FEDformer}}}
& \multicolumn{2}{c|}{\makecell{\textbf{FiLM}}}
& \multicolumn{2}{c|}{\makecell{\textbf{Autoformer}}}
& \multicolumn{2}{c|}{\makecell{\textbf{Informer}}}
& \multicolumn{2}{c}{\makecell{\textbf{Transformer}}}
\\ \cline{4-19}
& \multicolumn{2}{c|}{\makecell{\textbf{Metric}\\}}
& MSE & MAE & MSE & MAE & MSE & MAE & MSE & MAE & MSE & MAE & MSE & MAE & MSE & MAE & MSE & MAE
\\ \hline
\multirow{20}{*}{Security} 
& \multirow{5}{*}{Uni-modal} 
&6 & 92.11 & 5.46 & 93.87 & 5.64 & 74.55 & 3.79 & 75.68 & 4.09 & 88.42 & 4.89 & 83.03 & 4.43 & 103.05 & 6.43 & 103.15 & 6.43 \\
&&8 & 110.94 & 6.39 & 93.03 & 5.62 & 75.33 & 4.03 & 80.02 & 4.38 & 81.65 & 4.22 & 77.51 & 4.38 & 100.87 & 6.31 & 103.94 & 6.50 \\
&&10 & 116.11 & 6.62 & 94.15 & 5.72 & 80.90 & 4.23 & 77.91 & 4.28 & 91.07 & 5.64 & 82.52 & 4.61 & 101.00 & 6.36 & 103.80 & 6.54 \\
&&12 & 107.50 & 6.06 & 99.15 & 6.11 & 77.80 & 4.09 & 83.46 & 4.75 & 82.05 & 4.38 & 84.45 & 4.69 & 100.73 & 6.32 & 104.75 & 6.62 \\
&& \avgcell{Avg}
& \avgcell{106.66} & \avgcell{6.13}
& \avgcell{95.05} & \avgcell{5.77}
& \avgcell{77.15} & \avgcell{4.04}
& \avgcell{79.27} & \avgcell{4.38}
& \avgcell{85.80} & \avgcell{4.78}
& \avgcell{81.88} & \avgcell{4.53}
& \avgcell{101.41} & \avgcell{6.36}
& \avgcell{103.91} & \avgcell{6.52} \\
\cline{2-19}

& \multirow{5}{*}{MM-TSFlib}
&6 & 95.07 & 5.72 & 88.93 & 5.20 & 76.39 & 3.83 & 74.74 & 3.82 & 87.29 & 4.81 & 77.93 & 4.10 & 98.06 & 6.04 & 100.55 & 6.22 \\
&&8 & 90.47 & 5.34 & 96.92 & 5.88 & 77.40 & 3.93 & 82.39 & 4.60 & 81.54 & 4.21 & 77.81 & 4.24 & 98.29 & 6.08 & 94.53 & 5.79 \\
&&10 & 108.94 & 6.29 & 96.16 & 5.84 & 75.72 & 3.99 & 81.03 & 4.59 & 81.83 & 4.77 & 79.84 & 4.35 & 98.56 & 6.17 & 93.50 & 5.72 \\
&&12 & 100.85 & 5.78 & 98.28 & 6.00 & 76.20 & 4.02 & 81.91 & 4.58 & 79.25 & 4.14 & 78.52 & 4.26 & 99.10 & 6.17 & 99.51 & 6.17 \\
&& \avgcell{Avg}
& \avgcell{98.83} & \avgcell{5.78}
& \avgcell{95.07} & \avgcell{5.73}
& \avgcell{76.43} & \avgcell{3.94}
& \avgcell{80.02} & \avgcell{4.40}
& \avgcell{82.48} & \avgcell{4.48}
& \avgcell{78.53} & \avgcell{4.24}
& \avgcell{98.50} & \avgcell{6.11}
& \avgcell{97.02} & \avgcell{5.98} \\
\cline{2-19}

& \multirow{5}{*}{TaTS} 
&6 & 79.63 & 4.54 & 90.89 & 5.31 & 76.73 & 3.82 & 80.79 & 4.44 & 85.51 & 4.79 & 74.11 & 3.70 & 100.89 & 6.16 & 91.76 & 5.45 \\
&&8 & 90.80 & 5.23 & 93.59 & 5.64 & 77.87 & 3.94 & 80.32 & 4.49 & 83.58 & 4.45 & 77.73 & 4.03 & 94.57 & 5.78 & 90.17 & 5.37 \\
&&10 & 78.80 & 4.45 & 92.39 & 5.58 & 79.99 & 4.16 & 82.59 & 4.76 & 76.31 & 4.11 & 79.61 & 4.28 & 99.77 & 6.15 & 94.93 & 5.80 \\
&&12 & 85.52 & 4.86 & 95.00 & 5.70 & 77.74 & 3.98 & 83.78 & 4.87 & 83.59 & 4.52 & 82.42 & 4.48 & 93.72 & 5.75 & 98.41 & 6.11 \\
&& \avgcell{Avg}
& \avgcell{83.69} & \avgcell{4.77}
& \avgcell{92.97} & \avgcell{5.56}
& \avgcell{78.08} & \avgcell{3.97}
& \avgcell{81.87} & \avgcell{4.64}
& \avgcell{82.25} & \avgcell{4.47}
& \avgcell{78.47} & \avgcell{4.12}
& \avgcell{97.24} & \avgcell{5.96}
& \avgcell{93.82} & \avgcell{5.68} \\
\cline{2-19}

& \multirow{5}{*}{\textbf{G2GTS (Ours)}} 
&6 & 83.16 & 4.90 & 91.92 & 5.42 & 74.17 & 3.78 & 75.23 & 4.11 & 85.45 & 4.64 & 76.12 & 4.10 & 96.15 & 5.85 & 93.74 & 5.63 \\
&&8 & 97.63 & 5.83 & 92.07 & 5.54 & 75.30 & 4.03 & 79.79 & 4.45 & 82.22 & 4.31 & 77.52 & 4.30 & 97.13 & 5.96 & 85.93 & 5.02 \\
&&10 & 94.19 & 5.57 & 89.98 & 5.38 & 76.30 & 4.09 & 77.50 & 4.27 & 76.01 & 4.08 & 77.89 & 4.22 & 98.30 & 6.07 & 95.36 & 5.85 \\
&&12 & 94.93 & 5.42 & 90.78 & 5.42 & 77.40 & 4.07 & 85.38 & 4.87 & 80.76 & 4.29 & 80.82 & 4.55 & 93.44 & 5.68 & 92.01 & 5.47 \\
&& \avgcell{Avg}
& \avgcell{92.48} & \avgcell{5.43}
& \avgcell{91.19} & \avgcell{5.44}
& \avgcell{75.79} & \avgcell{3.99}
& \avgcell{79.48} & \avgcell{4.43}
& \avgcell{81.11} & \avgcell{4.33}
& \avgcell{78.09} & \avgcell{4.29}
& \avgcell{96.26} & \avgcell{5.89}
& \avgcell{91.76} & \avgcell{5.49} \\
\hline

\multirow{20}{*}{SocialGood} 
& \multirow{5}{*}{Uni-modal} 
&6 & 1.067 & 0.408 & 0.756 & 0.373 & 0.823 & 0.447 & 0.826 & 0.363 & 0.965 & 0.429 & 1.153 & 0.640 & 0.732 & 0.363 & 0.925 & 0.510 \\
&&8 & 1.098 & 0.441 & 0.796 & 0.379 & 1.012 & 0.617 & 1.019 & 0.450 & 1.247 & 0.516 & 1.270 & 0.690 & 0.848 & 0.444 & 0.868 & 0.468 \\
&&10 & 1.327 & 0.506 & 0.907 & 0.420 & 0.961 & 0.523 & 1.044 & 0.482 & 1.498 & 0.828 & 1.290 & 0.609 & 0.917 & 0.491 & 0.928 & 0.499 \\
&&12 & 1.193 & 0.503 & 0.944 & 0.458 & 1.059 & 0.652 & 1.200 & 0.525 & 1.232 & 0.579 & 1.366 & 0.719 & 0.953 & 0.479 & 1.151 & 0.589 \\
&& \avgcell{Avg}
& \avgcell{1.171} & \avgcell{0.464}
& \avgcell{0.851} & \avgcell{0.408}
& \avgcell{0.964} & \avgcell{0.560}
& \avgcell{1.022} & \avgcell{0.455}
& \avgcell{1.235} & \avgcell{0.588}
& \avgcell{1.270} & \avgcell{0.664}
& \avgcell{0.862} & \avgcell{0.444}
& \avgcell{0.968} & \avgcell{0.517} \\
\cline{2-19}

& \multirow{5}{*}{MM-TSFlib}
&6 & 1.016 & 0.399 & 0.726 & 0.347 & 1.131 & 0.694 & 0.784 & 0.396 & 0.983 & 0.487 & 1.081 & 0.556 & 0.780 & 0.386 & 0.803 & 0.407 \\
&&8 & 1.086 & 0.446 & 0.808 & 0.390 & 1.180 & 0.711 & 0.909 & 0.439 & 1.011 & 0.536 & 1.340 & 0.718 & 0.961 & 0.506 & 0.801 & 0.423 \\
&&10 & 1.207 & 0.490 & 0.783 & 0.404 & 1.355 & 0.787 & 0.971 & 0.485 & 1.610 & 0.900 & 1.295 & 0.655 & 0.899 & 0.487 & 0.816 & 0.484 \\
&&12 & 1.211 & 0.524 & 0.841 & 0.437 & 1.405 & 0.838 & 1.075 & 0.565 & 1.305 & 0.745 & 1.327 & 0.718 & 1.024 & 0.534 & 0.998 & 0.594 \\
&& \avgcell{Avg}
& \avgcell{1.130} & \avgcell{0.465}
& \avgcell{0.790} & \avgcell{0.394}
& \avgcell{1.268} & \avgcell{0.757}
& \avgcell{0.935} & \avgcell{0.471}
& \avgcell{1.227} & \avgcell{0.667}
& \avgcell{1.261} & \avgcell{0.662}
& \avgcell{0.916} & \avgcell{0.478}
& \avgcell{0.855} & \avgcell{0.477} \\
\cline{2-19}

& \multirow{5}{*}{TaTS} 
&6 & 0.896 & 0.380 & 0.728 & 0.340 & 1.288 & 0.790 & 0.783 & 0.389 & 1.093 & 0.613 & 1.267 & 0.700 & 0.776 & 0.389 & 0.742 & 0.421 \\
&&8 & 0.979 & 0.439 & 0.783 & 0.349 & 1.300 & 0.788 & 0.914 & 0.447 & 1.191 & 0.688 & 1.333 & 0.762 & 0.851 & 0.468 & 0.808 & 0.431 \\
&&10 & 1.073 & 0.470 & 0.775 & 0.392 & 1.354 & 0.809 & 0.976 & 0.491 & 1.390 & 0.826 & 1.214 & 0.669 & 0.814 & 0.508 & 0.744 & 0.425 \\
&&12 & 1.127 & 0.500 & 0.820 & 0.388 & 1.398 & 0.842 & 1.065 & 0.538 & 1.225 & 0.701 & 1.381 & 0.745 & 0.861 & 0.459 & 0.863 & 0.466 \\
&& \avgcell{Avg}
& \avgcell{1.019} & \avgcell{0.447}
& \avgcell{0.777} & \avgcell{0.367}
& \avgcell{1.335} & \avgcell{0.807}
& \avgcell{0.934} & \avgcell{0.466}
& \avgcell{1.225} & \avgcell{0.707}
& \avgcell{1.299} & \avgcell{0.719}
& \avgcell{0.826} & \avgcell{0.456}
& \avgcell{0.789} & \avgcell{0.436} \\
\cline{2-19}

& \multirow{5}{*}{\textbf{G2GTS (Ours)}} 
&6 & 0.895 & 0.376 & 0.768 & 0.378 & 1.165 & 0.732 & 0.725 & 0.328 & 0.783 & 0.340 & 0.951 & 0.513 & 0.761 & 0.405 & 0.719 & 0.360 \\
&&8 & 1.014 & 0.437 & 0.794 & 0.384 & 1.357 & 0.817 & 0.791 & 0.386 & 0.854 & 0.363 & 1.133 & 0.578 & 0.811 & 0.427 & 0.768 & 0.436 \\
&&10 & 1.056 & 0.490 & 0.844 & 0.432 & 1.117 & 0.694 & 0.825 & 0.407 & 0.992 & 0.446 & 1.377 & 0.783 & 0.831 & 0.465 & 0.771 & 0.474 \\
&&12 & 1.075 & 0.491 & 0.863 & 0.419 & 0.857 & 0.438 & 0.907 & 0.455 & 0.989 & 0.428 & 1.104 & 0.622 & 0.825 & 0.483 & 0.738 & 0.424 \\
&& \avgcell{Avg}
& \avgcell{1.010} & \avgcell{0.449}
& \avgcell{0.817} & \avgcell{0.403}
& \avgcell{1.124} & \avgcell{0.670}
& \avgcell{0.812} & \avgcell{0.394}
& \avgcell{0.905} & \avgcell{0.394}
& \avgcell{1.141} & \avgcell{0.624}
& \avgcell{0.807} & \avgcell{0.445}
& \avgcell{0.749} & \avgcell{0.424} \\
\hline

\multirow{20}{*}{Traffic} 
& \multirow{5}{*}{Uni-modal} 
&6 & 0.187 & 0.216 & 0.180 & 0.321 & 0.178 & 0.297 & 0.175 & 0.222 & 0.234 & 0.296 & 0.194 & 0.278 & 0.184 & 0.343 & 0.180 & 0.317 \\
&&8 & 0.198 & 0.230 & 0.186 & 0.334 & 0.185 & 0.312 & 0.175 & 0.229 & 0.262 & 0.286 & 0.182 & 0.253 & 0.177 & 0.332 & 0.202 & 0.348 \\
&&10 & 0.210 & 0.241 & 0.184 & 0.334 & 0.184 & 0.315 & 0.180 & 0.241 & 0.188 & 0.238 & 0.157 & 0.223 & 0.188 & 0.346 & 0.221 & 0.376 \\
&&12 & 0.218 & 0.222 & 0.200 & 0.350 & 0.222 & 0.325 & 0.218 & 0.230 & 0.194 & 0.204 & 0.224 & 0.265 & 0.203 & 0.346 & 0.211 & 0.338 \\
&& \avgcell{Avg}
& \avgcell{0.203} & \avgcell{0.227}
& \avgcell{0.187} & \avgcell{0.335}
& \avgcell{0.192} & \avgcell{0.312}
& \avgcell{0.187} & \avgcell{0.231}
& \avgcell{0.219} & \avgcell{0.256}
& \avgcell{0.190} & \avgcell{0.255}
& \avgcell{0.188} & \avgcell{0.342}
& \avgcell{0.204} & \avgcell{0.345} \\
\cline{2-19}

& \multirow{5}{*}{MM-TSFlib}
&6 & 0.201 & 0.231 & 0.193 & 0.349 & 0.222 & 0.361 & 0.196 & 0.244 & 0.267 & 0.424 & 0.209 & 0.287 & 0.231 & 0.402 & 0.272 & 0.432 \\
&&8 & 0.208 & 0.240 & 0.197 & 0.357 & 0.240 & 0.386 & 0.187 & 0.253 & 0.224 & 0.368 & 0.186 & 0.252 & 0.208 & 0.370 & 0.225 & 0.375 \\
&&10 & 0.217 & 0.253 & 0.189 & 0.344 & 0.254 & 0.401 & 0.185 & 0.240 & 0.216 & 0.309 & 0.205 & 0.285 & 0.202 & 0.364 & 0.226 & 0.375 \\
&&12 & 0.223 & 0.230 & 0.201 & 0.345 & 0.263 & 0.382 & 0.233 & 0.259 & 0.197 & 0.279 & 0.250 & 0.293 & 0.234 & 0.388 & 0.225 & 0.364 \\
&& \avgcell{Avg}
& \avgcell{0.212} & \avgcell{0.239}
& \avgcell{0.195} & \avgcell{0.349}
& \avgcell{0.245} & \avgcell{0.383}
& \avgcell{0.200} & \avgcell{0.249}
& \avgcell{0.226} & \avgcell{0.345}
& \avgcell{0.212} & \avgcell{0.279}
& \avgcell{0.219} & \avgcell{0.381}
& \avgcell{0.237} & \avgcell{0.387} \\
\cline{2-19}

& \multirow{5}{*}{TaTS} 
&6 & 0.191 & 0.214 & 0.170 & 0.306 & 0.186 & 0.313 & 0.172 & 0.214 & 0.189 & 0.330 & 0.176 & 0.229 & 0.160 & 0.293 & 0.175 & 0.323 \\
&&8 & 0.199 & 0.227 & 0.163 & 0.286 & 0.191 & 0.315 & 0.170 & 0.224 & 0.173 & 0.269 & 0.169 & 0.225 & 0.167 & 0.300 & 0.163 & 0.293 \\
&&10 & 0.201 & 0.233 & 0.164 & 0.292 & 0.192 & 0.324 & 0.173 & 0.222 & 0.165 & 0.217 & 0.182 & 0.254 & 0.173 & 0.315 & 0.168 & 0.304 \\
&&12 & 0.216 & 0.220 & 0.181 & 0.290 & 0.216 & 0.314 & 0.223 & 0.240 & 0.187 & 0.227 & 0.213 & 0.232 & 0.182 & 0.292 & 0.188 & 0.316 \\
&& \avgcell{Avg}
& \avgcell{0.202} & \avgcell{0.224}
& \avgcell{0.170} & \avgcell{0.294}
& \avgcell{0.196} & \avgcell{0.316}
& \avgcell{0.185} & \avgcell{0.225}
& \avgcell{0.179} & \avgcell{0.261}
& \avgcell{0.185} & \avgcell{0.235}
& \avgcell{0.170} & \avgcell{0.300}
& \avgcell{0.174} & \avgcell{0.309} \\
\cline{2-19}

& \multirow{5}{*}{\textbf{G2GTS (Ours)}} 
&6 & 0.174 & 0.200 & 0.177 & 0.316 & 0.160 & 0.248 & 0.162 & 0.214 & 0.159 & 0.218 & 0.165 & 0.207 & 0.149 & 0.263 & 0.161 & 0.290 \\
&&8 & 0.184 & 0.214 & 0.170 & 0.301 & 0.162 & 0.253 & 0.163 & 0.212 & 0.169 & 0.214 & 0.176 & 0.247 & 0.149 & 0.255 & 0.165 & 0.302 \\
&&10 & 0.170 & 0.211 & 0.165 & 0.293 & 0.159 & 0.252 & 0.168 & 0.221 & 0.172 & 0.213 & 0.162 & 0.228 & 0.165 & 0.296 & 0.157 & 0.283 \\
&&12 & 0.204 & 0.205 & 0.181 & 0.278 & 0.192 & 0.261 & 0.199 & 0.228 & 0.200 & 0.207 & 0.201 & 0.226 & 0.178 & 0.287 & 0.187 & 0.308 \\
&& \avgcell{Avg}
& \avgcell{0.183} & \avgcell{0.208}
& \avgcell{0.173} & \avgcell{0.297}
& \avgcell{0.168} & \avgcell{0.254}
& \avgcell{0.173} & \avgcell{0.219}
& \avgcell{0.175} & \avgcell{0.213}
& \avgcell{0.176} & \avgcell{0.227}
& \avgcell{0.160} & \avgcell{0.275}
& \avgcell{0.167} & \avgcell{0.296} \\
\hline

\end{tabular}
\end{adjustbox}
\caption{Performance comparison of eight forecasting models across Security, SocialGood, and Traffic datasets. The models include Uni-modal (numerical only), MM-TSFlib, TaTS, and our proposed method (G2GTS). Avg is the average result across all prediction lengths.}
\label{tab:apendix3}
\end{table*}


\begin{table*}[h]
\centering
\small
\setlength{\tabcolsep}{2pt}

\begin{adjustbox}{width=\textwidth}
\renewcommand{\arraystretch}{1.2}

\begin{tabular}{
l|
l|
*{17}{>{\centering\arraybackslash}p{1.2cm}|}
>{\centering\arraybackslash}p{1.2cm}
}
\hline

\multicolumn{2}{c|}{
    \makecell{\textbf{Backbone / Method}}
}
&
\multicolumn{2}{c|}{
    \makecell{\textbf{Health}\\\{12, 24, 36, 48\}}
}
&
\multicolumn{2}{c|}{
    \makecell{\textbf{Environment}\\\{48, 96, 192, 336\}}
}
&
\multicolumn{2}{c|}{
    \makecell{\textbf{Traffic}\\\{6, 8, 10, 12\}}
}
&
\multicolumn{2}{c|}{
    \makecell{\textbf{Energy}\\\{12, 24, 36, 48\}}
}
&
\multicolumn{2}{c|}{
    \makecell{\textbf{Climate}\\\{6, 8, 10, 12\}}
}
&
\multicolumn{2}{c|}{
    \makecell{\textbf{Agriculture}\\\{6, 8, 10, 12\}}
}
&
\multicolumn{2}{c|}{
    \makecell{\textbf{SocialGood}\\\{6, 8, 10, 12\}}
}
&
\multicolumn{2}{c|}{
    \makecell{\textbf{Security}\\\{6, 8, 10, 12\}}
}
&
\multicolumn{2}{c}{
    \makecell{\textbf{Economy}\\\{6, 8, 10, 12\}}
}
\\
\hline

\textbf{Backbone}
& \textbf{Method}
& MSE & MAE
& MSE & MAE
& MSE & MAE
& MSE & MAE
& MSE & MAE
& MSE & MAE
& MSE & MAE
& MSE & MAE
& MSE & MAE
\\
\hline

\multirow{4}{*}{PhaseFormer}
& Unimodal
& 2.346 & 1.069
& 0.341 & 0.417
& 0.267 & 0.308
& 0.335 & 0.443
& 1.138 & 0.839
& 0.156 & 0.298
& 1.530 & 0.845
& 86.89 & 5.401
& 0.036 & 0.159
\\

& TaTS
& 1.622 & 0.883
& \textbf{0.272} & \textbf{0.371}
& 0.211 & 0.249
& 0.394 & 0.484
& 0.963 & 0.786
& 0.527 & 0.492
& 1.365 & 0.797
& 74.58 & 4.014
& \textbf{0.016} & \textbf{0.104}
\\

& MM-TSFlib
& 2.250 & 1.046
& 0.319 & 0.395
& 0.291 & 0.395
& 0.362 & 0.461
& 1.310 & 0.916
& 0.182 & 0.319
& 1.487 & 0.820
& 85.44 & 5.002
& 0.045 & 0.171
\\

& \textbf{G2GTS(Ours)}
& \textbf{1.317} & \textbf{0.767}
& 0.273 & 0.382
& \textbf{0.204} & \textbf{0.238}
& \textbf{0.265} & \textbf{0.385}
& \textbf{0.924} & \textbf{0.751}
& \textbf{0.136} & \textbf{0.286}
& \textbf{0.971} & \textbf{0.446}
& \textbf{74.43} & \textbf{3.949}
& 0.017 & 0.108
\\
\hline

\multirow{4}{*}{TimeMixer}
& Unimodal
& 1.877 & 0.896
& 0.282 & 0.389
& 0.204 & 0.257
& 0.260 & 0.371
& 1.142 & 0.853
& \textbf{0.124} & \textbf{0.254}
& 1.290 & 0.541
& 84.34 & 4.990
& 0.018 & 0.105
\\

& TaTS
& 1.557 & 0.813
& 0.386 & 0.534
& 0.612 & 0.727
& 0.686 & 0.635
& \textbf{0.935} & \textbf{0.762}
& 2.842 & 1.457
& 1.221 & 0.796
& 91.11 & 5.447
& 1.996 & 1.405
\\

& MM-TSFlib
& 1.642 & 0.844
& 0.281 & 0.388
& 0.246 & 0.309
& 0.288 & 0.400
& 1.105 & 0.842
& 0.148 & 0.289
& 1.169 & 0.512
& 88.89 & 5.236
& 0.023 & 0.122
\\

& \textbf{G2GTS(Ours)}
& \textbf{1.199} & \textbf{0.745}
& \textbf{0.269} & \textbf{0.376}
& \textbf{0.187} & \textbf{0.228}
& \textbf{0.234} & \textbf{0.358}
& 0.954 & 0.770
& 0.125 & 0.259
& \textbf{0.977} & \textbf{0.426}
& \textbf{79.58} & \textbf{4.468}
& \textbf{0.009} & \textbf{0.080}
\\
\hline

\multirow{4}{*}{TimeXer}
& Unimodal
& 2.163 & 0.884
& 0.285 & 0.392
& \textbf{0.172} & 0.213
& 0.252 & 0.364
& 1.239 & 0.897
& 0.123 & \textbf{0.248}
& 1.182 & 0.532
& 101.90 & 5.844
& 0.016 & 0.100
\\

& TaTS
& 1.348 & 0.788
& 0.265 & \textbf{0.368}
& 0.190 & 0.244
& 0.295 & 0.419
& \textbf{0.954} & \textbf{0.779}
& 0.405 & 0.438
& 1.127 & 0.547
& \textbf{77.63} & \textbf{4.136}
& 0.012 & 0.090
\\

& MM-TSFlib
& 1.754 & 0.910
& 0.280 & 0.389
& 0.183 & 0.225
& 0.255 & 0.373
& 1.144 & 0.866
& 0.260 & 0.289
& 1.155 & 0.559
& 80.62 & 4.608
& 0.017 & 0.105
\\

& \textbf{G2GTS(Ours)}
& \textbf{1.248} & \textbf{0.761}
& \textbf{0.264} & 0.374
& 0.173 & \textbf{0.209}
& \textbf{0.222} & \textbf{0.344}
& 1.043 & 0.814
& \textbf{0.117} & 0.250
& \textbf{0.874} & \textbf{0.414}
& 86.80 & 4.905
& \textbf{0.009} & \textbf{0.080}
\\

\hline
\end{tabular}
\end{adjustbox}

\caption{Comparison of forecasting performance across different forecasting backbones and multimodal integration methods. Bold values indicate the lowest error among the evaluated methods for each backbone, domain, and metric.}
\label{tab:backbone_results}
\end{table*}

\clearpage

\section{Additional Fusion Analysis}

\subsection{Comparison under Identical Narrative Inputs}

To further investigate whether the performance improvements of G2GTS arise merely from access to additional textual information, we conducted experiments in which both factual and predictive narratives were provided to the existing multimodal baselines, TaTS and MM-TSFlib. This experimental setting ensures that all compared methods have access to the same types of textual information.

Table~\ref{tab:input_parity} reports the forecasting performance across nine domains and eight forecasting backbones. Compared with the factual-only configurations reported in the main paper, incorporating both narratives improves performance in 53 of 144 comparisons for TaTS and 90 of 144 comparisons for MM-TSFlib, while performance deteriorates in 33 and 43 comparisons, respectively. These results indicate that providing additional predictive information does not necessarily lead to improved forecasting performance.

Under identical narrative inputs, G2GTS achieves the strictly best performance in 98 of 144 comparisons and ties for the best performance in seven additional comparisons. These results suggest that the observed improvements cannot be fully explained by access to additional textual information alone, highlighting the importance of how different narrative roles are integrated into the forecasting process. Nevertheless, as the compared architectures are not explicitly matched in parameter count, the individual contribution of role-aware integration cannot be fully isolated from differences in model capacity.

\begin{table}[!htp]
\centering
\small
\setlength{\tabcolsep}{3pt}
\renewcommand{\arraystretch}{1.1}

\begin{adjustbox}{width=\textwidth}
\begin{tabular}{ll*{8}{rr}}
\toprule
\textbf{Domain}
& \textbf{Method}
& \multicolumn{2}{c}{\textbf{iTransformer}}
& \multicolumn{2}{c}{\textbf{Crossformer}}
& \multicolumn{2}{c}{\textbf{DLinear}}
& \multicolumn{2}{c}{\textbf{FEDformer}}
& \multicolumn{2}{c}{\textbf{FiLM}}
& \multicolumn{2}{c}{\textbf{Autoformer}}
& \multicolumn{2}{c}{\textbf{Informer}}
& \multicolumn{2}{c}{\textbf{Transformer}} \\
&
& MSE & MAE
& MSE & MAE
& MSE & MAE
& MSE & MAE
& MSE & MAE
& MSE & MAE
& MSE & MAE
& MSE & MAE \\
\midrule

\multirow{3}{*}{Health}
& TaTS
& 1.832 & 0.834
& 1.275 & 0.742
& 1.390 & 0.780
& 1.249 & 0.783
& 1.371 & 0.802
& 1.481 & 0.881
& 1.280 & 0.785
& \textbf{1.192} & \textbf{0.737} \\
& MM-TSFlib
& 2.268 & 0.871
& 1.349 & 0.765
& 1.612 & 0.862
& 1.371 & 0.857
& 1.584 & 0.863
& 1.595 & 0.924
& 1.280 & 0.766
& 1.296 & 0.765 \\
& G2GTS (Ours)
& \textbf{1.227} & \textbf{0.741}
& \textbf{1.261} & \textbf{0.741}
& \textbf{1.313} & \textbf{0.773}
& \textbf{1.212} & \textbf{0.767}
& \textbf{1.275} & \textbf{0.762}
& \textbf{1.443} & \textbf{0.867}
& \textbf{1.231} & \textbf{0.757}
& 1.207 & 0.751 \\
\midrule

\multirow{3}{*}{Environment}
& TaTS
& 0.267 & \textbf{0.369}
& \textbf{0.284} & 0.403
& 0.296 & 0.425
& 0.279 & 0.389
& \textbf{0.272} & \textbf{0.371}
& 0.283 & 0.393
& 0.282 & 0.396
& 0.290 & 0.406 \\
& MM-TSFlib
& 0.291 & 0.394
& 0.352 & 0.462
& 0.351 & 0.486
& 0.333 & 0.442
& 0.316 & 0.399
& 0.357 & 0.462
& 0.344 & 0.461
& 0.354 & 0.458 \\
& G2GTS (Ours)
& \textbf{0.262} & 0.376
& \textbf{0.284} & \textbf{0.399}
& \textbf{0.294} & \textbf{0.419}
& \textbf{0.273} & \textbf{0.382}
& \textbf{0.272} & 0.380
& \textbf{0.280} & \textbf{0.392}
& \textbf{0.280} & \textbf{0.395}
& \textbf{0.275} & \textbf{0.391} \\
\midrule

\multirow{3}{*}{Traffic}
& TaTS
& 0.198 & 0.223
& \textbf{0.171} & \textbf{0.295}
& 0.173 & 0.274
& \textbf{0.171} & \textbf{0.211}
& 0.189 & 0.233
& 0.179 & \textbf{0.222}
& 0.163 & 0.298
& \textbf{0.160} & \textbf{0.268} \\
& MM-TSFlib
& 0.203 & 0.238
& 0.184 & 0.305
& 0.182 & 0.288
& 0.188 & 0.247
& 0.249 & 0.284
& 0.200 & 0.271
& 0.176 & 0.308
& 0.169 & 0.269 \\
& G2GTS (Ours)
& \textbf{0.183} & \textbf{0.208}
& 0.173 & 0.297
& \textbf{0.168} & \textbf{0.254}
& 0.173 & 0.219
& \textbf{0.175} & \textbf{0.213}
& \textbf{0.176} & 0.227
& \textbf{0.160} & \textbf{0.275}
& 0.167 & 0.296 \\
\midrule

\multirow{3}{*}{Energy}
& TaTS
& 0.334 & 0.442
& 0.456 & 0.537
& 0.325 & 0.435
& 0.301 & 0.424
& 0.313 & 0.429
& 0.403 & 0.507
& 0.446 & 0.525
& 0.357 & 0.476 \\
& MM-TSFlib
& 0.277 & 0.395
& 0.377 & 0.469
& 0.287 & 0.397
& 0.263 & 0.381
& 0.311 & 0.434
& 0.341 & 0.444
& 0.349 & 0.453
& 0.312 & 0.430 \\
& G2GTS (Ours)
& \textbf{0.218} & \textbf{0.340}
& \textbf{0.284} & \textbf{0.393}
& \textbf{0.270} & \textbf{0.380}
& \textbf{0.231} & \textbf{0.334}
& \textbf{0.231} & \textbf{0.349}
& \textbf{0.287} & \textbf{0.405}
& \textbf{0.297} & \textbf{0.394}
& \textbf{0.272} & \textbf{0.384} \\
\midrule

\multirow{3}{*}{Climate}
& TaTS
& 1.108 & 0.833
& 0.997 & 0.780
& \textbf{0.924} & \textbf{0.753}
& \textbf{0.965} & \textbf{0.788}
& 0.985 & 0.780
& 1.058 & 0.820
& \textbf{1.208} & \textbf{0.857}
& 1.213 & 0.863 \\
& MM-TSFlib
& 1.113 & 0.844
& 1.068 & 0.807
& 0.966 & 0.777
& 1.062 & 0.840
& 1.131 & 0.851
& 1.076 & 0.843
& 1.245 & 0.886
& 1.135 & 0.839 \\
& G2GTS (Ours)
& \textbf{1.056} & \textbf{0.820}
& \textbf{0.988} & \textbf{0.776}
& 0.928 & 0.756
& 1.011 & 0.803
& \textbf{0.942} & \textbf{0.761}
& \textbf{0.960} & \textbf{0.782}
& 1.215 & 0.871
& \textbf{1.130} & \textbf{0.833} \\
\midrule

\multirow{3}{*}{Agriculture}
& TaTS
& 0.115 & \textbf{0.238}
& 0.197 & 0.296
& 0.187 & 0.309
& 0.133 & 0.276
& 0.144 & 0.256
& 0.146 & 0.295
& \textbf{0.235} & \textbf{0.331}
& \textbf{0.168} & 0.318 \\
& MM-TSFlib
& 0.123 & 0.255
& 0.291 & 0.391
& 0.191 & 0.318
& 0.125 & 0.272
& 0.153 & 0.298
& 0.150 & 0.294
& 0.499 & 0.568
& 0.287 & 0.378 \\
& G2GTS (Ours)
& \textbf{0.111} & \textbf{0.238}
& \textbf{0.116} & \textbf{0.247}
& \textbf{0.163} & \textbf{0.291}
& \textbf{0.100} & \textbf{0.243}
& \textbf{0.101} & \textbf{0.241}
& \textbf{0.119} & \textbf{0.258}
& 0.272 & 0.358
& 0.197 & \textbf{0.294} \\
\midrule

\multirow{3}{*}{SocialGood}
& TaTS
& 1.023 & \textbf{0.445}
& \textbf{0.817} & \textbf{0.392}
& 1.170 & 0.721
& \textbf{0.812} & 0.399
& 1.073 & 0.565
& 1.230 & \textbf{0.613}
& 0.846 & \textbf{0.444}
& 0.853 & \textbf{0.409} \\
& MM-TSFlib
& 1.131 & 0.513
& 0.857 & 0.430
& \textbf{0.963} & \textbf{0.578}
& 0.962 & 0.448
& 1.165 & 0.595
& 1.230 & 0.674
& 0.870 & 0.473
& 0.892 & 0.485 \\
& G2GTS (Ours)
& \textbf{1.010} & 0.449
& \textbf{0.817} & 0.403
& 1.124 & 0.670
& \textbf{0.812} & \textbf{0.394}
& \textbf{0.905} & \textbf{0.394}
& \textbf{1.141} & 0.624
& \textbf{0.807} & 0.445
& \textbf{0.749} & 0.424 \\
\midrule

\multirow{3}{*}{Security}
& TaTS
& \textbf{83.81} & \textbf{4.77}
& 92.97 & 5.56
& 78.08 & 3.97
& 81.86 & 4.64
& 82.25 & 4.47
& 78.45 & \textbf{4.12}
& 97.86 & 6.01
& 93.63 & 5.67 \\
& MM-TSFlib
& 96.65 & 5.65
& 93.77 & 5.64
& 76.42 & \textbf{3.94}
& 79.94 & \textbf{4.39}
& 82.48 & 4.48
& 80.52 & 4.44
& 97.53 & 6.05
& 96.12 & 5.90 \\
& G2GTS (Ours)
& 92.48 & 5.43
& \textbf{91.19} & \textbf{5.44}
& \textbf{75.79} & 3.99
& \textbf{79.48} & 4.43
& \textbf{81.11} & \textbf{4.33}
& \textbf{78.09} & 4.29
& \textbf{96.26} & \textbf{5.89}
& \textbf{91.76} & \textbf{5.49} \\
\midrule

\multirow{3}{*}{Economy}
& TaTS
& \textbf{0.009} & \textbf{0.078}
& \textbf{0.203} & 0.413
& 0.026 & 0.129
& 0.020 & 0.117
& \textbf{0.009} & \textbf{0.080}
& 0.032 & 0.145
& \textbf{0.233} & \textbf{0.451}
& \textbf{0.106} & \textbf{0.276} \\
& MM-TSFlib
& 0.036 & 0.153
& 0.261 & 0.462
& 0.035 & 0.149
& 0.055 & 0.188
& 0.043 & 0.164
& 0.066 & 0.203
& 0.449 & 0.625
& 0.446 & 0.620 \\
& G2GTS (Ours)
& \textbf{0.009} & 0.080
& \textbf{0.203} & \textbf{0.399}
& \textbf{0.019} & \textbf{0.112}
& \textbf{0.018} & \textbf{0.110}
& 0.011 & 0.085
& \textbf{0.026} & \textbf{0.128}
& 0.418 & 0.617
& 0.186 & 0.389 \\
\bottomrule
\end{tabular}
\end{adjustbox}

\caption{Comparison of forecasting performance under identical narrative inputs across nine domains and eight forecasting backbones. All methods receive both factual and predictive narratives. Bold values indicate the best performance, including ties at the reported numerical precision.}
\label{tab:input_parity}
\end{table}

\clearpage

\subsection{Effect of Narrative Fusion Order}

To investigate the effect of the sequential fusion order, we compared the proposed grounding-to-guidance strategy with a reversed configuration using the iTransformer backbone across all nine benchmark datasets. In the reversed configuration, predictive narratives are incorporated before factual narratives, whereas the proposed configuration first establishes factual grounding and subsequently integrates predictive guidance.

As shown in Table~\ref{tab:reverse_fusion}, the proposed fusion order achieves lower MSE in eight of the nine domains and comparable performance on the Environment dataset. In particular, on the Agriculture dataset, incorporating factual narratives before predictive narratives reduces MSE from 0.307 to 0.111, corresponding to a relative reduction of 63.84\%. Improvements are also observed on the Energy and Security datasets, while the differences remain relatively limited in several other domains.

These results suggest that establishing factual grounding before incorporating predictive guidance can provide a beneficial inductive bias for multimodal forecasting, although the magnitude of its contribution varies across domains. Rather than implying that the fusion order alone determines forecasting performance, the results support the proposed sequential design as a component of the overall role-aware integration framework.

\begin{table}[!htp]
\centering
\small
\setlength{\tabcolsep}{4pt}
\renewcommand{\arraystretch}{1.1}

\begin{adjustbox}{width=\textwidth}
\begin{tabular}{l*{9}{rr}}
\toprule
\textbf{Fusion Order}
& \multicolumn{2}{c}{\textbf{Health}}
& \multicolumn{2}{c}{\textbf{Environment}}
& \multicolumn{2}{c}{\textbf{Traffic}}
& \multicolumn{2}{c}{\textbf{Energy}}
& \multicolumn{2}{c}{\textbf{Climate}}
& \multicolumn{2}{c}{\textbf{Agriculture}}
& \multicolumn{2}{c}{\textbf{SocialGood}}
& \multicolumn{2}{c}{\textbf{Security}}
& \multicolumn{2}{c}{\textbf{Economy}} \\
& MSE & MAE
& MSE & MAE
& MSE & MAE
& MSE & MAE
& MSE & MAE
& MSE & MAE
& MSE & MAE
& MSE & MAE
& MSE & MAE \\
\midrule

Pred $\rightarrow$ Fact
& 1.260 & 0.742
& \textbf{0.262} & \textbf{0.376}
& 0.184 & \textbf{0.208}
& 0.234 & 0.353
& 1.092 & 0.828
& 0.307 & 0.364
& 1.054 & 0.458
& 97.679 & 5.713
& 0.0092 & 0.0800 \\

Fact $\rightarrow$ Pred (Ours)
& \textbf{1.227} & \textbf{0.741}
& \textbf{0.262} & \textbf{0.376}
& \textbf{0.183} & \textbf{0.208}
& \textbf{0.218} & \textbf{0.340}
& \textbf{1.056} & \textbf{0.820}
& \textbf{0.111} & \textbf{0.238}
& \textbf{1.010} & \textbf{0.449}
& \textbf{92.478} & \textbf{5.430}
& \textbf{0.0091} & \textbf{0.0799} \\
\bottomrule
\end{tabular}
\end{adjustbox}

\caption{Comparison of different narrative fusion orders across all nine benchmark datasets using the iTransformer backbone. Results are averaged over four forecasting horizons. Bold values indicate the best performance, including ties.}
\label{tab:reverse_fusion}
\end{table}

\clearpage

\section{Robustness to Realistic Text Corruptions}

To investigate whether the proposed noise-aware gating mechanism generalizes beyond the Gaussian perturbations used during training, we evaluated forecasting performance under seven types of text-level corruption: directional reversal, confidently incorrect statements, magnitude distortion, negation, outdated information, cross-domain narratives, and generic narratives.

We compared three gating configurations: (1) without gating, (2) gating without noise-based supervision, and (3) gating with noise-based supervision (ours). The experiments were conducted using the iTransformer backbone at the shortest forecasting horizon of each evaluated domain across three random seeds (2025, 42, and 128). Textual narratives were corrupted only during inference, while model parameters and test samples remained unchanged.

To isolate the effect of textual corruption from differences in clean forecasting performance, we measured the relative change in MSE with respect to the clean baseline of each configuration:

\begin{equation}
    \Delta \mathrm{MSE} (\%) =
    100 \times
    \frac{
        \mathrm{MSE}_{\mathrm{corrupted}}
        - \mathrm{MSE}_{\mathrm{clean}}
    }{
        \mathrm{MSE}_{\mathrm{clean}}
    }.
\end{equation}

As shown in Table~\ref{tab:text_corruption}, the mean relative MSE changes are $-0.0050\%$, $+0.0148\%$, and $-0.0103\%$ for the configurations without gating, gating without noise-based supervision, and gating with noise-based supervision, respectively. Although noise-based supervision yields the lowest mean relative MSE change, the differences across configurations remain small.

In terms of absolute forecasting performance under corrupted inputs, the noise-trained gate achieves lower average MSE than the alternative configurations on SocialGood, while exhibiting higher average MSE on Agriculture and Energy. Additionally, changes in gate activations vary across corruption types, without a consistent decrease in response to corrupted narratives.

These results provide an empirical assessment of forecasting performance under text-level perturbations beyond the Gaussian noise used during training. While noise-based supervision exhibits a lower mean relative MSE change across the evaluated conditions, the magnitude of these changes remains small and varies across domains, corruption types, and random seeds. Therefore, the observed differences should be interpreted as descriptive results rather than conclusive evidence of improved robustness or explicit semantic-error detection.

\begin{table}[!htp]
\centering
\small
\setlength{\tabcolsep}{4pt}
\renewcommand{\arraystretch}{1.1}

\begin{adjustbox}{width=0.9\textwidth}
\begin{tabular}{llrrrrrrrrr}
\toprule
\textbf{Domain}
& \textbf{Configuration}
& \textbf{Clean MSE}
& \multicolumn{7}{c}{\textbf{$\Delta$MSE (\%)}}
& \textbf{Mean} \\
\cmidrule(lr){4-10}
&
&
& Dir.
& Conf.
& Mag.
& Neg.
& Outdated
& Cross-dom.
& Generic
& \\
\midrule

\multirow{3}{*}{Agriculture}
& No gate
& 0.1879
& 0.000 & -0.001 & 0.000
& -0.001 & 0.000 & -0.019 & -0.007
& -0.004 \\

& Gate w/o noise
& 0.1975
& -0.001 & -0.002 & 0.000
& -0.004 & -0.010 & -0.013 & 0.018
& -0.002 \\

& Noise-trained gate
& 0.1992
& -0.001 & -0.002 & 0.000
& 0.004 & 0.003 & -0.039 & -0.016
& -0.007 \\
\midrule

\multirow{3}{*}{Energy}
& No gate
& 0.1648
& -0.006 & -0.011 & 0.001
& 0.000 & -0.008 & -0.023 & -0.027
& -0.011 \\

& Gate w/o noise
& 0.1612
& 0.021 & 0.034 & 0.000
& 0.000 & 0.025 & 0.119 & 0.124
& 0.046 \\

& Noise-trained gate
& 0.1699
& -0.013 & -0.002 & 0.001
& 0.001 & -0.029 & -0.036 & -0.056
& -0.019 \\
\midrule

\multirow{3}{*}{SocialGood}
& No gate
& 0.9105
& 0.000 & 0.000 & 0.000
& 0.000 & 0.000 & 0.000 & -0.001
& 0.000 \\

& Gate w/o noise
& 0.9203
& 0.000 & 0.000 & 0.000
& 0.000 & -0.001 & 0.001 & -0.001
& 0.000 \\

& Noise-trained gate
& 0.8840
& 0.002 & 0.004 & 0.000
& 0.000 & -0.003 & -0.008 & -0.028
& -0.005 \\
\midrule

\multirow{3}{*}{\textbf{Overall}}
& \multicolumn{2}{l}{No gate}
& -0.002 & -0.004 & 0.000
& 0.000 & -0.003 & -0.014 & -0.012
& \avgcell{-0.005} \\

& \multicolumn{2}{l}{Gate w/o noise}
& 0.007 & 0.011 & 0.000
& -0.001 & 0.005 & 0.036 & 0.047
& \avgcell{0.015} \\

& \multicolumn{2}{l}{Noise-trained gate}
& -0.004 & 0.000 & 0.000
& 0.002 & -0.010 & -0.028 & -0.033
& \avgcell{\textbf{-0.010}} \\
\bottomrule
\end{tabular}
\end{adjustbox}

\caption{Forecasting performance under realistic text
corruptions across three gating configurations. Clean MSE
denotes the forecasting error on uncorrupted inputs.
$\Delta$MSE denotes the relative change in MSE with respect
to the corresponding clean baseline, averaged over three
random seeds. Negative values indicate reduced forecasting
errors relative to clean inputs. Overall results report
the macro-averaged relative MSE changes across domains
for each corruption type, with the final column reporting
the average over all domain--corruption conditions.}
\label{tab:text_corruption}
\end{table}

\clearpage

\section{Temporal Provenance Audit}

To investigate potential temporal inconsistencies in Time-MMD, we conducted a systematic audit of the numerical time-series and their associated factual and predictive narratives across all nine domains. Each input sample consists of 24 historical observations and their corresponding narratives, with the forecast origin defined as the end date of the final historical observation.

\subsection{Temporal Consistency and Narrative Provenance}

We examined three aspects of temporal provenance: chronological ordering of the numerical observations, explicit dates and retrospective statements within textual narratives, and the availability of source metadata.

As shown in Table~\ref{tab:temporal_audit}, most domains preserve chronological ordering in the original dataset. However, Economy contains 35 backward date transitions, resulting in a test period that precedes the end of the training period. Consequently, the original file-order evaluation does not strictly represent chronological forecasting in this domain.

To further examine the effect of row ordering, we evaluated naive forecasting baselines before and after chronological sorting. At a forecasting horizon of six, the persistence MSE increases from 0.0471 to 0.2870, while the seasonal-naive MSE increases from 0.0213 to 0.2717. These differences indicate that chronological correction substantially changes the forecasting task and its evaluation difficulty.

The narrative audit also identifies retrospective statements referring to years beyond the forecast origin, particularly in the factual narratives of Traffic, SocialGood, and Security. Furthermore, explicit dates are absent from the narratives of several domains. Although a limited proportion of rows contain source references or URLs, none provides explicit publication timestamps or narrative-generation logs. Therefore, the actual availability of these narratives at the corresponding forecast origin cannot be independently verified.

\begin{table}[!htp]
\centering
\small
\setlength{\tabcolsep}{4pt}
\renewcommand{\arraystretch}{1.1}

\begin{adjustbox}{width=0.9\textwidth}
\begin{tabular}{lrrrrrrr}
\toprule
\textbf{Domain}
& \multicolumn{4}{c}{\textbf{Temporal Audit}}
& \multicolumn{3}{c}{\textbf{Temporal Sanitization}} \\
\cmidrule(lr){2-5}
\cmidrule(lr){6-8}

& \shortstack{Backward\\date steps}
& \shortstack{Date beyond\\origin (\%)}
& \shortstack{No explicit\\date (\%)}
& \shortstack{Retrospective\\Fact (\%)}
& \shortstack{Rows\\reordered}
& \shortstack{Fact rows\\modified (\%)}
& \shortstack{Pred rows\\modified (\%)} \\
\midrule

Health
& 0 & 0.0 & 100.0 & 2.3
& No & 1.51 & 0.14 \\

Environment
& 0 & 0.0 & 100.0 & 1.0
& No & 2.21 & 0.78 \\

Traffic
& 0 & 0.0 & 0.0 & 76.5
& No & 12.99 & 2.26 \\

Energy
& 0 & 0.0 & 100.0 & 0.0
& No & 2.30 & 1.35 \\

Climate
& 0 & 0.0 & 0.0 & 1.1
& No & 1.41 & 0.20 \\

Agriculture
& 0 & 0.0 & 0.0 & 31.9
& No & 3.63 & 1.01 \\

SocialGood
& 0 & 0.0 & 0.0 & 74.4
& No & 10.67 & 1.78 \\

Security
& 0 & 0.0 & 0.0 & 39.2
& No & 3.03 & 0.67 \\

Economy
& 35 & 100.0 & 0.0 & 15.8
& Yes & 14.42 & 2.36 \\
\bottomrule
\end{tabular}
\end{adjustbox}

\caption{Temporal provenance audit and sanitization results
across nine Time-MMD domains. Date beyond origin, no explicit
date, and retrospective factual statements are reported as
percentages of test samples, whereas narrative modifications
are reported as percentages of dataset rows. The rates of
explicit dates beyond the forecast origin are identical for
factual and predictive narratives.}
\label{tab:temporal_audit}
\end{table}

\subsection{Investigation of Numerical Priors}

We additionally investigated the construction of the numerical prior provided by Time-MMD. For Agriculture, Economy, Energy, and Traffic, the prior can be reconstructed from historical observations using lagged values or historical averages, with a matching rate of 100\% under the numerical tolerance used in the audit.

For SocialGood, a historical averaging rule achieves a matching rate of 97.5\%. However, the construction of the prior cannot be reliably identified for the remaining domains. To avoid potential confounding effects arising from the use of these priors, we exclude the prior term in the subsequent temporally sanitized evaluation.

\subsection{Evaluation under Temporally Sanitized Inputs}

Based on the audit results, we applied three conservative modifications to the original evaluation protocol: (1) chronological sorting of the numerical observations before dataset splitting, (2) removal of narrative sentences mentioning years later than the corresponding observation year, and (3) exclusion of the numerical prior term. The remaining model hyperparameters were kept unchanged.

Under this temporally sanitized evaluation, experiments across three random seeds retain relative improvements over the unimodal baseline on Agriculture (8.02\%) and Economy (3.84\%), whereas Traffic exhibits a relative degradation of 2.20\%.

These results suggest that the forecasting improvements of G2GTS are not entirely dependent on the identified temporal inconsistencies, although the effectiveness of textual integration varies across domains. Importantly, the proposed sanitization procedure mitigates identifiable temporal inconsistencies but cannot guarantee the complete absence of temporal leakage, as the original publication timestamps and narrative-generation histories remain unavailable.

\clearpage

\section{Statistical Significance Analysis (Paired t-test)}
To assess the robustness of G2GTS with respect to random initialization, we conducted experiments across all nine domains using three random seeds (2025, 42, and 128). Table~\ref{tab:t_test} reports the forecasting performance averaged over eight backbones for each seed, together with the mean and standard deviation across seeds. In addition, two-sided paired $t$-tests were performed by pairing the results of each baseline with those of G2GTS under identical random seeds.

As shown in Table~\ref{tab:t_test}, G2GTS achieves lower average MSE and MAE than all baseline methods in eight of the nine domains, with Economy being the only exception, where TaTS achieves better performance. Furthermore, the paired $t$-test results indicate statistically significant improvements ($p<0.05$) over the Uni-modal and TaTS baselines on both the Health and Traffic datasets. Although the differences with MM-TSFlib on the Traffic dataset are not statistically significant, G2GTS still achieves better average forecasting performance. Across the seven additional domains, G2GTS achieves statistically significant MSE improvements over the Uni-modal and MM-TSFlib baselines in six domains each. 
Compared with TaTS, G2GTS achieves lower MSE in 25 of 27 domain--seed comparisons and lower seed-averaged MSE in eight of the nine domains. Collectively, these results support the robustness and reproducibility of the performance gains achieved by G2GTS across diverse forecasting domains and random initializations, suggesting that the observed improvements are not solely attributable to incidental seed variations. Although the statistical significance varies across domains and baselines, the overall performance trends remain favorable to G2GTS across the three evaluated random seeds.

\begin{table}[!htp]
\centering
\small
\setlength{\tabcolsep}{3pt}
\renewcommand{\arraystretch}{1.1}

\begin{adjustbox}{width=\textwidth}
\begin{tabular}{ll*{9}{rr}}
\toprule
\textbf{Method}
& \textbf{Seed/Stat.}
& \multicolumn{2}{c}{\textbf{Health}}
& \multicolumn{2}{c}{\textbf{Environment}}
& \multicolumn{2}{c}{\textbf{Traffic}}
& \multicolumn{2}{c}{\textbf{Energy}}
& \multicolumn{2}{c}{\textbf{Climate}}
& \multicolumn{2}{c}{\textbf{Agriculture}}
& \multicolumn{2}{c}{\textbf{SocialGood}}
& \multicolumn{2}{c}{\textbf{Security}}
& \multicolumn{2}{c}{\textbf{Economy}} \\
&
& \textbf{MSE} & \textbf{MAE}
& \textbf{MSE} & \textbf{MAE}
& \textbf{MSE} & \textbf{MAE}
& \textbf{MSE} & \textbf{MAE}
& \textbf{MSE} & \textbf{MAE}
& \textbf{MSE} & \textbf{MAE}
& \textbf{MSE} & \textbf{MAE}
& \textbf{MSE} & \textbf{MAE}
& \textbf{MSE} & \textbf{MAE} \\
\midrule

Uni-modal
& 2025
& 1.765 & 0.879
& 0.367 & 0.465
& 0.190 & 0.273
& 0.285 & 0.394
& 1.166 & 0.864
& 0.233 & 0.342
& 1.043 & 0.513
& 91.391 & 5.314
& 0.200 & 0.335 \\
& 42
& 1.722 & 0.869
& 0.365 & 0.463
& 0.186 & 0.273
& 0.281 & 0.388
& 1.152 & 0.859
& 0.269 & 0.374
& 1.035 & 0.506
& 89.432 & 5.201
& 0.225 & 0.350 \\
& 128
& 1.702 & 0.867
& 0.367 & 0.467
& 0.188 & 0.268
& 0.273 & 0.384
& 1.139 & 0.854
& 0.265 & 0.371
& 1.022 & 0.500
& 88.270 & 5.095
& 0.239 & 0.351 \\
& Avg.
& 1.730 & 0.872
& 0.366 & 0.465
& 0.188 & 0.271
& 0.280 & 0.389
& 1.153 & 0.859
& 0.256 & 0.362
& 1.033 & 0.506
& 89.698 & 5.203
& 0.221 & 0.346 \\
& Std.
& 0.0322 & 0.0064
& 0.0013 & 0.0017
& 0.0020 & 0.0029
& 0.0066 & 0.0053
& 0.0137 & 0.0051
& 0.0200 & 0.0173
& 0.0106 & 0.0063
& 1.5774 & 0.1093
& 0.0200 & 0.0090 \\
& \avgcell{$p$-value}
& \avgcell{\textbf{0.0033}} & \avgcell{\textbf{0.0017}}
& \avgcell{\textbf{0.0001}} & \avgcell{\textbf{0.0004}}
& \avgcell{\textbf{0.0085}} & \avgcell{\textbf{0.0308}}
& \avgcell{0.5710} & \avgcell{0.7350}
& \avgcell{\textbf{0.0048}} & \avgcell{\textbf{0.0017}}
& \avgcell{\textbf{0.0018}} & \avgcell{\textbf{0.0015}}
& \avgcell{\textbf{0.0030}} & \avgcell{\textbf{0.0139}}
& \avgcell{\textbf{0.0237}} & \avgcell{\textbf{0.0121}}
& \avgcell{\textbf{0.0164}} & \avgcell{\textbf{0.0075}} \\
\midrule

MM-TSFlib
& 2025
& 1.552 & 0.846
& 0.340 & 0.447
& 0.218 & 0.326
& 0.317 & 0.427
& 1.123 & 0.847
& 0.245 & 0.353
& 1.048 & 0.546
& 88.360 & 5.082
& 0.163 & 0.306 \\
& 42
& 1.527 & 0.830
& 0.341 & 0.448
& 0.191 & 0.273
& 0.311 & 0.422
& 1.092 & 0.832
& 0.242 & 0.358
& 0.977 & 0.518
& 86.426 & 4.946
& 0.181 & 0.323 \\
& 128
& 1.540 & 0.833
& 0.339 & 0.448
& 0.185 & 0.266
& 0.318 & 0.427
& 1.099 & 0.835
& 0.235 & 0.351
& 1.001 & 0.517
& 87.788 & 5.037
& 0.175 & 0.314 \\
& Avg.
& 1.540 & 0.836
& 0.340 & 0.448
& 0.198 & 0.288
& 0.315 & 0.425
& 1.105 & 0.838
& 0.241 & 0.354
& 1.009 & 0.527
& 87.524 & 5.022
& 0.173 & 0.314 \\
& Std.
& 0.0125 & 0.0085
& 0.0013 & 0.0007
& 0.0176 & 0.0328
& 0.0035 & 0.0027
& 0.0164 & 0.0082
& 0.0051 & 0.0037
& 0.0359 & 0.0165
& 0.9936 & 0.0693
& 0.0096 & 0.0084 \\
& \avgcell{$p$-value}
& \avgcell{\textbf{0.0028}} & \avgcell{\textbf{0.0072}}
& \avgcell{\textbf{0.0001}} & \avgcell{\textbf{0.0003}}
& \avgcell{0.1483} & \avgcell{0.2204}
& \avgcell{\textbf{0.0416}} & \avgcell{\textbf{0.0381}}
& \avgcell{\textbf{0.0310}} & \avgcell{\textbf{0.0197}}
& \avgcell{\textbf{0.0159}} & \avgcell{\textbf{0.0090}}
& \avgcell{0.0545} & \avgcell{\textbf{0.0317}}
& \avgcell{\textbf{0.0123}} & \avgcell{\textbf{0.0114}}
& \avgcell{\textbf{0.0209}} & \avgcell{\textbf{0.0136}} \\
\midrule

TaTS
& 2025
& 1.381 & 0.792
& 0.282 & 0.393
& 0.182 & 0.270
& 0.367 & 0.471
& 1.052 & 0.808
& 0.167 & 0.292
& 1.025 & 0.551
& 86.049 & 4.896
& 0.079 & 0.210 \\
& 42
& 1.377 & 0.803
& 0.280 & 0.391
& 0.186 & 0.273
& 0.367 & 0.470
& 1.048 & 0.807
& 0.171 & 0.293
& 0.959 & 0.498
& 84.801 & 4.785
& 0.096 & 0.227 \\
& 128
& 1.384 & 0.809
& 0.280 & 0.392
& 0.182 & 0.266
& 0.362 & 0.470
& 1.089 & 0.819
& 0.171 & 0.295
& 0.943 & 0.492
& 85.666 & 4.852
& 0.090 & 0.220 \\
& Avg.
& 1.381 & 0.801
& 0.281 & 0.392
& 0.183 & 0.270
& 0.365 & 0.470
& 1.063 & 0.811
& 0.170 & 0.293
& 0.976 & 0.514
& 85.505 & 4.844
& \textbf{0.088} & \textbf{0.219} \\
& Std.
& 0.0035 & 0.0086
& 0.0012 & 0.0010
& 0.0023 & 0.0035
& 0.0025 & 0.0006
& 0.0225 & 0.0066
& 0.0022 & 0.0014
& 0.0439 & 0.0322
& 0.6393 & 0.0561
& 0.0085 & 0.0089 \\
& \avgcell{$p$-value}
& \avgcell{\textbf{0.0063}} & \avgcell{\textbf{0.0367}}
& \avgcell{\textbf{0.0056}} & \avgcell{0.0587}
& \avgcell{\textbf{0.0317}} & \avgcell{\textbf{0.0478}}
& \avgcell{\textbf{0.0061}} & \avgcell{\textbf{0.0067}}
& \avgcell{0.2259} & \avgcell{0.2111}
& \avgcell{0.3938} & \avgcell{0.3489}
& \avgcell{0.1680} & \avgcell{0.1753}
& \avgcell{0.0839} & \avgcell{0.3555}
& \avgcell{0.2932} & \avgcell{0.3831} \\
\midrule

G2GTS (Ours)
& 2025
& 1.289 & 0.777
& 0.278 & 0.392
& 0.173 & 0.254
& 0.261 & 0.372
& 1.029 & 0.800
& 0.147 & 0.271
& 0.921 & 0.475
& 85.770 & 4.911
& 0.111 & 0.240 \\
& 42
& 1.306 & 0.777
& 0.276 & 0.390
& 0.173 & 0.252
& 0.286 & 0.395
& 1.043 & 0.804
& 0.170 & 0.293
& 0.923 & 0.475
& 84.567 & 4.751
& 0.095 & 0.223 \\
& 128
& 1.308 & 0.778
& 0.275 & 0.389
& 0.175 & 0.257
& 0.274 & 0.387
& 1.022 & 0.795
& 0.170 & 0.292
& 0.921 & 0.476
& 85.068 & 4.791
& 0.101 & 0.228 \\
& Avg.
& \textbf{1.301} & \textbf{0.777}
& \textbf{0.276} & \textbf{0.390}
& \textbf{0.174} & \textbf{0.254}
& \textbf{0.274} & \textbf{0.385}
& \textbf{1.031} & \textbf{0.800}
& \textbf{0.163} & \textbf{0.285}
& \textbf{0.921} & \textbf{0.475}
& \textbf{85.135} & \textbf{4.818}
& 0.102 & 0.230 \\
& Std.
& 0.0104 & 0.0006
& 0.0011 & 0.0013
& 0.0012 & 0.0025
& 0.0122 & 0.0117
& 0.0109 & 0.0043
& 0.0132 & 0.0122
& 0.0011 & 0.0002
& 0.6042 & 0.0833
& 0.0085 & 0.0088 \\
\bottomrule
\end{tabular}
\end{adjustbox}

\caption{Two-sided paired $t$-test results comparing G2GTS with
baseline models across three random seeds on all nine benchmark
datasets. Results are averaged over eight forecasting backbones
for each seed. Std. denotes the sample standard deviation across
seeds. Bold average values indicate the best mean performance,
and bold $p$-values indicate statistical significance at
$p<0.05$ without multiple-comparison correction.}
\label{tab:t_test}
\end{table}

\clearpage

\section{Semantic Role Analysis}

To further investigate the distinction between factual and predictive narratives, we visualize their GPT-2 embeddings using principal component analysis (PCA) and t-distributed stochastic neighbor embedding (t-SNE) across all nine benchmark domains.

\begin{figure}[!htbp]
    \centering
    \includegraphics[width=0.95\textwidth]{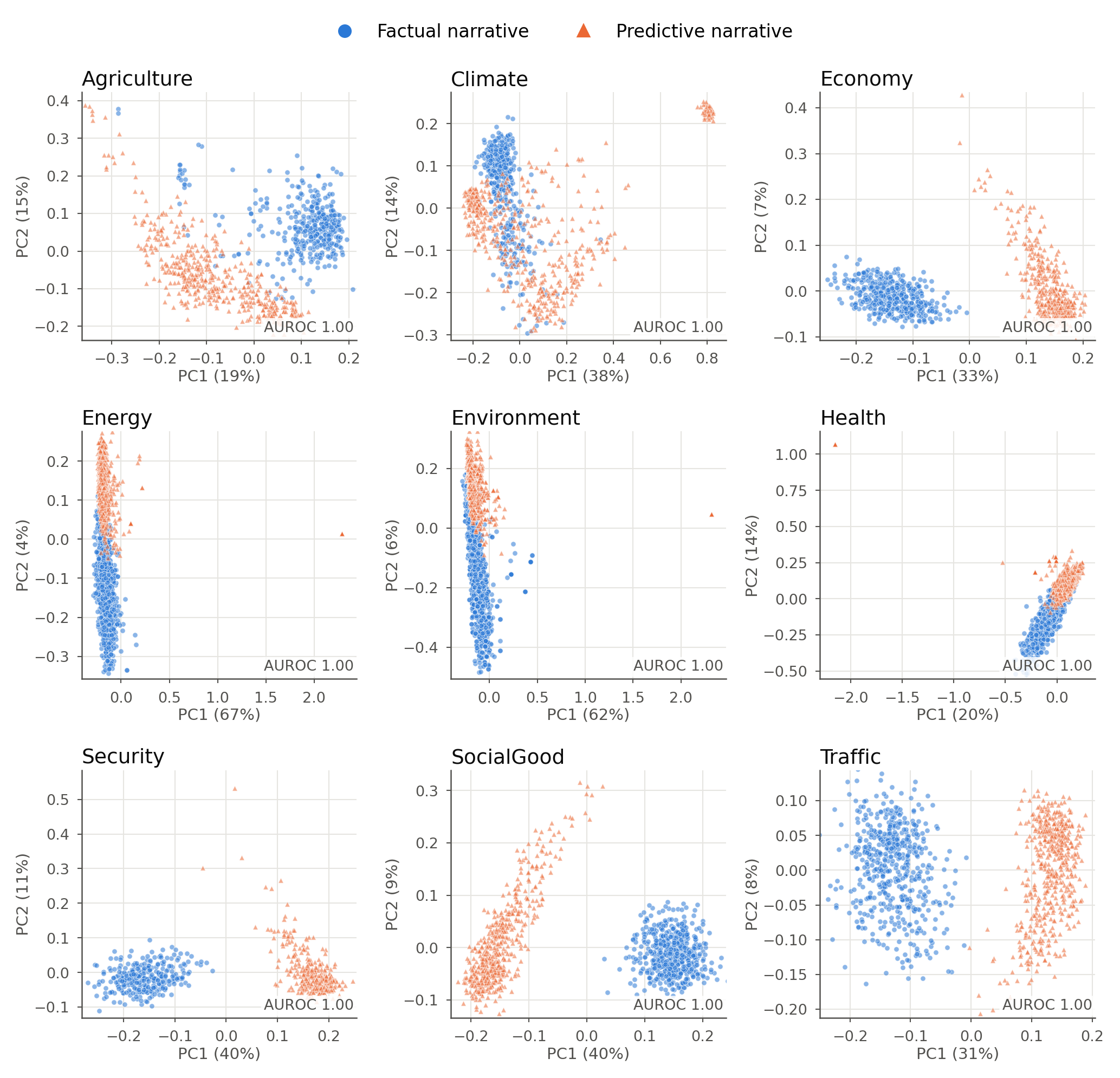}
    \caption{PCA visualization of factual and predictive narrative embeddings across nine benchmark domains. Blue circles and orange triangles represent factual and predictive narratives, respectively. The percentages along the axes indicate the explained variance ratios of the corresponding principal components.}
    \label{fig:semantic_pca}
\end{figure}

\begin{figure}[!htbp]
    \centering
    \includegraphics[width=0.95\textwidth]{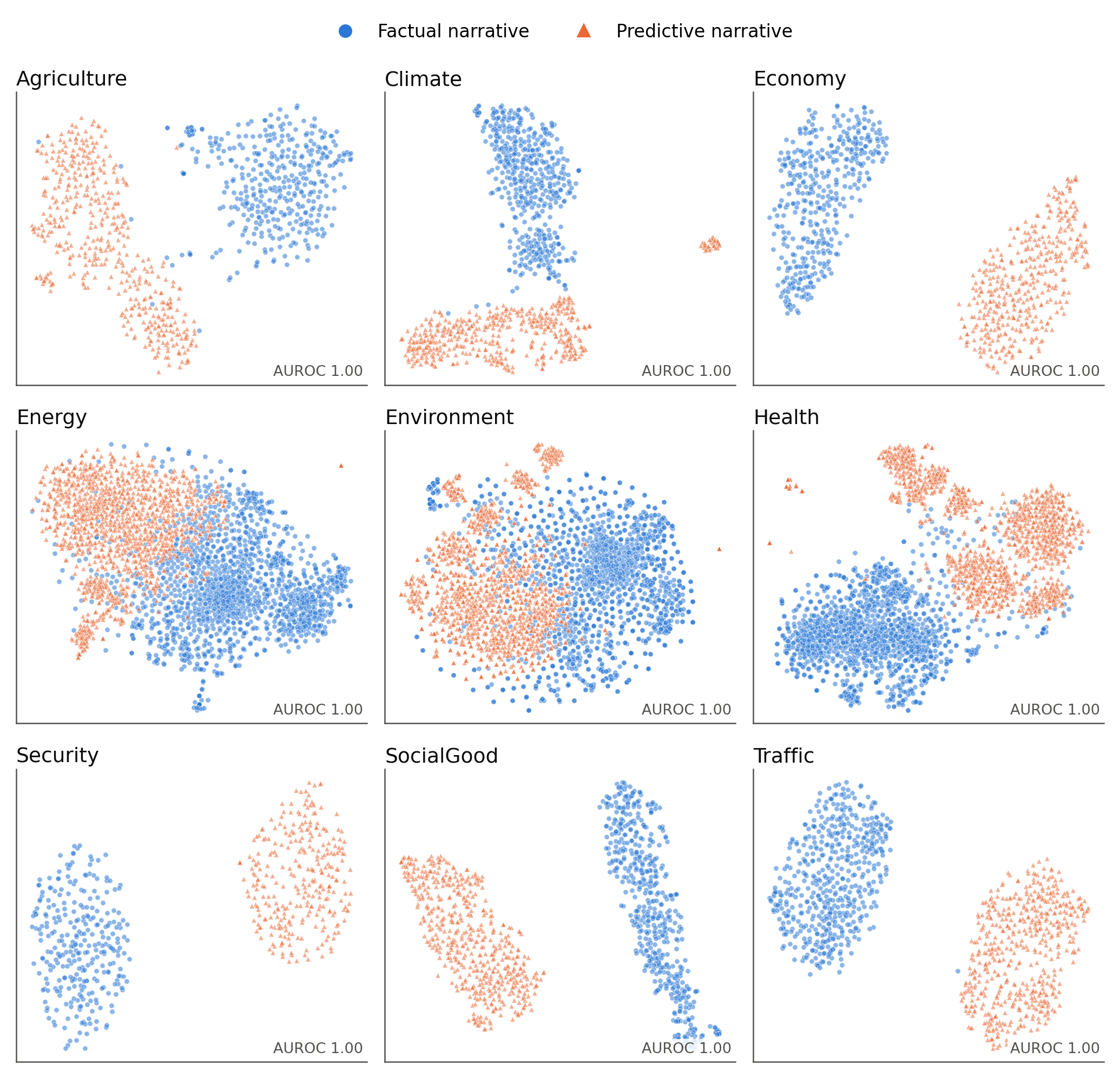}
    \caption{t-SNE visualization of factual and predictive narrative embeddings across nine benchmark domains. Blue circles and orange triangles represent factual and predictive narratives, respectively. The distributions illustrate the distinction and partial overlap between the two narrative types across different forecasting domains.}
    \label{fig:semantic_tsne}
\end{figure}

As shown in Figures~\ref{fig:semantic_pca} and~\ref{fig:semantic_tsne}, factual and predictive narratives exhibit distinguishable embedding distributions across domains, although the degree of separation varies. In particular, clear separation is observed in Economy, Security, SocialGood, and Traffic, whereas partial overlap remains in Energy and Environment.

These observations are consistent with the functional distinction between factual grounding and predictive guidance, as illustrated by the narrative examples in Table~\ref{tab:timemmd_sample}. While the two narrative types may share overlapping semantic information, their different functional roles motivate the proposed role-aware integration framework. Importantly, our formulation does not assume statistical independence or complete separation between their representations.

\section{Computational Cost}

To evaluate computational efficiency, we compare G2GTS with representative multimodal forecasting methods using the iTransformer backbone. Table~\ref{tab:efficiency} reports the peak GPU memory, number of trainable parameters, training time, and inference latency.

G2GTS achieves competitive computational efficiency while maintaining superior forecasting performance. Compared with TaTS and MM-TSFlib, G2GTS requires lower peak memory than TaTS and substantially faster inference than MM-TSFlib. It also remains competitive with prompt-based approaches (TimeCMA and GPT4MTS) in terms of computational cost. Together with the forecasting results in the main paper, these results indicate that G2GTS provides an effective trade-off between forecasting accuracy and efficiency.

Compared with the unimodal iTransformer, G2GTS introduces an 8.47\% increase in trainable parameters. However, since the compared architectures are not explicitly matched in parameter count, the contribution of role-aware integration cannot be fully isolated from differences in model capacity.

\begin{table*}[h]
\centering
\small
\setlength{\tabcolsep}{3pt}
\renewcommand{\arraystretch}{1.15}

\begin{adjustbox}{width=0.55\linewidth}
\begin{tabular}{
l
>{\centering\arraybackslash}p{2.5cm}
r
>{\centering\arraybackslash}p{2.0cm}
>{\centering\arraybackslash}p{2.5cm}
}
\toprule
\textbf{Method}
&
\makecell{\textbf{Peak Memory}\\{\small (MB)}}
&
\multicolumn{1}{c}{\makecell{\textbf{Trainable}\\\textbf{Params}}}
&
\makecell{\textbf{Train Time}\\{\small (sec/epoch)}}
&
\makecell{\textbf{Inference Time}\\{\small (sec)}}
\\
\hline

Unimodal
& 137.57
& 6,343,216
& 7.61
& 0.2644
\\

TaTS\textsuperscript{1}
& 605.33
& 6,421,132
& 7.76
& 0.2494
\\

MM-TSFlib\textsuperscript{1}
& 545.57
& 6,396,154
& 7.33
& 3.9572
\\

TimeCMA\textsuperscript{2}
& 150.29
& 11,587,845
& 1.24
& 0.4666
\\

GPT4MTS\textsuperscript{2}
& 444.99
& 1,431,560
& 2.89
& 0.5008
\\

\textbf{G2GTS (Ours)}
& 477.27
& 6,880,344
& 4.29
& 0.0531
\\

\bottomrule
\end{tabular}
\end{adjustbox}

\caption{
Computational efficiency comparison including parameter count, peak memory, training time, and inference latency.
\newline
\footnotesize
\textsuperscript{1} Direct fusion method.
\quad
\textsuperscript{2} Prompt-based LLM method.
}
\label{tab:efficiency}
\end{table*}

%% file: aaai2027.bib
@article{lim2021time,
  title={Time-series forecasting with deep learning: a survey},
  author={Lim, Bryan and Zohren, Stefan},
  journal={Philosophical Transactions of the Royal Society A},
  volume={379},
  number={2194},
  pages={20200209},
  year={2021},
  publisher={The Royal Society Publishing}
}

@inproceedings{liang2024foundation,
  title={Foundation models for time series analysis: A tutorial and survey},
  author={Liang, Yuxuan and Wen, Haomin and Nie, Yuqi and Jiang, Yushan and Jin, Ming and Song, Dongjin and Pan, Shirui and Wen, Qingsong},
  booktitle={Proceedings of the 30th ACM SIGKDD conference on knowledge discovery and data mining},
  pages={6555--6565},
  year={2024}
}

@article{chaudhuri2025closer,
  title={A Closer Look at Multimodal Representation Collapse},
  author={Chaudhuri, Abhra and Dutta, Anjan and Bui, Tu and Georgescu, Serban},
  journal={arXiv preprint arXiv:2505.22483},
  year={2025}
}

@article{zhang2025beyond,
  title={Beyond Modality Collapse: Representations Blending for Multimodal Dataset Distillation},
  author={Zhang, Xin and Zhang, Ziruo and Du, Jiawei and Liu, Zuozhu and Zhou, Joey Tianyi},
  journal={arXiv preprint arXiv:2505.14705},
  year={2025}
}

@article{chlon2025robust,
  title={Robust Multimodal Learning via Entropy-Gated Contrastive Fusion},
  author={Chlon, Leon and Chlon, Maggie and Awada, MarcAntonio M},
  journal={arXiv preprint arXiv:2505.15417},
  year={2025}
}

@article{mou2025mm,
  title={MM-iTransformer: A Multimodal Approach to Economic Time Series Forecasting with Textual Data},
  author={Mou, Shangyang and Xue, Qiang and Chen, Jinhui and Takiguchi, Tetsuya and Ariki, Yasuo},
  journal={Applied Sciences},
  volume={15},
  number={3},
  pages={1241},
  year={2025},
  publisher={MDPI}
}

@article{liu2023itransformer,
  title={itransformer: Inverted transformers are effective for time series forecasting},
  author={Liu, Yong and Hu, Tengge and Zhang, Haoran and Wu, Haixu and Wang, Shiyu and Ma, Lintao and Long, Mingsheng},
  journal={arXiv preprint arXiv:2310.06625},
  year={2023}
}

@inproceedings{zhang2023crossformer,
  title={Crossformer: Transformer utilizing cross-dimension dependency for multivariate time series forecasting},
  author={Zhang, Yunhao and Yan, Junchi},
  booktitle={The eleventh international conference on learning representations},
  year={2023}
}

@inproceedings{zeng2023transformers,
  title={Are transformers effective for time series forecasting?},
  author={Zeng, Ailing and Chen, Muxi and Zhang, Lei and Xu, Qiang},
  booktitle={Proceedings of the AAAI conference on artificial intelligence},
  volume={37},
  pages={11121--11128},
  year={2023}
}

@inproceedings{zhou2022fedformer,
  title={Fedformer: Frequency enhanced decomposed transformer for long-term series forecasting},
  author={Zhou, Tian and Ma, Ziqing and Wen, Qingsong and Wang, Xue and Sun, Liang and Jin, Rong},
  booktitle={International conference on machine learning},
  pages={27268--27286},
  year={2022},
  organization={PMLR}
}

@article{zhou2022film,
  title={Film: Frequency improved legendre memory model for long-term time series forecasting},
  author={Zhou, Tian and Ma, Ziqing and Wen, Qingsong and Sun, Liang and Yao, Tao and Yin, Wotao and Jin, Rong and others},
  journal={Advances in neural information processing systems},
  volume={35},
  pages={12677--12690},
  year={2022}
}

@article{wu2021autoformer,
  title={Autoformer: Decomposition transformers with auto-correlation for long-term series forecasting},
  author={Wu, Haixu and Xu, Jiehui and Wang, Jianmin and Long, Mingsheng},
  journal={Advances in neural information processing systems},
  volume={34},
  pages={22419--22430},
  year={2021}
}

@inproceedings{zhou2021informer,
  title={Informer: Beyond efficient transformer for long sequence time-series forecasting},
  author={Zhou, Haoyi and Zhang, Shanghang and Peng, Jieqi and Zhang, Shuai and Li, Jianxin and Xiong, Hui and Zhang, Wancai},
  booktitle={Proceedings of the AAAI conference on artificial intelligence},
  volume={35},
  pages={11106--11115},
  year={2021}
}

@article{liu2024time,
  title={Time-mmd: Multi-domain multimodal dataset for time series analysis},
  author={Liu, Haoxin and Xu, Shangqing and Zhao, Zhiyuan and Kong, Lingkai and Prabhakar Kamarthi, Harshavardhan and Sasanur, Aditya and Sharma, Megha and Cui, Jiaming and Wen, Qingsong and Zhang, Chao and others},
  journal={Advances in Neural Information Processing Systems},
  volume={37},
  pages={77888--77933},
  year={2024}
}

@article{li2025language,
  title={Language in the flow of time: Time-series-paired texts weaved into a unified temporal narrative},
  author={Li, Zihao and Lin, Xiao and Liu, Zhining and Zou, Jiaru and Wu, Ziwei and Zheng, Lecheng and Fu, Dongqi and Zhu, Yada and Hamann, Hendrik and Tong, Hanghang and others},
  journal={arXiv preprint arXiv:2502.08942},
  year={2025}
}

@inproceedings{liu2025timecma,
  title={Timecma: Towards llm-empowered multivariate time series forecasting via cross-modality alignment},
  author={Liu, Chenxi and Xu, Qianxiong and Miao, Hao and Yang, Sun and Zhang, Lingzheng and Long, Cheng and Li, Ziyue and Zhao, Rui},
  booktitle={Proceedings of the AAAI Conference on Artificial Intelligence},
  volume={39},
  pages={18780--18788},
  year={2025}
}

@article{cao2023tempo,
  title={Tempo: Prompt-based generative pre-trained transformer for time series forecasting},
  author={Cao, Defu and Jia, Furong and Arik, Sercan O and Pfister, Tomas and Zheng, Yixiang and Ye, Wen and Liu, Yan},
  journal={arXiv preprint arXiv:2310.04948},
  year={2023}
}

@article{jin2023timellm,
  title={Time-llm: Time series forecasting by reprogramming large language models},
  author={Jin, Ming and Wang, Shiyu and Ma, Lintao and Chu, Zhixuan and Zhang, James Y and Shi, Xiaoming and Chen, Pin-Yu and Liang, Yuxuan and Li, Yuan-Fang and Pan, Shirui and others},
  journal={arXiv preprint arXiv:2310.01728},
  year={2023}
}

@article{xiong2016dynamic,
  title={Dynamic coattention networks for question answering},
  author={Xiong, Caiming and Zhong, Victor and Socher, Richard},
  journal={arXiv preprint arXiv:1611.01604},
  year={2016}
}

@article{cai2024orthogonality,
  title={From orthogonality to dependency: Learning disentangled representation for multi-modal time-series sensing signals},
  author={Cai, Ruichu and Jiang, Zhifang and Li, Zijian and Chen, Weilin and Chen, Xuexin and Hao, Zhifeng and Shen, Yifan and Chen, Guangyi and Zhang, Kun},
  journal={arXiv preprint arXiv:2405.16083},
  year={2024}
}

@article{oord2018representation,
  title={Representation learning with contrastive predictive coding},
  author={Oord, Aaron van den and Li, Yazhe and Vinyals, Oriol},
  journal={arXiv preprint arXiv:1807.03748},
  year={2018}
}

@article{xue2023promptcast,
  title={Promptcast: A new prompt-based learning paradigm for time series forecasting},
  author={Xue, Hao and Salim, Flora D},
  journal={IEEE Transactions on Knowledge and Data Engineering},
  volume={36},
  number={11},
  pages={6851--6864},
  year={2023},
  publisher={IEEE}
}

@article{zhou2024can,
  title={Can LLMs understand time series anomalies?},
  author={Zhou, Zihao and Yu, Rose},
  journal={arXiv preprint arXiv:2410.05440},
  year={2024}
}

@inproceedings{jiang2025multi,
  title={Multi-modal time series analysis: A tutorial and survey},
  author={Jiang, Yushan and Ning, Kanghui and Pan, Zijie and Shen, Xuyang and Ni, Jingchao and Yu, Wenchao and Schneider, Anderson and Chen, Haifeng and Nevmyvaka, Yuriy and Song, Dongjin},
  booktitle={Proceedings of the 31st ACM SIGKDD Conference on Knowledge Discovery and Data Mining V. 2},
  pages={6043--6053},
  year={2025}
}

@inproceedings{sanchez2020learning,
  title={Learning disentangled representations via mutual information estimation},
  author={Sanchez, Eduardo Hugo and Serrurier, Mathieu and Ortner, Mathias},
  booktitle={European conference on computer vision},
  pages={205--221},
  year={2020},
  organization={Springer}
}

@inproceedings{jia2024gpt4mts,
  title={Gpt4mts: Prompt-based large language model for multimodal time-series forecasting},
  author={Jia, Furong and Wang, Kevin and Zheng, Yixiang and Cao, Defu and Liu, Yan},
  booktitle={Proceedings of the AAAI conference on artificial intelligence},
  volume={38},
  pages={23343--23351},
  year={2024}
}

@article{su2025text,
  title={Text reinforcement for multimodal time series forecasting},
  author={Su, Chen and Tian, Yuanhe and Song, Yan and Zhang, Yongdong},
  journal={arXiv preprint arXiv:2509.00687},
  year={2025}
}

@article{nguyen2026does,
  title={Does Text Actually Help? Uncovering and Resolving Text Collapse in Multimodal Time Series Forecasting},
  author={Nguyen, Huu Hiep and Nguyen, Minh Hoang and Nguyen, Dung and Le, Hung},
  journal={arXiv preprint arXiv:2606.19413},
  year={2026}
}

@inproceedings{ethayarajh2019contextual,
  title={How contextual are contextualized word representations? Comparing the geometry of BERT, ELMo, and GPT-2 embeddings},
  author={Ethayarajh, Kawin},
  booktitle={Proceedings of the 2019 conference on empirical methods in natural language processing and the 9th international joint conference on natural language processing (EMNLP-IJCNLP)},
  pages={55--65},
  year={2019}
}

@inproceedings{niu2026phaseformer,
  title={Phaseformer: From patches to phases for efficient and effective time series forecasting},
  author={Niu, Yiming and Deng, Jinliang and Tong, Yongxin},
  booktitle={International Conference on Learning Representations},
  volume={2026},
  pages={8262--8285},
  year={2026}
}

@inproceedings{wang2024timemixer,
  title={Timemixer: Decomposable multiscale mixing for time series forecasting},
  author={Wang, Shiyu and Wu, Haixu and Shi, Xiaoming and Hu, Tengge and Luo, Huakun and Ma, Lintao and Zhang, James and Zhou, Jun},
  booktitle={International conference on learning representations},
  volume={2024},
  pages={38626--38652},
  year={2024}
}

@article{wang2024timexer,
  title={Timexer: Empowering transformers for time series forecasting with exogenous variables},
  author={Wang, Yuxuan and Wu, Haixu and Dong, Jiaxiang and Qin, Guo and Zhang, Haoran and Liu, Yong and Qiu, Yunzhong and Wang, Jianmin and Long, Mingsheng},
  journal={Advances in neural information processing systems},
  volume={37},
  pages={469--498},
  year={2024}
}

@inproceedings{zhang2026timesaf,
  title={TimeSAF: Towards LLM-Guided Semantic Asynchronous Fusion for Time Series Forecasting},
  author={Zhang, Fan and Fan, Shiming and Wang, Hua},
  booktitle={Proceedings of the 64th Annual Meeting of the Association for Computational Linguistics (Volume 1: Long Papers)},
  pages={26267--26284},
  year={2026}
}

@inproceedings{huang2025cross,
  title={Cross-MoE: An Efficient Temporal Prediction Framework Integrating Textual Modality},
  author={Huang, Ruizheng and Zhang, Zhicheng and Wang, Yong},
  booktitle={Proceedings of the 2025 Conference on Empirical Methods in Natural Language Processing},
  pages={29915--29926},
  year={2025}
}
